%% file: main.tex
\documentclass[10pt,twocolumn,letterpaper]{article}
\usepackage[pagenumbers]{cvpr}
\usepackage{xcolor}
\usepackage{pifont}
\usepackage{amssymb}

\input{preamble}
\input{table_style}
\title{CalliCanvas: Geometry-Constrained Full-Page Chinese\\
Calligraphy Generation from Visual References}
\author{Junming Chen\textsuperscript{1,*}\qquad
Yuxuan Luo\textsuperscript{2,*}\qquad
Zhouhui Lian\textsuperscript{2,\ensuremath{\dagger}}\\[2pt]
{\normalsize \textsuperscript{1}College of Computer Science and Technology, Zhejiang University}\\
{\normalsize \textsuperscript{2}Wangxuan Institute of Computer Technology, Peking University}\\[1pt]
{\small \textsuperscript{*}Equal contribution.\qquad
\textsuperscript{\ensuremath{\dagger}}Corresponding author.}}
\hypersetup{pdftitle={CalliCanvas: Geometry-Constrained Full-Page Chinese Calligraphy Generation from Visual References},
            pdfauthor={Junming Chen, Yuxuan Luo, Zhouhui Lian}}
\makeatletter
\patchcmd{\@maketitle}{\vskip .375in}{\vskip 4pt}{}{}
\patchcmd{\@maketitle}{\vspace*{24pt}}{\vspace*{12pt}}{}{}
\g@addto@macro\@maketitle{\vspace{-13pt}\input{figures/teaser}}
\makeatother
\begin{document}
\raggedbottom
\maketitle
\input{sections/abstract}
\input{sections/introduction}
\input{figures/overview_float}
\input{sections/related_work}
\input{sections/method}

\input{sections/data_benchmark}
\input{sections/experiments}
\input{sections/discussion}
\FloatBarrier
\label{page:last-main}
\clearpage
\input{sections/llm_usage}
{\small
\input{main.bbl}}
\clearpage
\appendix
\setcounter{figure}{0}
\setcounter{table}{0}
\setcounter{equation}{0}
\renewcommand{\thefigure}{S\arabic{figure}}
\renewcommand{\thetable}{S\arabic{table}}
\renewcommand{\theequation}{S\arabic{equation}}
\renewcommand{\theHequation}{supp.\arabic{equation}}
\begingroup
\maketitlesupplementary
\endgroup
\label{page:first-appendix}
\subimport{supplement/}{appendix_all.tex}
\end{document}

%% file: preamble.tex
\usepackage[T1]{fontenc}
\usepackage{graphicx}
\usepackage{caption}
\usepackage{amsmath,amssymb}
\usepackage{booktabs}
\usepackage{multirow}
\usepackage{array}
\usepackage[above]{placeins}
\usepackage{microtype}
\usepackage{tikz}
\usetikzlibrary{arrows.meta,positioning,calc}
\definecolor{cvprblue}{rgb}{0.21,0.49,0.74}
\definecolor{planblue}{HTML}{285F87}
\definecolor{inkgreen}{HTML}{2F7566}
\definecolor{warmorange}{HTML}{B97630}
\definecolor{lightblue}{HTML}{EAF1F7}
\definecolor{lightgreen}{HTML}{EAF3F0}
\definecolor{lightorange}{HTML}{FAF0E5}
\usepackage[pagebackref,breaklinks,colorlinks,allcolors=cvprblue]{hyperref}

\newcommand{\softplus}{\operatorname{softplus}}

\newsavebox{\resultbox}
\newcommand{\resultslot}[2]{%
  \par\begingroup
  \begin{lrbox}{\resultbox}\begin{minipage}{\linewidth}\input{results/#1}\end{minipage}\end{lrbox}%
  \ifdim\dimexpr\ht\resultbox+\dp\resultbox\relax<#2\relax
    \noindent\begin{minipage}[t][#2][t]{\linewidth}\usebox{\resultbox}\end{minipage}%
  \else\noindent\usebox{\resultbox}\fi\par\endgroup}

%% file: table_style.tex
\usepackage{colortbl}
\usepackage{stfloats}
\usepackage{import}
\definecolor{categoryproprietary}{HTML}{F1EEFF}
\definecolor{categoryplanner}{HTML}{E1DBF6}
\definecolor{categoryopen}{HTML}{FFFCEB}
\definecolor{categoryours}{HTML}{E6F4E5}
\definecolor{deltabetter}{HTML}{21834B}
\definecolor{deltaworse}{HTML}{B63838}
\newcommand{\gain}[2]{\textcolor{deltabetter}{\scriptsize$(#1#2)$}}

\newcommand{\metricdelta}[2]{\shortstack[r]{#1\\[-1pt]#2}}
\newsavebox{\comparisontablebox}
\newenvironment{comparisontablefit}{%
  \begin{lrbox}{\comparisontablebox}%
}{%
  \end{lrbox}%
  \ifdim\wd\comparisontablebox>\linewidth
    \resizebox{\linewidth}{!}{\usebox{\comparisontablebox}}%
  \else
    \usebox{\comparisontablebox}%
  \fi
}

%% file: figures/teaser.tex
\par\begingroup
\centering
\includegraphics[width=\linewidth]{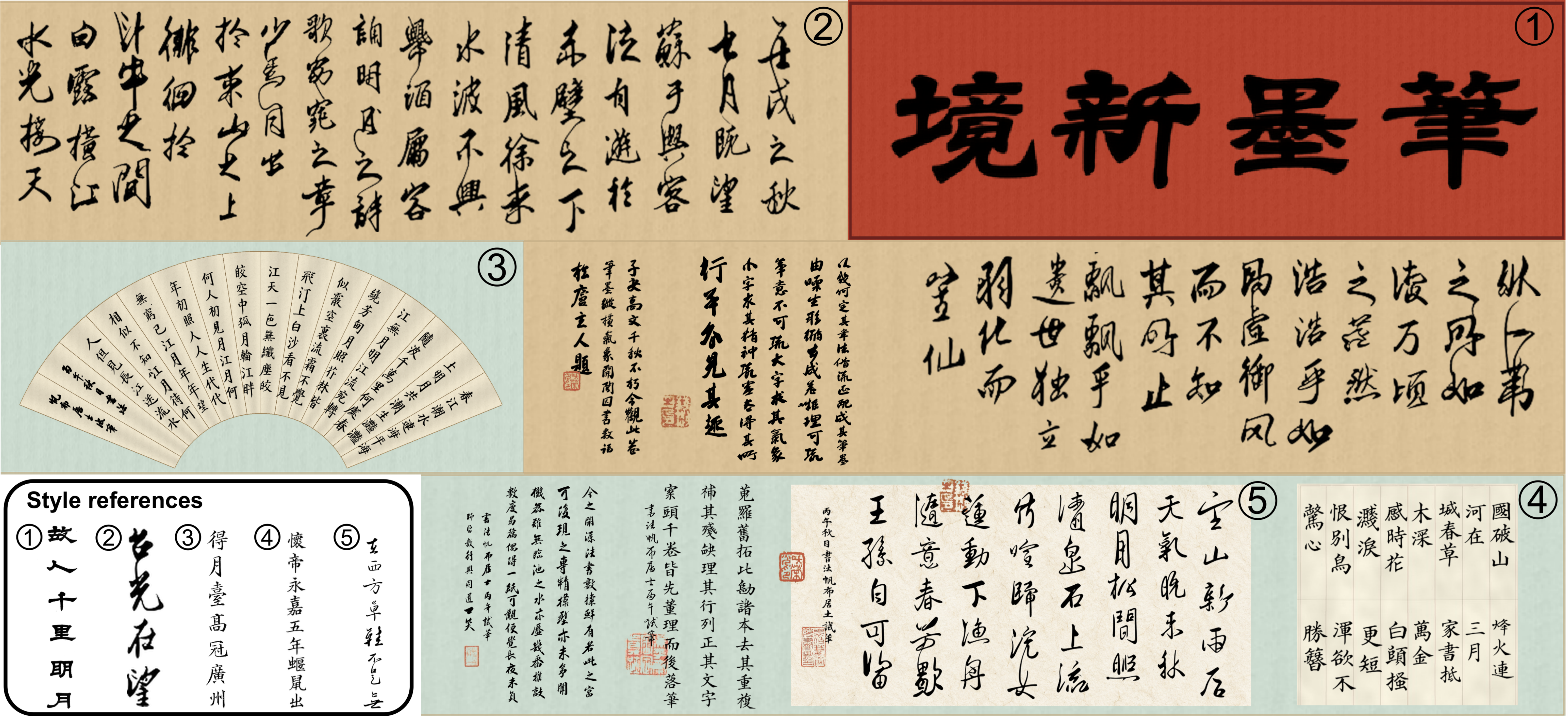}
\vspace{-6mm}
\captionsetup{hypcap=false}
\captionof{figure}{\textbf{Full-scroll calligraphy creation empowered by CalliCanvas.}  
All calligraphic ink is generated by CalliCanvas from
  reference images (\ding{172}--\ding{176}) and target text.
  The Planner predicts layouts for rectangular multi-column
  passages. The generated calligraphy is composed with paper
  backgrounds and seals to form the illustrated artworks.
  }
\captionsetup{hypcap=true}
\label{fig:qualitative}
\par\endgroup

%% file: sections/abstract.tex
\begin{abstract}
Generating Chinese calligraphy with harmonious passage-level layouts and natural stroke connections across characters remains challenging. Existing glyph-level methods sever these connections, while layout-conditioned page methods require externally specified spatial guidance. We present CalliCanvas, a Planner--Writer framework for high-fidelity passage-level calligraphy generation from reference columns. The \textbf{Planner} predicts geometrically valid layouts from reference columns and target text, ensuring non-overlapping columns and monotonic reading order. Conditioned on the reference and a visual guide compiled from this layout, the \textbf{Writer} jointly synthesizes the full page via conditional flow matching to preserve glyph fidelity while producing natural inter-character connections. Furthermore, the predicted layout guides spatio-temporal token caching, combining periodic token refreshes with condition-background KV/hidden-state reuse to achieve a $6.90\times$ speedup over dense 28-step inference. To address data scarcity, we train CalliCanvas with SFT on authentic reassembled columns followed by preference alignment, and release the training dataset alongside the 347-case CalliCanvasBench. Evaluations confirm superior layout and style fidelity over GPT-Image-2.6 and Seedream-5.

\end{abstract}

%% file: sections/introduction.tex
\section{Introduction}
\label{sec:intro}

Passage-level Chinese calligraphy generation must coordinate long-horizon layouts with fine-grained inter-character relationships, including occasional stroke connections. Layout quality is critical: poor placement disrupts visual harmony and constrains subsequent glyph generation. Existing methods address these demands only partially. Character-level font models~\cite{park2021lf,liu2024deepcallifont,yang2024fontdiffuser,cai2026garfont} generate glyphs independently, failing to capture inter-character relationships. Foundation text-to-image models~\cite{NanoBananaPro,GPTImage2} struggle to reproduce distinctive calligraphic styles, while full-page methods such as CalliMaster~\cite{xu2026callimaster} rely on pre-positioned standard-font templates.

These requirements expose two key challenges. First, calligraphy layout planning must capture the stylistic rhythm of reference columns, including column placement and character spacing, while satisfying strict geometric constraints such as reading order and non-overlap. Second, efficient rendering remains challenging: character-wise generation cannot model inter-character connections, whereas joint full-page denoising preserves them but spends substantial computation on blank background regions.

To address these challenges, we propose \textbf{CalliCanvas}, a reference-conditioned Planner--Writer framework for passage-level calligraphy generation. Rather than forcing a diffusion model to infer global layouts while rendering local brushwork, the \textbf{Planner} first predicts continuous column intervals and inter-anchor distances from the reference columns and target text. Strictly positive geometric accumulation guarantees valid reading order and non-overlapping columns by construction. The predicted layout and target text are then compiled into a standard-font visual guide, enabling the conditioned \textbf{Writer} to synthesize full-page calligraphy and continuous inter-character connections via conditional flow matching. Moreover, the predicted layout also guides \textbf{spatio-temporal token caching}, achieving a $6.90\times$ speedup over dense 28-step inference.

To resolve data scarcity, we construct training pages by reassembling authentic historical columns, with connected-writing augmentation for Writer SFT, followed by accuracy-oriented Diffusion-DPO~\cite{wallace2024diffusiondpo,shuai2026glyphprinter} to suppress character errors. Evaluated against nine proprietary and open-weight models on our 347-case \textbf{CalliCanvasBench}, CalliCanvas achieves clear gains in style fidelity and layout alignment, outperforming strong baselines including GPT-Image-2.6 and Seedream-5.

In summary, our main contributions are:
\begin{itemize}
    \item \textbf{Decoupled Planner--Writer Framework.} Our Planner predicts column intervals and character spacing via positive geometric accumulation, capturing reference layout rhythms while guaranteeing non-overlapping columns and monotonic reading order; conditioned on the compiled visual guide, our Writer jointly renders whole-page brushwork and natural inter-character connections via conditional flow matching.

    \item \textbf{Layout-Guided Spatio-Temporal Caching.} Exploiting the predicted layout as an explicit spatial prior, we reuse cached hidden and KV states in blank condition background regions alongside periodic token refreshes, achieving a $6.90\times$ speedup over dense 28-step inference.

    \item \textbf{Historical Column Reassembly and CalliCanvasBench.} We construct training pages by reassembling clean real columns, paired with connected-writing augmentation and preference alignment, and will open-source our curated dataset alongside the 347-case \textbf{CalliCanvasBench}.
\end{itemize}

%% file: figures/overview_float.tex
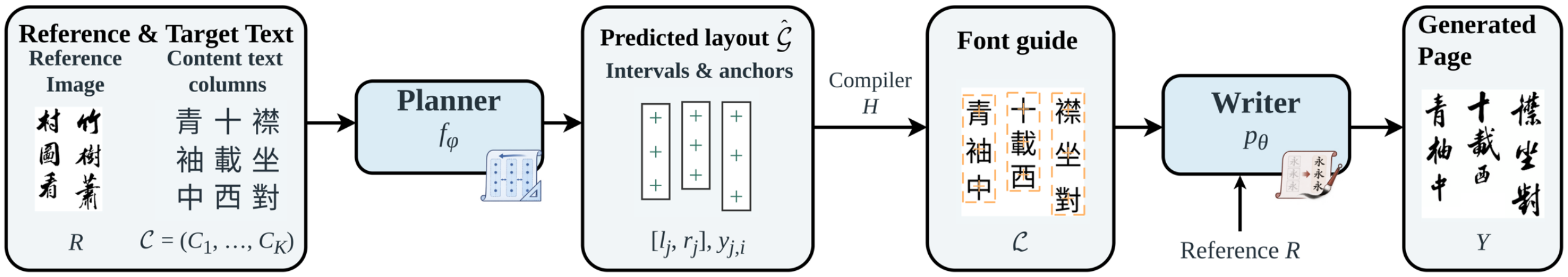
\begin{figure*}[t]
\centering
\captionsetup{position=bottom,skip=4pt}
\input{figures/overview}
\vspace{-1mm}
\caption{\textbf{CalliCanvas overview.} Given a visual reference $R$ and ordered text $\mathcal{C}$, the Planner $f_{\phi}$ predicts a layout representation, which compiler $H$ renders into a standard-font visual guide $\mathcal{L}$. Conditioned on $R$ and $\mathcal{L}$, the Writer $p_{\theta}$ synthesizes the page-level calligraphy $Y$.}
\vspace{-3mm}
\label{fig:overview}
\end{figure*}

%% file: figures/overview.tex
\makebox[\linewidth][c]{\includegraphics[width=486.4796pt]{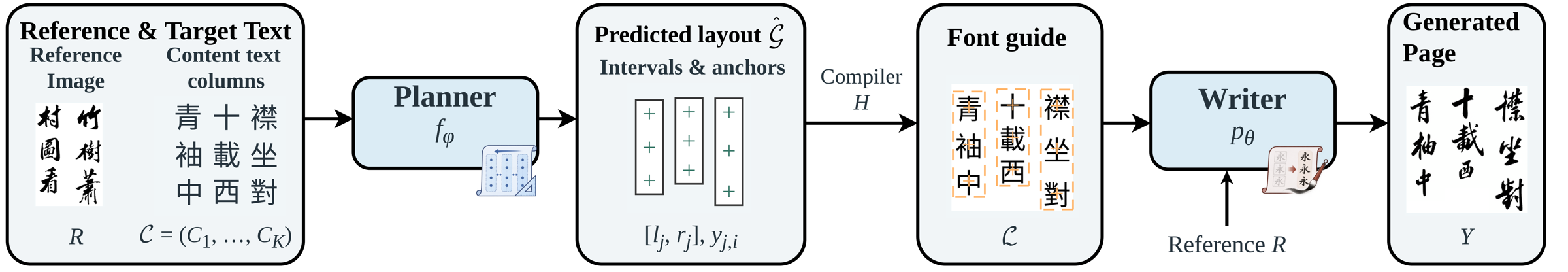}}\par\nointerlineskip

%% file: sections/related_work.tex
\section{Related Work}
\label{sec:related}

\subsection{From Font Synthesis to Calligraphic Pages}

\noindent\textbf{Character-level font generation} transfers typographic styles from reference glyphs to larger character sets.
Earlier methods explore adversarial glyph synthesis
  ~\cite{azadi2018emd,gao2019agis,wu2020calligan}, localized style representations~\cite{cha2020dmfont,park2021lf,park2021mx} and stroke correspondence~\cite{lian2019easyfont}.
Subsequent work explores feature alignment and fusion~\cite{xie2021dgfont,tang2022fsfont,wang2023cffont}, cross-modal pretraining~\cite{liu2022xmpfont}, vector
  quantization~\cite{yao2024vqfont}, and autoregressive generation~\cite{cai2026garfont}, while recent diffusion and dual-modality frameworks~\cite{he2024difffont,yang2024fontdiffuser,li2024hfhfont,liu2024deepcallifont} improve few-shot fidelity.
However, operating on isolated glyphs, these methods cannot capture page-level layout organization and sever inter-character stroke connections.

\noindent\textbf{Handwriting and calligraphy modeling} extends synthesis to multi-character images~\cite{fogel2020scrabblegan,kang2020ganwriting,bhunia2021hwt}.
  Related work also explores handwriting trajectory modeling and
  calligraphy understanding~\cite{tang2021writelikeyou,luo2024callirewrite,luo2025callireader}.
  For calligraphic image generation,
  CalliffusionV2~\cite{liao2024calliffusionv2} supports multimodal control,
  UniCalli~\cite{xu2026unicalli} unifies column-level generation and
  recognition, and CalliMaster~\cite{xu2026callimaster} uses a learned box-generation stage before content synthesis. CalliMaster's condition includes standard-font glyphs already placed at their intended positions, whereas CalliCanvas predicts continuous column intervals and within-column anchors from visual reference columns and ordered target column strings. CalliMaster's implementation is not publicly available, preventing direct experimental comparison.

\subsection{Layout Planning and Visual Text Rendering}

\noindent\textbf{Spatially controlled visual generation} guides visual composition via spatial conditioning mechanisms~\cite{li2023gligen,zhang2023controlnet,mou2024adapter,zhao2025utdesign} or LLM-derived bounding boxes~\cite{feng2023layoutgpt,lian2024llmgrounded,chen2024textdiffuser2}.
Yet these formulations lack inductive priors for calligraphy's column-to-character hierarchy. Our Planner models layout prediction through positive geometric accumulation, guaranteeing non-overlapping columns and monotonic reading order by construction.

\noindent\textbf{Visual text rendering} synthesizes legible text in natural or graphic scenes~\cite{chen2023textdiffuser,yang2023glyphcontrol,liu2024glyphbyt5,tuo2024anytext,tuo2025anytext2}.
These methods focus on text legibility and placement,
rather than continuous brushstroke connections between
adjacent characters.

\subsection{Inference Acceleration and Alignment}

\noindent\textbf{Diffusion inference acceleration} reduces sampling overhead in diffusion and flow-based models~\cite{ho2020ddpm, song2021ddim, rombach2022ldm, peebles2023dit, lipman2023flow, liu2023rectified, esser2024sd3, zhang2026mageflow}. Existing acceleration methods exploit cross-step feature reuse~\cite{ma2024deepcache, zhao2024pab, chen2024deltadit} and selective token computation~\cite{zou2025toca,zhang2024token,cheng2025cat}, without leveraging task-specific structural priors to guide spatial computation allocation~\cite{liu2025freqca,chung2026seacache}. CalliCanvas uses ink regions in the visual guide as explicit spatial priors for token caching, combining condition-background reuse with periodic token refreshes.

\noindent\textbf{Post-training preference alignment} improves generative models through pairwise preference optimization, with recent advances targeting diffusion generation and typographic correctness~\cite{rafailov2023dpo,wallace2024diffusiondpo,cui2026textalign,shuai2026glyphprinter,luo2026sciforma}. We apply Diffusion-DPO to preference pairs under shared layout conditions, improving character accuracy in historical calligraphic pages.

%% file: sections/method.tex
\section{Method}
\label{sec:method}

\subsection{Overview}
\label{sec:method:overview}

As illustrated in Fig.~\ref{fig:overview}, CalliCanvas adopts a Planner--Writer paradigm for reference-guided full-page calligraphy generation. Given a reference image $R$ (exemplar columns on a blank canvas) and target text with specified column breaks $\mathcal{C}=(C_1,\ldots,C_K)$, the Planner $f_{\phi}$ infers a layout $\widehat{\mathcal{G}}$, which a deterministic compiler $H$ renders into a standard-font visual guide $\mathcal{L}$ to condition the Writer $p_{\theta}$:
\begin{equation}
    \widehat{\mathcal{G}} = f_{\phi}(R,\mathcal{C}), \qquad
    \mathcal{L} = H(\mathcal{C},\widehat{\mathcal{G}}), \qquad
    Y \sim p_{\theta}(\cdot \mid R,\mathcal{L}),
    \label{eq:overall_pipeline}
\end{equation}
where $\widehat{\mathcal{G}}$ parameterizes each column's normalized horizontal span $[l_j,r_j]$ and normalized vertical character centers $\{y_{j,i}\}_{i=1}^{n_j}$:
\begin{equation}
    \widehat{\mathcal{G}} = \left\{ \left( [l_j, r_j], \{y_{j,i}\}_{i=1}^{n_j} \right) \right\}_{j=1}^{K}.
    \label{eq:layout_representation}
\end{equation}
Beyond guiding the Writer, $\widehat{\mathcal{G}}$ serves as a spatial prior for spatio-temporal token caching during sampling.

\subsection{Geometric Layout Planning}
\label{sec:method:planner}

\begin{figure*}[t]
\centering
\captionsetup{position=bottom,skip=4pt}
\input{figures/planner}
\caption{\textbf{Reference- and content-conditioned layout Planner.} Reference and content tokens are fused into shared memory $\mathbf{M}$ for hierarchical interval and anchor prediction. Circled $+$ denotes sequence concatenation, boxed $+$ denotes elementwise addition, and the snowflake marks frozen YOLOv10 weights.}
\label{fig:planner-architecture}
\end{figure*}
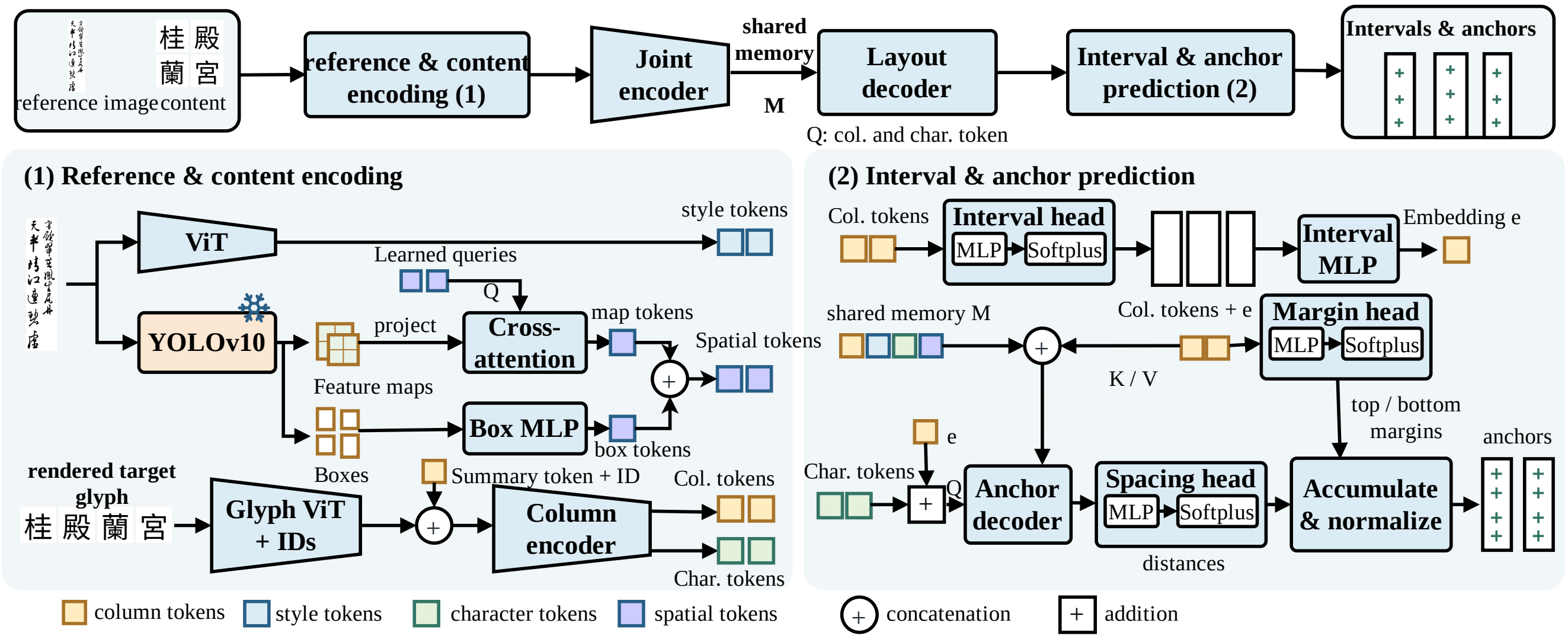

To achieve macroscopic layout harmony, the Planner must extract the reference's spatial rhythm while adapting to content-dependent glyph geometries. As illustrated in Fig.~\ref{fig:planner-architecture}, it fuses reference visual-geometric cues with hierarchical content representations to progressively decode column intervals and character anchors, building layout validity into output space.

\paragraph{Reference and content encoding.}

To capture both global style and explicit layout cues, the reference branch extracts \textit{style tokens} via a trainable grayscale ViT~\cite{dosovitskiy2021vit} and geometric features via a frozen YOLOv10~\cite{wang2024yolov10}. Learned queries cross-attend to projected feature maps to form \textit{map tokens}, while a Box MLP encodes detected boxes into \textit{box tokens}; concatenating both yields \textit{spatial tokens}.

For target content, a \textit{Glyph ViT} encodes canonical glyph images with column and intra-column position IDs to capture content structure. After prepending a column summary token with its ID, a Column Encoder applies self-attention to yield \textit{column} and \textit{character tokens}. A Joint Encoder fuses tokens into shared memory $\mathbf{M}$, while column and character tokens initialize the Layout Decoder queries.

\paragraph{Column-interval and Character-anchor prediction.}
Column width provides a scale cue for character size, which in turn informs the vertical spacing between character anchors. We therefore predict column intervals first and use their embeddings to condition subsequent anchor prediction. An Interval Head predicts positive widths $w_j$ and gaps $g_j$ from column tokens.  With $g_1=0$, intervals accumulate right to left from origin $x_0$:

\begin{equation}
    l_j = x_0 - \sum_{k=1}^{j}(w_k+g_k),
    \qquad r_j = l_j+w_j,
    \label{eq:positive_column_geometry}
\end{equation}
guaranteeing disjoint, ordered columns. An Interval MLP embeds each interval as $\mathbf{e}_j$, which is added to column and character tokens. Conditioned column tokens feed a Margin Head for positive top/bottom margins, and concatenate with $\mathbf{M}$ as keys and values for the Anchor Decoder. Using conditioned character tokens as queries, the Anchor Decoder feeds a Spacing Head for positive inter-anchor distances. Accumulating and normalizing these margins and distances produces collision-free, monotonic anchors $y_{j,i}\in[0,1]$, which are scaled to page height.

\paragraph{Visual guide compilation.}
The deterministic compiler $H$ renders each target character as a canonical Heiti~\cite{notocjk} glyph inside a center-preserving cell defined by $([l_j, r_j], y_{j,i})$, yielding the visual guide $\mathcal{L}$. These cells provide the Writer with semantic and positional
guidance without restricting inter-character stroke
connections, and define spatial partitions for spatio-temporal caching. 

The Planner is trained end-to-end on the geometric
annotations described in Sec.~\ref{sec:data:curation},
using a composite objective $\mathcal{L}_{\mathrm{Planner}}$
that supervises column geometry and within-column
character placement.

\subsection{Layout-Conditioned Full-Page Synthesis}
\label{sec:method:writer}

Given the reference $R$ and compiled visual guide $\mathcal{L}$, the Writer synthesizes the calligraphic page jointly, capturing holistic ink textures and continuous inter-character stroke connections that isolated glyph generators cannot model.

\paragraph{Conditional flow matching.}
We build the Writer upon the non-distilled FLUX.2 Klein 9B
model~\cite{bfl2026klein}, adapted via LoRA~\cite{hu2022lora}
while keeping the pretrained backbone and VAE frozen.
The VAE encodes the target page $Y$, reference $R$, and
visual guide $\mathcal{L}$ into latent sequences.
During training, we interpolate between Gaussian noise
and the target latent, concatenating the clean reference
and guide latents with the noisy target latent along the
token dimension as conditioning inputs. The Writer is
optimized using the standard conditional flow matching
objective~\cite{lipman2023flow}. At inference, full-page
calligraphy is generated through Euler ODE integration.

\paragraph{Multi-stage SFT curriculum.}
We train the Writer in two progressive SFT stages (training data is introduced in Sec.~\ref{sec:data_benchmark}). First, Randomized-Layout SFT trains for $8{,}500$ updates on synthetic font pages and randomly arranged authentic column fragments across varied positions and scales, preventing template overfitting and yielding checkpoint \textit{Randomized-Layout-SFT-8500}. Second, Authentic-Layout SFT adapts the model for $9{,}000$ updates on reassembled historical pages that preserve genuine source-page layout statistics, blended with connected-writing synthetic pages to enrich inter-character stroke transitions, producing \textit{Layout-SFT-9000}.

\paragraph{Accuracy-oriented DPO.} We further adapt the Writer using Diffusion-DPO~\cite{wallace2024diffusiondpo}. We generate candidate pages under identical conditioning inputs and
  first use a VLM to evaluate glyph correctness and legibility and assign preference labels. A five-member expert team then screens the pairs, retaining only those whose preference labels
  they judge to be correct. We apply the Diffusion-DPO objective to the retained full-page pairs to improve glyph correctness. We train for 500 updates, yielding the DPO-500 checkpoint.

\subsection{Layout-Guided Spatio-Temporal Caching}
\label{sec:method:caching}

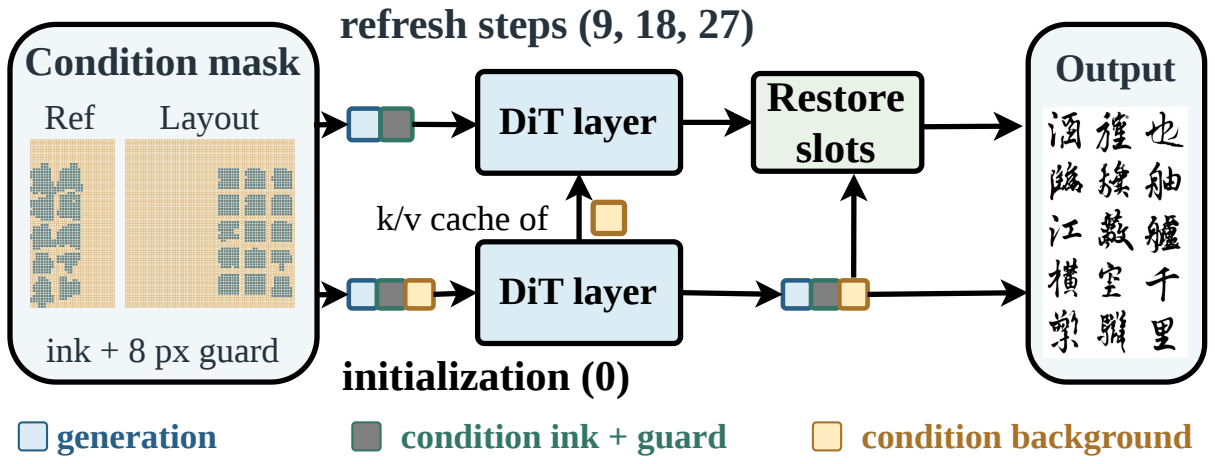
\begin{figure}[t!]
\centering
\captionsetup{position=bottom,skip=4pt}
\input{figures/sparse}
\caption{\textbf{Layout-guided spatio-temporal caching.} After full initialization, refresh steps recompute all generation tokens and protected condition ink, while condition backgrounds reuse hidden/KV states. Between refresh steps, all image states are reused.}
\vspace{-3mm}
\label{fig:sparse-architecture}
\end{figure}

During iterative denoising, computation is redundant across both sampling steps and blank spatial regions: velocity fields evolve smoothly across adjacent ODE steps, while blank condition backgrounds carry minimal structural information compared to ink-bearing regions. We therefore combine periodic temporal refreshes with layout-guided condition-background caching (Fig.~\ref{fig:sparse-architecture}).

\paragraph{Ink-aware spatial partition.}
Each latent token corresponds to a $16\times16$ input-pixel patch. We dilate the ink regions in both condition images ($R$ and $\mathcal{L}$) by 8 input pixels and protect every condition token whose patch intersects the dilated ink, ensuring boundary stroke context is preserved. Only the remaining background condition tokens are marked cacheable, whereas all generation-region tokens remain active at refresh steps.

 \paragraph{Periodic refresh and state reuse.}
  Across the 28-step sampling trajectory, step 0 computes all tokens
  to initialize per-layer hidden/KV caches. At steps $\{9,18,27\}$,
  image-token updates are restricted to generation tokens and protected
  condition-ink tokens, while condition-background hidden/KV states
  are reused. Active queries attend to both fresh and cached keys/values.
  Between refresh steps, all image-token hidden/KV states are reused. The timestep-conditioned
  output head and Euler sampler run at every step. Combining four
  image-token refresh steps with condition-background caching achieves
  a $6.90\times$ speedup over dense 28-step inference.

%% file: figures/planner.tex
\makebox[\linewidth][c]{\includegraphics[width=\linewidth]{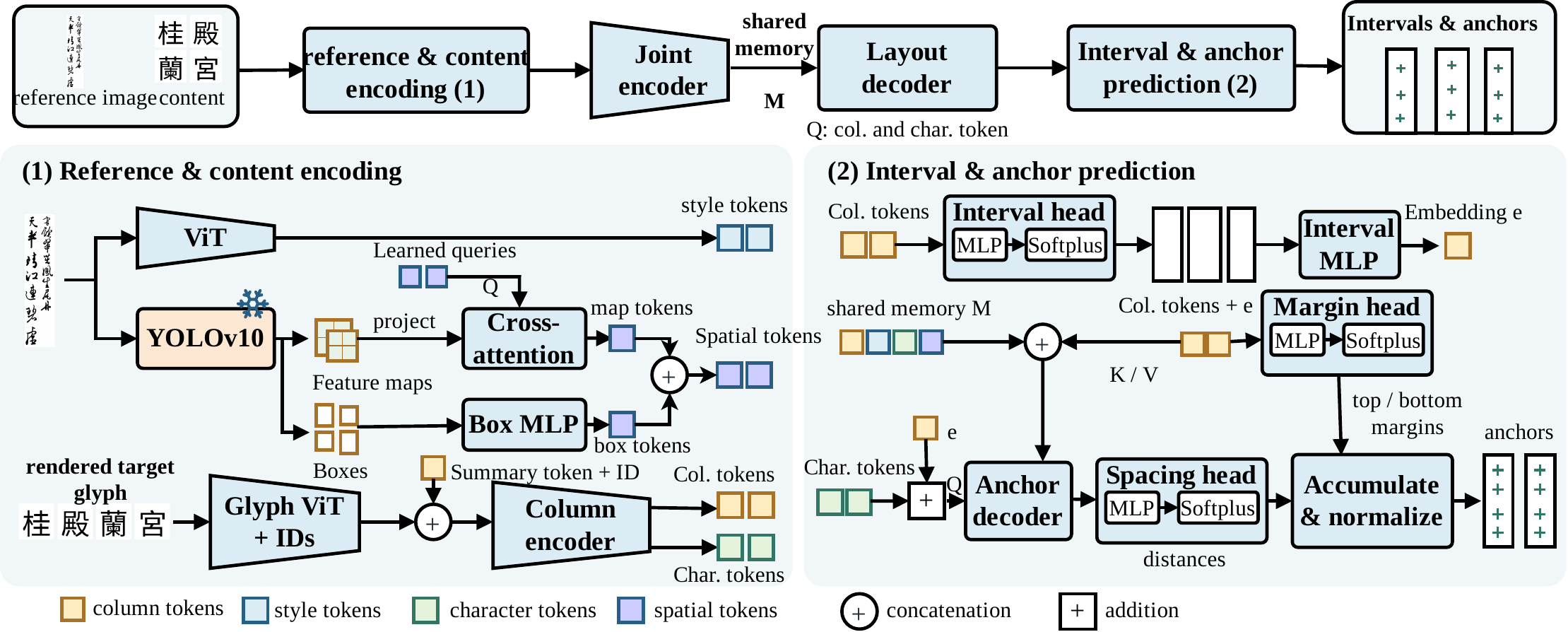}}\par\nointerlineskip

%% file: figures/sparse.tex
\makebox[\linewidth][c]{\includegraphics{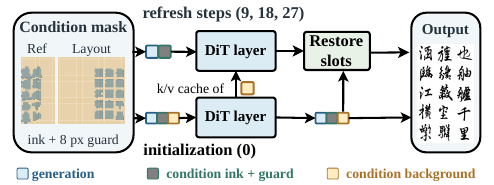}}\par\nointerlineskip

%% file: sections/data_benchmark.tex
\begin{figure}[t!]
\centering
\includegraphics[width=\columnwidth]{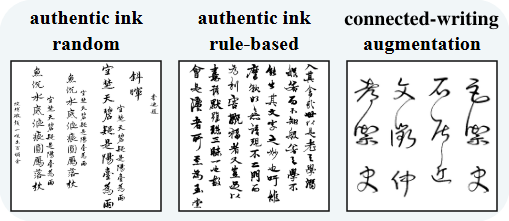}
\vspace{-3mm}
\caption{Examples of randomized layout assembly, rule-based layout assembly, and connected-writing augmentation used for Writer training.}
\vspace{-3mm}
\label{fig:training-data-construction}
\end{figure}
\section{Dataset and CalliCanvasBench}
\label{sec:data_benchmark}

\subsection{Data Curation and Reassembly}
\label{sec:data:curation}
Clean, legible full-page historical calligraphy images are scarce, whereas clean individual columns are more readily available. Based on this observation, we curate transcribed historical calligraphy pages from Shufa Kongjian (9610)~\cite{shufakongjian9610}, LTFC~\cite{ltfc_archive}, CalliBench~\cite{luo2025callireader}, and UniCalli~\cite{xu2026unicalli}.  After filtering out damaged or poorly detected columns, we perform
  \textbf{rule-based layout assembly} on clean, contiguous columns from
  the same source page, using source-page statistics of column widths,
  horizontal gaps, and top offsets to guide placement. Using the two rightmost columns as the reference $R$ and the remaining columns to their left as the target $Y$, we obtain $50{,}000$ aligned full-page instances from $7{,}347$ original pages, partitioned into source-disjoint training and validation splits.

\subsection{Task-Specific Augmentations}
\label{sec:data:augmentation}

We design distinct augmentations for the Planner and Writer:
\begin{itemize}
\item \textbf{Long-Scroll Resampling (Planner):} We extend the column-assembly procedure in Sec.~\ref{sec:data:curation} to generate layouts with up to 50 columns for long-horizon supervision.

\item \textbf{Randomized Layout and Connected Writing (Writer):} We place authentic column fragments (\textit{pseudo-real}) and rendered font glyphs (\textit{synthetic}) at varied positions and scales, while synthesizing raster connections between adjacent font glyphs to supervise inter-character stroke transitions. Visual cases are provided in Fig.~\ref{fig:training-data-construction}.
\end{itemize}

\subsection{CalliCanvasBench and Evaluation Protocol}
\label{sec:benchmark_protocol}

\paragraph{Benchmark construction.}
\textbf{CalliCanvasBench} comprises $347$ test cases ($1{,}129$ target columns and $11{,}134$ target characters) from held-out source pages, grouped by reference script into simple scripts (seal, clerical, and regular; $212$ pages) and complex scripts (running and cursive; $135$ pages). Most cases follow contiguous-column reassembly, while a subset combines non-adjacent clean columns from the same held-out page to broaden coverage of long passages and cursive scripts. Following page assembly, experts screen the pages for quality and annotation accuracy, retaining only those that pass both checks.

\paragraph{Evaluation metrics} cover three dimensions:
\begin{itemize}
    \item \textbf{OCR-based Transcription Accuracy (ACC):} We detect generated characters via YOLOv10~\cite{wang2024yolov10}, recognize cropped glyphs via Qwen3.8-flash~\cite{qwenmodelstudio2026}, and sort them in top-to-bottom, right-to-left reading order. We report $\text{ACC} = 100(1 - E/N)$, where $E$ is the total edit distance and $N$ is the target character count; negative values reflect severe hallucination or omission.
    \item \textbf{Visual Fidelity:} We measure spatial alignment via character-level \textbf{Box IoU}, foreground overlap via binarized \textbf{Ink IoU}, and perceptual similarity to $Y$ via \textbf{LPIPS}~\cite{zhang2018perceptual}.
    \item \textbf{Automated Preference:} Under identical $R$ and target texts, GPT-6-astra~\cite{GPT6Astra} conducts blind pairwise comparisons between Dense CalliCanvas and each baseline for style and layout fidelity, reporting preference percentages favoring CalliCanvas (ties count as $0.5$).
\end{itemize}

%% file: sections/experiments.tex
\section{Experiments}
\label{sec:experiments}

Our evaluation includes a full-benchmark comparison, controlled Planner and Writer studies, component ablations, a user study, and qualitative comparisons alongside long-scroll applications.

\subsection{Main Results}
\label{sec:main_results}

\input{results/main_table}
Table~\ref{tab:main} compares CalliCanvas with nine reference-conditioned models on CalliCanvasBench. A direct comparison with CalliMaster is not possible because its implementation is not publicly available. Dense CalliCanvas denotes full 28-step inference, while Sparse incorporates the proposed layout-guided spatio-temporal caching.

Proprietary models such as the GPT-Image family and Seedream-5 achieve high OCR-based ACC, but exhibit weaker layout alignment and receive lower style preferences than
  CalliCanvas. As illustrated in Figure~\ref{fig:benchmark}, these models tend to generate more canonical, easily recognizable glyphs at the expense of fidelity to the reference's
  calligraphic style. Open-weight baselines fare worse in transcription accuracy and visual fidelity, with most struggling to produce recognizable characters and all showing weak reference-layout alignment.

As shown in Table~\ref{tab:main}, Dense CalliCanvas achieves the highest Box IoU and Ink IoU in both script groups while winning majority pairwise preferences in style and layout against every baseline. Sparse CalliCanvas matches Dense across all objective metrics, confirming that our caching mechanism preserves synthesis fidelity. Additional evaluation on authentic calligraphy pages is provided in the supplementary material.

\subsection{Controlled Evaluation of Planner and Writer}
\label{sec:disentangle_analysis}

\begin{table}[!t]
\centering
\small
\caption{Controlled evaluation of Planner and Writer on CalliCanvasBench. Parentheses denote gains over each model's unguided or uniform-layout baseline.}
\label{tab:validity_matrix}
\setlength{\tabcolsep}{1.5pt}
\begin{comparisontablefit}
\begin{tabular}{@{}lrrrr@{}}
\toprule
Model + layout & \shortstack{ACC\\(\%) $\uparrow$} & \shortstack{Ink\\IoU $\uparrow$} & \shortstack{LPIPS\\$\downarrow$} & \shortstack{Box\\IoU $\uparrow$} \\
\midrule
GPT-Image-2~\cite{GPTImage2} & 92.00 & 0.0192 & 0.3298 & 0.0410 \\
\shortstack[l]{GPT-Image-2\\+ Planner} & \metricdelta{93.02}{\gain{\uparrow}{1.02}} & \metricdelta{0.0308}{\gain{\uparrow}{0.0116}} & \metricdelta{0.3182}{\gain{\downarrow}{0.0116}} & \metricdelta{0.0667}{\gain{\uparrow}{0.0257}} \\
Seedream-5~\cite{seedream2026} & 89.79 & 0.0470 & 0.2757 & 0.1558 \\
\shortstack[l]{Seedream-5\\+ Planner} & \metricdelta{\textbf{95.12}}{\gain{\uparrow}{5.33}} & \metricdelta{0.1096}{\gain{\uparrow}{0.0626}} & \metricdelta{0.2115}{\gain{\downarrow}{0.0642}} & \metricdelta{0.3848}{\gain{\uparrow}{0.2290}} \\
\shortstack[l]{FontDiffuser~\cite{yang2024fontdiffuser}\\+ Planner} & 91.75 & 0.0957 & 0.1671 & 0.3592 \\
\midrule
\shortstack[l]{CalliCanvas\\(Uniform)} & 85.49 & 0.0145 & 0.3883 & 0.0338 \\
CalliCanvas & \metricdelta{86.66}{\gain{\uparrow}{1.17}} & \metricdelta{\textbf{0.1145}}{\gain{\uparrow}{0.1000}} & \metricdelta{\textbf{0.1572}}{\gain{\downarrow}{0.2311}} & \metricdelta{\textbf{0.4277}}{\gain{\uparrow}{0.3939}} \\
\bottomrule
\end{tabular}
\end{comparisontablefit}
\end{table}

\paragraph{Writer comparison under a shared Planner.}
In Table~\ref{tab:validity_matrix}, we replace our Writer with GPT-Image-2, Seedream-5, and FontDiffuser~\cite{yang2024fontdiffuser} while keeping the Planner fixed. Proprietary models receive the same predicted Heiti~\cite{notocjk} guidance image, whereas FontDiffuser renders isolated glyphs into the predicted cells. Supplying our Planner's guide consistently boosts spatial alignment, perceptual similarity, and transcription accuracy for proprietary models, validating the effectiveness of explicit layout planning. Nevertheless, under identical layout guidance, all three alternatives still trail CalliCanvas in spatial alignment (Box IoU $0.4277$, Ink IoU $0.1145$) and perceptual fidelity (LPIPS $0.1572$), demonstrating the necessity of our layout-conditioned full-page Writer.

\paragraph{Layout comparison under a shared Writer.}
 In Table~\ref{tab:validity_matrix}, replacing the predicted layout with uniform placement collapses spatial alignment (Box IoU $0.4277 \rightarrow 0.0338$, Ink IoU $0.1145 \rightarrow 0.0145$) while degrading LPIPS ($0.1572 \rightarrow 0.3883$) and ACC ($86.66\% \rightarrow 85.49\%$). This shows that the Writer alone cannot reliably establish global page layout, confirming that both Planner and Writer are indispensable.

\begin{table}[!t]
\centering
\small
\caption{Comparison with UniCalli on 100 five-character columns.}
\label{tab:unicalli-comparison}
\setlength{\tabcolsep}{3pt}
\begin{comparisontablefit}
\begin{tabular}{@{}lrrrr@{}}
\toprule
Method &
\shortstack{ACC\\(\%) $\uparrow$} &
\shortstack{LPIPS\\$\downarrow$} &
\shortstack{SSIM\\$\uparrow$} &
\shortstack{Ink IoU\\$\uparrow$} \\
\midrule
UniCalli-base~\cite{xu2026unicalli} & -6.00 & 0.5146 & 0.4214 & 0.1397 \\
CalliCanvas & \textbf{86.00} & \textbf{0.3254}
& \textbf{0.5893} & \textbf{0.2025} \\
\bottomrule
\end{tabular}
\end{comparisontablefit}
\end{table}
\paragraph{UniCalli Comparison.}
  Table~\ref{tab:unicalli-comparison} compares the methods under UniCalli's five-character setting~\cite{xu2026unicalli}, using 100 authentic column crops from 17 writers supported by UniCalli. UniCalli uses author/script descriptions, while CalliCanvas uses visual references. CalliCanvas achieves higher ACC and better image fidelity, with a 96.00\% automated style preference.

\subsection{Ablation Studies}
\label{sec:ablation}

\paragraph{Planner design ablations.}
Table~\ref{tab:planner_design} isolates the Planner's geometric parameterization and dual-stream reference encoders. Compared with unconstrained box regression, positive geometric accumulation eliminates invalid layouts ($100.00\% \rightarrow 0.00\%$) and cuts localization errors by over a quarter. Removing either reference stream degrades accuracy, with YOLO removal nearly doubling Column MAE ($23.766 \rightarrow 41.525$\,px), confirming the contributions of both branches to layout prediction.
\begin{table}[!t]
\centering
\small
\caption{Planner design ablations on 300 test pages. Variants are trained from scratch for 6,000 steps on the same split.}
\label{tab:planner_design}
\setlength{\tabcolsep}{3pt}
\begin{comparisontablefit}
\begin{tabular}{@{}lrrr@{}}
\toprule
Configuration &
\shortstack{Invalid\\(\%) $\downarrow$} &
\shortstack{Column\\MAE $\downarrow$} &
\shortstack{Inter-anchor\\distance MAE $\downarrow$} \\
\midrule
Full
& \textbf{0.00} & \textbf{23.766} & \textbf{10.101} \\
Direct box prediction
& 100.00 & 35.597 & 13.891 \\
w/o reference ViT
& \textbf{0.00} & 26.478 & 10.743 \\
w/o entire YOLO branch
& \textbf{0.00} & 41.525 & 11.161 \\
\bottomrule
\end{tabular}
\end{comparisontablefit}
\end{table}

\begin{table}[!t]
\centering
\small
\caption{Training-stage ablations on 100 pages of CalliCanvasBench under shared predicted layouts, seeds, and 28-step Dense inference. Parentheses denote gains over the preceding stage.}
\label{tab:ablation_dpo}
\setlength{\tabcolsep}{2pt}
\begin{comparisontablefit}
\begin{tabular}{@{}lrrrr@{}}
\toprule
Training stage & \shortstack{ACC\\(\%) $\uparrow$} & \shortstack{LPIPS\\$\downarrow$} & \shortstack{Box\\IoU $\uparrow$} & \shortstack{Ink\\IoU $\uparrow$} \\
\midrule
\shortstack[l]{Randomized-Layout\\SFT} & 73.57 & 0.2694 & 0.3388 & 0.0965 \\
  \shortstack[l]{Authentic-Layout\\SFT} & \metricdelta{73.75}{\gain{\uparrow}{0.18}} & \metricdelta{0.2528}{\gain{\downarrow}{0.0166}} & \metricdelta{0.4218}{\gain{\uparrow}{0.0830}} &
  \metricdelta{0.1192}{\gain{\uparrow}{0.0227}} \\
  Diffusion-DPO (Ours) & \metricdelta{\textbf{86.17}}{\gain{\uparrow}{12.42}} & \metricdelta{\textbf{0.2513}}{\gain{\downarrow}{0.0015}} & \metricdelta{\textbf{0.4225}}{\gain{\uparrow}
  {0.0007}} & \metricdelta{\textbf{0.1230}}{\gain{\uparrow}{0.0038}} \\
\bottomrule
\end{tabular}
\end{comparisontablefit}
\end{table}
\paragraph{Training-stage ablations.}
Table~\ref{tab:ablation_dpo} demonstrates the distinct roles of our training stages. Authentic-Layout SFT improves spatial adherence, raising Box IoU from $0.3388$ to $0.4218$. Subsequent Diffusion-DPO resolves character errors, boosting ACC by $+12.42$ points ($73.75\%
  \rightarrow 86.17\%$). The improvement is also observed with DeepSeek-flash~\cite{deepseekflash2026} as  evaluator, which reports a 15.58-point ACC gain. On 50 held-out pages containing real connected writing, connected-writing augmentation raises the inter-character connection rate from 1.18\% to 3.25\%, approaching the real-target rate of 3.78\%, while FontDiffuser achieves 0\% (see supplementary material).

\paragraph{Caching policies and locations.}
Table~\ref{tab:cache_ablation} compares caching policies
on 30 pages under U4 (refreshing image tokens only at
steps $\{0,9,18,27\}$). Our proposed layout-guided caching method,
U4 + condition-Ink8 (Sec.~\ref{sec:method:caching}),
achieves a $6.90\times$ speedup over Dense28, with lower
Dense-relative LPIPS than alternative caching policies.
A paired comparison shows that caching condition backgrounds instead of
generation backgrounds improves Dense-relative Ink IoU from $0.01787$
to $0.64768$ with lower latency (see the supplementary material for details).

\begin{table}[!t]
\centering
\small
\caption{Caching on 30 pages under U4. Fidelity and speedup are relative to Dense28; bold marks the best non-Dense value. }
\label{tab:cache_ablation}
\setlength{\tabcolsep}{1.5pt}
\begin{comparisontablefit}
\begin{tabular}{@{}lrrrrr@{}}
\toprule
Method & \shortstack{Time (s)\\$\downarrow$} & \shortstack{Speedup\\$\uparrow$} & \shortstack{LPIPS\\$\downarrow$} & \shortstack{SSIM\\$\uparrow$} & \shortstack{Ink IoU\\$\uparrow$} \\
\midrule
Dense28 & 56.315 & $1.00\times$ & 0.0000 & 1.0000 & 1.0000 \\
\midrule
\shortstack[l]{U4 +\\condition-Ink8} & \textbf{8.161} & \textbf{$6.90\times$} & \textbf{0.02016} & \textbf{0.97104} & \textbf{0.64768} \\
U4 + Random & 8.181 & $6.88\times$ & 0.02886 & 0.95998 & 0.52594 \\
\shortstack[l]{U4 +\\Attention+age} & 8.210 & $6.86\times$ & 0.02650 & 0.96301 & 0.55671 \\
U4 + ToCa~\cite{zou2025toca} & 8.362 & $6.73\times$ & 0.03180 & 0.95548 & 0.53044 \\
U4 + DuCa~\cite{zou2024duca} & 10.115 & $5.57\times$ & 0.03585 & 0.95451 & 0.53406 \\
\bottomrule
\end{tabular}
\end{comparisontablefit}
\end{table}

  \subsection{User Study}
  \label{sec:user_study}
  \input{sections/human_main}
  \input{results/human_preference_float}

 \subsection{Qualitative Results and Applications}
\label{sec:qualitative_applications}

Figure~\ref{fig:benchmark} compares full-page generations across clerical script, densely written running-regular script, and freer calligraphic styles. Unguided GPT-Image-2 and Seedream-5 suffer from substantial column drift (red dashed boxes) and character omissions or substitutions (blue boxes), while open-weight baselines (OmniGen2, BAGEL) produce corrupted glyphs and disregard layout structure. Conditioning proprietary models on our Planner brings their column placements closer to the target layout, illustrating how explicit layout planning can improve spatial alignment. However, GPT-Image-2 still introduces character errors (top row) and Seedream-5 reverts toward canonical strokes (top row). In contrast, Dense CalliCanvas faithfully reproduces reference brushwork and passage-level column rhythm.

\begin{figure*}[!b]
\centering
\includegraphics[width=\textwidth]{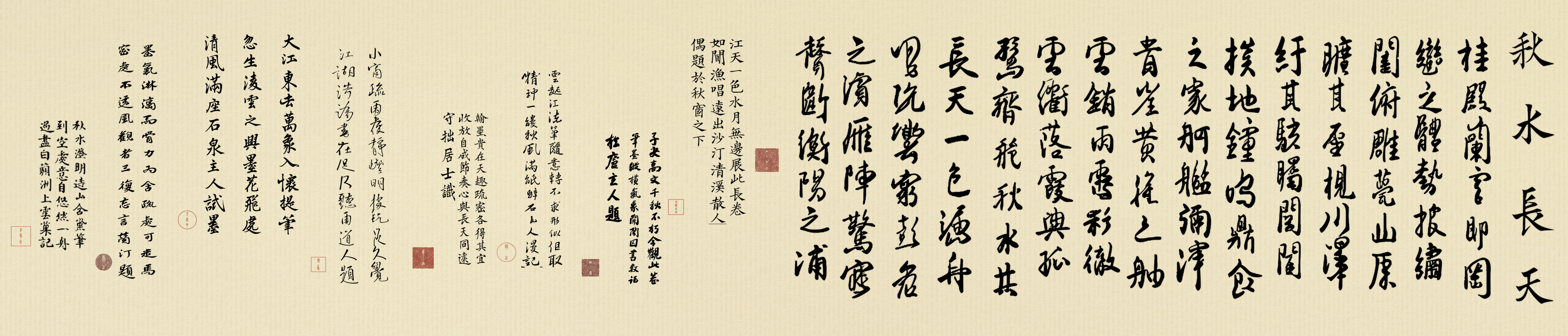}
\caption{Multi-reference long-scroll composition with titles, passages, and colophons in different calligraphic styles.}
\label{fig:applications-scroll}
\end{figure*}

Beyond single-style passages, pairing CalliCanvas with a VLM for passage-to-region and style-reference assignment enables multi-reference handscroll creation (Fig.~\ref{fig:applications-scroll}), with large running-script main passages alongside smaller, multi-column colophons rendered in distinct calligraphic styles.

  \input{figures/benchmark}

\begin{figure*}[!b]
\usebox{\benchmarkfigurebox}
\end{figure*}

%% file: results/main_table.tex
\begin{table*}[!t]
\centering
\caption[]{\protect\input{results/main_table_caption}\unskip}
\label{tab:main}
\label{tab:main_results}
\small
\setlength{\tabcolsep}{1.65pt}
\renewcommand{\arraystretch}{1.0}
\begin{tabular}{@{}lrrrrrrrrrrrr@{}}
\toprule
& \multicolumn{6}{c}{\textbf{Simple (212 pages)}} & \multicolumn{6}{c}{\textbf{Complex (135 pages)}} \\
\cmidrule(lr){2-7}\cmidrule(lr){8-13}
Method & \shortstack{ACC\\(\%) $\uparrow$} & \shortstack{Box IoU\\$\uparrow$} & \shortstack{Ink IoU\\$\uparrow$} & \shortstack{LPIPS\\$\downarrow$} & \shortstack{Style\\Pref. for\\ours (\%)} & \shortstack{Layout\\Pref. for\\ours (\%)} & \shortstack{ACC\\(\%) $\uparrow$} & \shortstack{Box IoU\\$\uparrow$} & \shortstack{Ink IoU\\$\uparrow$} & \shortstack{LPIPS\\$\downarrow$} & \shortstack{Style\\Pref. for\\ours (\%)} & \shortstack{Layout\\Pref. for\\ours (\%)} \\
\midrule
\rowcolor{categoryproprietary}
GPT-Image-2.6~\cite{GPTImage26} & \underline{92.41} & 0.0703 & 0.0325 & 0.3184 & 87.03 & 92.33 & \textbf{91.20} & 0.0416 & 0.0323 & 0.3046 & 85.00 & 95.00 \\
\rowcolor{categoryproprietary}
GPT-Image-2~\cite{GPTImage2} & \textbf{92.65} & 0.0461 & 0.0209 & 0.3344 & 77.36 & 96.70 & \underline{90.65} & 0.0329 & 0.0164 & 0.3226 & 80.56 & 95.56 \\
\rowcolor{categoryproprietary}
Seedream-5~\cite{seedream2026} & 90.44 & 0.1632 & 0.0489 & 0.2821 & 70.52 & 87.97 & 88.45 & 0.1442 & 0.0440 & 0.2657 & 80.37 & 85.37 \\
\rowcolor{categoryopen}
SenseNova-U1.5-8B-MoT~\cite{sensenovaU15} & 72.80 & 0.0563 & 0.0237 & 0.3563 & 85.38 & 95.75 & 81.22 & 0.0338 & 0.0162 & 0.3461 & 88.89 & 94.07 \\
\rowcolor{categoryproprietary}
NanoBanana 2.1~\cite{NanoBanana21} & 69.63 & 0.1186 & 0.0456 & 0.3425 & 88.68 & 96.23 & 70.83 & 0.1013 & 0.0418 & 0.3267 & 91.85 & 97.78 \\
\rowcolor{categoryopen}
Qwen-Image-Edit-2511~\cite{qwenimageedit2511} & -9.18 & 0.0931 & 0.0389 & 0.7024 & 91.51 & 98.35 & -4.33 & 0.0947 & 0.0407 & 0.6066 & 89.26 & 98.52 \\
\rowcolor{categoryopen}
FLUX.2-dev~\cite{flux2dev} & -20.67 & 0.0891 & 0.0379 & 0.5248 & 82.19 & 97.64 & -18.03 & 0.0939 & 0.0406 & 0.5026 & 82.22 & 98.52 \\
\rowcolor{categoryopen}
OmniGen2~\cite{wu2025omnigen2} & -29.20 & 0.0510 & 0.0337 & 0.4792 & 98.35 & 100.00 & -49.49 & 0.0463 & 0.0306 & 0.4953 & 98.89 & 100.00 \\
\rowcolor{categoryopen}
BAGEL-7B-MoT~\cite{deng2025bagel} & -47.32 & 0.0549 & 0.0333 & 0.7443 & 98.35 & 100.00 & -57.02 & 0.0328 & 0.0291 & 0.7383 & 98.15 & 99.63 \\
\midrule
\rowcolor{categoryours}
CalliCanvas (dense) & 88.92 & \textbf{0.4460} & \textbf{0.1150} & \underline{0.1574} & --- & --- & 82.00 & \textbf{0.3990} & \textbf{0.1137} & \underline{0.1570} & --- & --- \\
\rowcolor{categoryours}
CalliCanvas (sparse) & 91.37 & \underline{0.4443} & \underline{0.1098} & \textbf{0.1569} & --- & --- & 85.97 & \underline{0.3970} & \underline{0.1113} & \textbf{0.1559} & --- & --- \\
\bottomrule
\end{tabular}
\vspace{2pt}
\par\noindent\colorbox{categoryproprietary}{Proprietary}\quad
\colorbox{categoryopen}{Open-weight}\quad
\colorbox{categoryours}{CalliCanvas}
\end{table*}

%% file: results/main_table_caption.tex
\textbf{Results by reference script on 347 shared pages.}
 Preferences favor Dense CalliCanvas. Bold/underline marks best/second-best.

%% file: sections/human_main.tex
Two blinded questionnaires compare CalliCanvas with
GPT-Image-2.6 and Seedream-5 on ten cases from CalliCanvasBench,
with 40 and 18 participants, respectively. CalliCanvas
achieves clear preference advantages over both models,
demonstrating its superior overall fidelity to the reference.
Figure~\ref{fig:human-fidelity} presents the results.

%% file: results/human_preference_float.tex
\begin{figure}[!t]
\centering
\includegraphics[width=\linewidth]{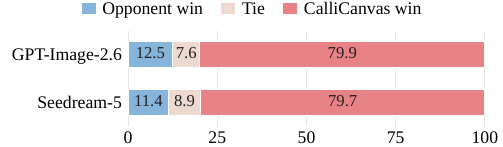}
\caption{\textbf{Human reference-fidelity preference (\%).} Bars show
page-averaged win/tie/loss fractions on ten shared pages.}
\label{fig:human-fidelity}
\label{fig:user_study}
\vspace{-2pt}  
\end{figure}

%% file: figures/benchmark.tex
\newsavebox{\benchmarkfigurebox}
\begin{lrbox}{\benchmarkfigurebox}
\begin{minipage}{\textwidth}
\captionsetup{type=figure}
\centering
\includegraphics[width=.98\linewidth]{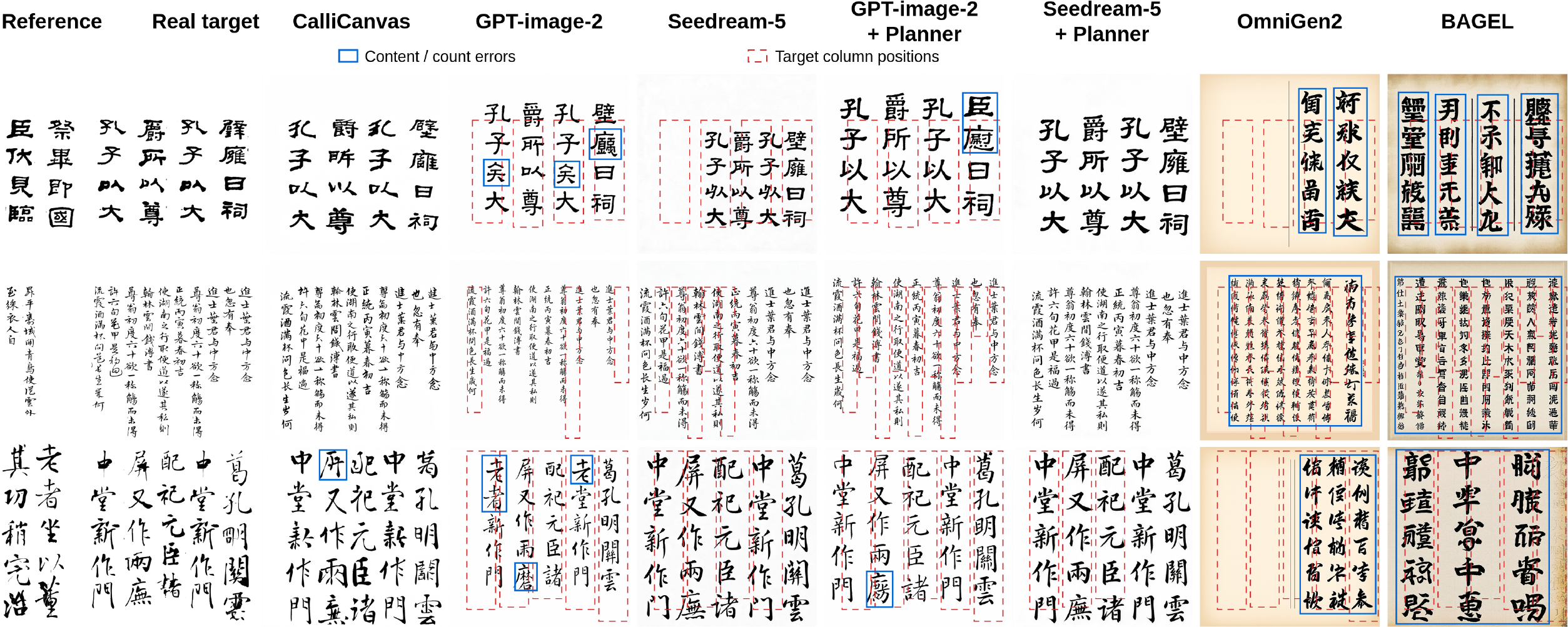}
\caption{\textbf{Complete-page comparison.} Blue boxes mark confirmed content/count errors; red dashed boxes mark real-target column regions where generated layout deviates.}

\label{fig:benchmark}
\end{minipage}
\end{lrbox}

%% file: sections/discussion.tex
\section{Discussion and Limitations}
\label{sec:limitations}

\paragraph{Discussion.}
Decoupling geometric layout planning from conditional flow matching enables coherent page-level layout organization while preserving continuous inter-character brushwork. The predicted layout also serves as a spatial prior for spatio-temporal token caching, illustrating a general paradigm in which explicit geometry guides both synthesis and compute allocation. 

\paragraph{Limitations.}
CalliCanvas assumes pre-specified column breaks and generates rectangular passages under a single reference style per pass. However, an LLM or simple layout rules can readily provide
  column breaks, while VLM-guided partitioning and composition enable multi-reference scrolls, as shown in Fig.~\ref{fig:applications-scroll}. 

\section{Conclusion}
\label{sec:conclusion}

We presented \textbf{CalliCanvas}, a Planner--Writer framework combining geometrically constrained layout prediction, flow-matching full-page synthesis, and layout-guided spatio-temporal caching ($6.90\times$ speedup). Trained via authentic column reassembly, connected-writing augmentation, and Diffusion-DPO, CalliCanvas outperforms GPT-Image-2.6 and Seedream-5 on our 347-case \textbf{CalliCanvasBench}, which we will release alongside our curated dataset.

%% file: sections/llm_usage.tex
\section*{LLM Usage Statement}
OpenAI Codex assisted with code development and debugging, experiment
orchestration, manuscript editing, literature lookup, and figure preparation.
Qwen3.8-flash was used for transcription, data checks, and glyph-correctness
preference-pair construction. GPT-6-astra provided automated pairwise
assessments.
Image-generation models were used as experimental methods and baselines,
as specified in the paper and supplementary material. The authors are
responsible for the submitted text, figures, code, and reported results.

%% file: supplement/appendix_all.tex
\input{contents}
\newpage
\newsavebox{\appendixtablebox}
\newenvironment{appendixtablefit}{%
  \begin{lrbox}{\appendixtablebox}%
}{%
  \end{lrbox}%
  \ifdim\wd\appendixtablebox>\linewidth
    \resizebox{\linewidth}{!}{\usebox{\appendixtablebox}}%
  \else
    \usebox{\appendixtablebox}%
  \fi
}
\newenvironment{supplementtable}{%
  \par\addvspace{6pt}\noindent
  \begin{minipage}{\linewidth}
  \captionsetup{type=table}
  \centering
}{%
  \end{minipage}\par\addvspace{6pt}
}
\makeatletter
\setlength{\@fptop}{0pt}
\setlength{\@fpsep}{8pt}
\setlength{\@fpbot}{0pt plus 1fil}
\setlength{\@dblfptop}{0pt}
\setlength{\@dblfpsep}{8pt}
\setlength{\@dblfpbot}{0pt plus 1fil}
\makeatother
\setcounter{topnumber}{8}
\setcounter{totalnumber}{10}
\setcounter{dbltopnumber}{8}
\renewcommand{\topfraction}{.95}
\renewcommand{\dbltopfraction}{.95}
\renewcommand{\textfraction}{.05}
\renewcommand{\floatpagefraction}{.75}
\renewcommand{\dblfloatpagefraction}{.75}
\setlength{\textfloatsep}{8pt plus 1pt minus 1pt}
\setlength{\dbltextfloatsep}{8pt plus 1pt minus 1pt}
\setlength{\intextsep}{6pt plus 1pt minus 1pt}
\input{sections/training_curriculum}

\FloatBarrier
\input{sections/data_construction}
\input{sections/benchmark_coverage}

\input{sections/benchmark_reliability}

\input{sections/benchmark_results}

\input{sections/script_generalization}
\input{sections/length_breakdown_supplement}

\input{sections/cursive_extension}
\FloatBarrier
\input{sections/supplement}
\FloatBarrier
\input{sections/evaluation_supplement}

\FloatBarrier
\section{Ablation Studies}
\input{sections/layout_ablation_supplement}

\input{sections/dpo_supplement}
\input{results/cache_supplement}
\input{sections/connectivity_supplement}
\FloatBarrier
\section{Extended Evaluation}
\input{appendix_additions}

\input{sections/length_acc_supplement}
\input{appendix_reference_count}
\FloatBarrier
\input{sections/additional_qualitative_comparisons}
\input{sections/handscroll_applications}
\FloatBarrier
\clearpage
\section{Supplementary LLM Usage Statement}
\label{sec:supp-llm-usage}
The main paper's LLM Usage Statement discloses the principal uses of
language models in this work. OpenAI Codex assisted with coding and
debugging, running experiments, literature searches, manuscript editing,
and figure preparation. We used Qwen3.8-flash for transcription, data
checks, and constructing preference pairs for glyph correctness, and
GPT-6-astra for automated pairwise assessments.

To check how the choice of evaluator affected our results, we repeated
the character accuracy evaluation with DeepSeek-flash as an independent
OCR model, both on the benchmark robustness subset and in the DPO ablation.
We also repeated the style preference evaluation with HY4 and Qwen3.8-Max
as additional judges.

During data preparation, we used Qwen3-VL-Plus to screen and transcribe
calligraphy columns, DeepSeek to screen part of the Randomized-Layout SFT
pool, and a FLUX-based model to clean scans. In the multi-reference
long-scroll demonstrations, Qwen3.8-Max helped plan the compositions.
\label{page:last-appendix}

%% file: supplement/contents.tex
\makeatletter
\section*{Contents}
\begingroup
\small
\setcounter{tocdepth}{2}
\@starttoc{stoc}
\endgroup
\let\supplementaddcontentsline\addcontentsline
\renewcommand{\addcontentsline}[3]{%
  \def\supplementtocfile{toc}%
  \def\supplementrequestedfile{#1}%
  \ifx\supplementrequestedfile\supplementtocfile
    \supplementaddcontentsline{stoc}{#2}{#3}%
  \else
    \supplementaddcontentsline{#1}{#2}{#3}%
  \fi
}
\makeatother
\par\medskip

%% file: supplement/sections/training_curriculum.tex
\section{Training Data and Settings}
\label{sec:supp-lineage}
\paragraph{Code, data, and model release.}
We will publicly release the training and inference code, CalliCanvasBench, the curated training dataset, and the trained Planner and Writer checkpoints.
\paragraph{Checkpoint notation.}
Randomized-Layout-SFT-8500 denotes the Writer after 8,500 Randomized-Layout SFT updates.
Layout-SFT-5000 and Layout-SFT-9000 denote checkpoints after 5,000 and 9,000 further updates in Authentic-Layout SFT, respectively.
DPO-500 and DPO-1000 denote checkpoints after 500 and 1,000 subsequent Diffusion-DPO updates from Layout-SFT-9000, respectively.
The final Writer used in the main comparisons is DPO-500.
\input{sections/training_data}
\input{sections/training_statistics}

\input{sections/planner_training}
\input{sections/writer_sft_training}
\input{sections/writer_dpo_training}

%% file: supplement/sections/training_data.tex
\subsection{Data Preparation}
\label{sec:supp-column-extraction}
\paragraph{Sources and scale.}
We collect scans from \href{http://www.9610.com/}{Shufa Kongjian (9610)}~\cite{shufakongjian9610} and
\href{https://www.ltfc.net/}{Zhonghua Zhenbao (LTFC)}~\cite{ltfc_archive}, complemented by
CalliBench~\cite{luo2025callireader} and UniCalli~\cite{xu2026unicalli} images. The source collection spans 55,433 original
images and 175,086 column records with 1,539,756 character-box annotations.
Stage-specific training pools are summarized in \Cref{tab:training-datasets}.

\begin{figure*}[t]
\centering
\input{figures/data_pipeline}
\caption{Real-calligraphy column construction. Source pages are cleaned, character boxes are grouped into columns, and quality-screened crops are transcribed independently. Matching transcripts with a length equal to the detected box count yield annotated columns for page reassembly. The panels show actual intermediate outputs; stage-specific pool sizes are reported in Table~\ref{tab:training-datasets}.}
\label{fig:column-pipeline}
\end{figure*}
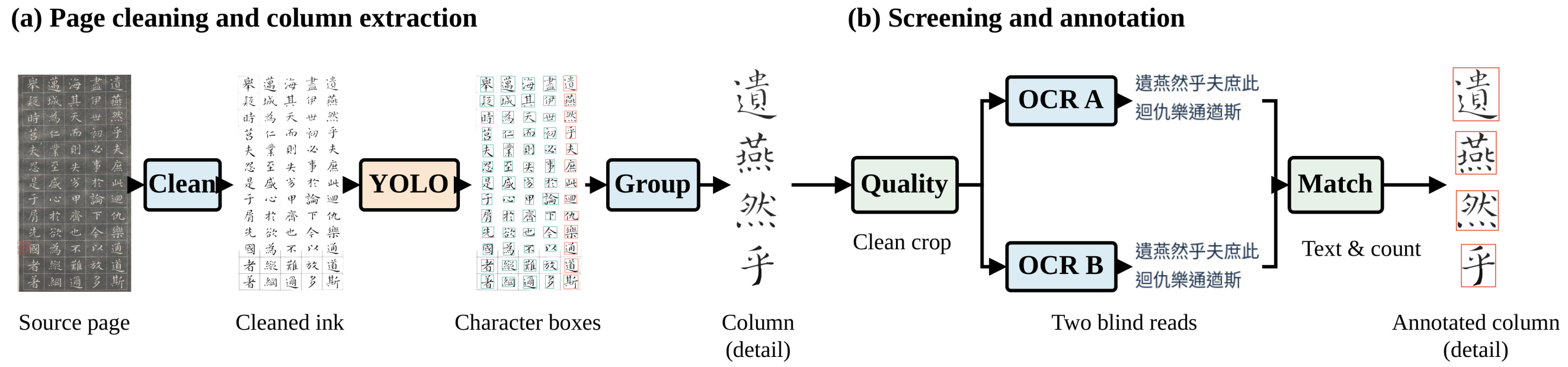

\paragraph{Page cleaning and column extraction.}
Image-based screening first removes non-calligraphy pages. A FLUX-based~\cite{bfl2026klein}
cleaner is prompted to remove paper texture, stains, and seals while
retaining character strokes and positions, followed by grayscale contrast
normalization. A frozen YOLOv10 detector~\cite{wang2024yolov10} localizes characters. Each box is
linked to a box above it with a compatible horizontal center, favoring
small vertical gaps and lateral offsets. Connected groups form columns;
characters are ordered top to bottom, and each column is cropped with its
boxes translated into crop coordinates.

\paragraph{Transcription and selection.}
For scan-derived columns, a quality classifier rejects severe blur,
truncation, mixed-column content, and residual stains. Two independent
Qwen3-VL-Plus~\cite{qwen3vlplus_docs} calls transcribe each retained crop with different prompts.
Both read only the image. After removing punctuation and whitespace, the
transcripts must match exactly and their length must equal the detected
box count. Characters are then assigned to the ordered boxes. Imported
labeled datasets retain their supplied annotations. Each column stores its
image, transcript, character boxes, and original-page identity for subsequent
page reassembly.

%% file: supplement/figures/data_pipeline.tex
\includegraphics[width=\textwidth]{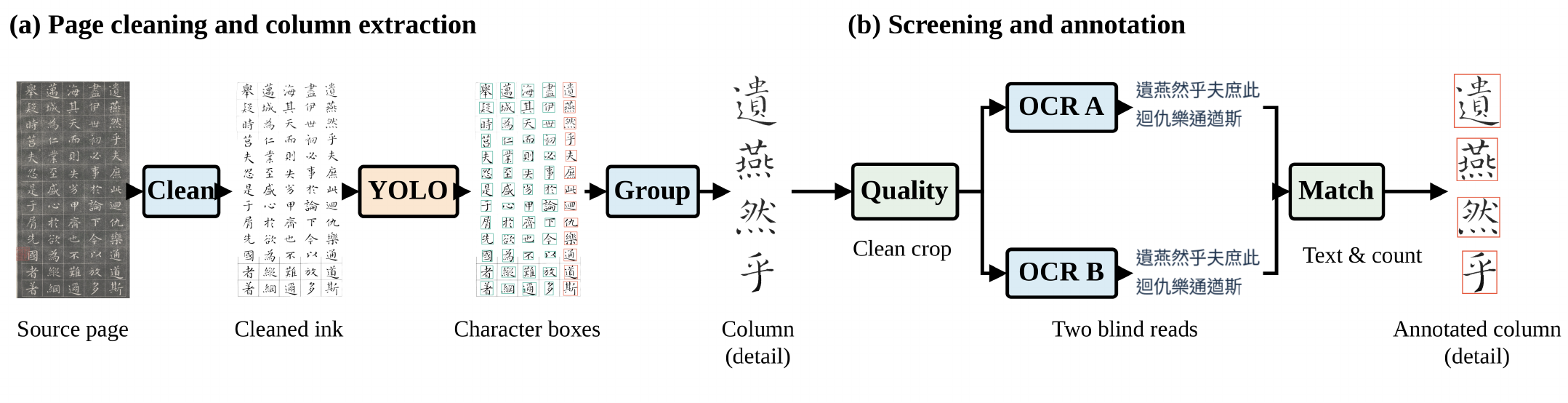}

%% file: supplement/sections/training_statistics.tex
\subsection{Training Data Statistics}
\begin{supplementtable}
\centering
\small
\caption{Training data by stage. Counts are pool sizes in the indicated units.
Target text is counted once per DPO pair. Planner counts include layout-only
augmentation. Dashes indicate unavailable or inapplicable statistics.}
\label{tab:training-datasets}
\setlength{\tabcolsep}{3pt}
\begin{appendixtablefit}
\begin{tabular}{@{}lrr@{}}
\toprule
Pool / split & Count & Originals \\
\midrule
\multicolumn{3}{@{}l}{\textit{Writer: Randomized-Layout SFT (pages)}} \\
Synthetic fonts & 100,000 & --- \\
Initial real reassembly & 100,000 & 45,364 \\
Filtered real reassembly & 100,000 & 27,617 \\
\midrule
\multicolumn{3}{@{}l}{\textit{Writer: Authentic-Layout SFT (pages)}} \\
Real reassembly / train & 47,373 & 6,968 \\
Real reassembly / validation & 2,597 & 377 \\
Connected-writing augmentation & 19,997 & --- \\
\midrule
\multicolumn{3}{@{}l}{\textit{Writer: accuracy-oriented DPO (pairs)}} \\
DPO & 500 & 500 \\
\midrule
\multicolumn{3}{@{}l}{\textit{Planner training (layouts)}} \\
Real + augmented / train & 97,389 & 6,968 \\
Real + augmented / validation & 5,097 & 377 \\
\bottomrule
\end{tabular}
\end{appendixtablefit}

\medskip
\setlength{\tabcolsep}{2pt}
\begin{appendixtablefit}
\begin{tabular}{@{}lrrrr@{}}
\toprule
Pool / split & \shortstack{Target\\chars.} & \shortstack{Distinct\\chars.} & \shortstack{Mean\\chars.} & \shortstack{Max\\chars.} \\
\midrule
Synthetic fonts & --- & --- & --- & --- \\
Random / initial real & 1,697,072 & 7,962 & 16.97 & 199 \\
Random / filtered real & 1,899,372 & 7,332 & 18.99 & 242 \\
Authentic-Layout / real train & 1,292,990 & 5,743 & 27.29 & 227 \\
Authentic-Layout / real validation & 75,911 & 2,151 & 29.23 & 136 \\
Authentic-Layout / connected & 513,976 & 5,067 & 25.70 & 222 \\
DPO & 9,898 & 1,976 & 19.80 & 120 \\
Planner / train & 15,681,319 & 5,743 & 161.02 & 1,284 \\
Planner / validation & 839,401 & 2,151 & 164.69 & 905 \\
\bottomrule
\end{tabular}
\end{appendixtablefit}
\end{supplementtable}
\input{results/training_dataset_statistics}

%% file: supplement/results/training_dataset_statistics.tex
Writer training uses three data groups: randomized-layout SFT with real
fragments and synthetic fonts (Randomized-Layout-SFT-8500), Authentic-Layout SFT
with real columns and connected-writing augmentation (Layout-SFT-9000), and
accuracy-oriented DPO (DPO-500).
Page assembly produced 50,000 instances from 7,347 source pages.
The Writer training and validation splits in \Cref{tab:training-datasets}
contain 49,970 instances from 7,345 source pages in total.
The 47,389 replayed layouts are counted separately for Planner training.

\begin{figure}[!htb]
\centering
\includegraphics[width=\linewidth]{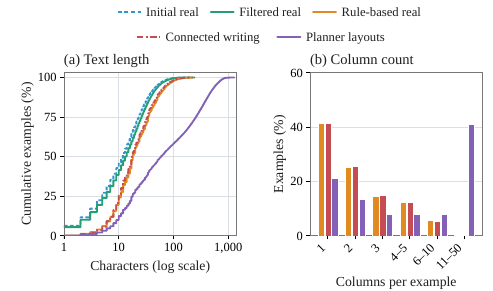}
\caption{Training-data distributions. (a) Cumulative target-text length for
the initial and filtered real pools of randomized-layout SFT, the real and
connected-writing pools of Authentic-Layout SFT, and Planner layouts.
(b) Target-column frequencies for Authentic-Layout SFT and the Planner.
Values are normalized within each pool. Planner examples include layout-only
augmentation.}
\label{fig:training-distributions}
\end{figure}

\Cref{fig:training-distributions} shows the target-text and column-count
distributions. The real reassembly pool for Authentic-Layout SFT has a
median of 18 target characters in two columns; the 90th percentiles are
59 characters and five columns.
Planner augmentation broadens the length distribution while reusing
the source character vocabulary.

%% file: supplement/sections/planner_training.tex
\subsection{Planner Training}
\paragraph{Data.}
Transcribed columns supply absolute widths, gaps, and within-column
centers for the Planner. Augmented layouts sample donor columns with
replacement from the same original page. Column widths and inter-column gaps are set to the
template medians. Character centers in donor columns
are scaled by the corresponding width ratio to keep
them within the page height. For each column count from 1 to 50,
we construct 1,000 training and 50 validation layouts. Together with
47,389 replayed layouts and 2,597 validation layouts, this gives
97,389 training and 5,097 validation layouts. 
\paragraph{Training.}
Training and validation have disjoint source pages and groups. Shared layers
initialize from a 25,000-update Planner; the horizontal output layer is reinitialized
and column capacity expanded to 50. AdamW~\cite{loshchilov2017adamw} learning rates are $10^{-5}$ for
shared layers and $10^{-4}$ for the new head, with weight decay $10^{-4}$
and gradient clipping at one. Update 5,250 of 6,000 is selected using
360 fixed validation layouts.

%% file: supplement/sections/writer_sft_training.tex
\subsection{Writer Supervised Fine-Tuning}
\subsubsection{Randomized-Layout SFT}
\paragraph{Data.}
Font-rendered glyphs and same-source authentic column fragments are placed
with varied positions and scales. The synthetic pool and each of the two
successive real pools contain 100,000 pages.
\paragraph{Training.}
The Writer receives 1,000 synthetic-only updates, followed by a 1:1
synthetic/real mixture through cumulative update 8,500. At update 4,000,
the filtered real pool replaces the initial real pool; the synthetic pool
is shared throughout. Mixed randomized-layout SFT
uses LoRA rank and alpha 256, AdamW8bit~\cite{dettmers2021optimizers}, batch size eight, and learning rate
$5\times10^{-5}$. A $256^2$ single-character reference and $1024^2$ Heiti
layout condition a $1024^2$ output.

\subsubsection{Authentic-Layout SFT}
\label{sec:supp-data-construction}
\paragraph{Real-column reassembly.}
Registration to source slots splits usable runs at missing columns,
large gaps, or scale changes. Contiguous windows of 3--18 slots provide two
rightmost columns for the reference strip and target columns to their left.
The fixed-width strip contains the full column nearest the target and at
least a visible portion of its neighbor.
A shared scale preserves within-column aspect ratios and character
positions; mean source widths, top offsets, and gaps define the common
placement frame. Only complete target columns fitting the square are used.
The Heiti guide is compiled from the transformed annotations.
\paragraph{Connected-writing augmentation.}
The synthetic pool contains 19,997 examples with 513,976 target characters
in 46,291 columns and 5,067 distinct characters: 13,330 cursive and 6,667
running-script examples.
We synthesize inter-character joins by selecting position-ranked stroke endpoints and reshaping the local contours at both ends into a smooth connection.
Fifteen connection settings provide variation. Font-coverage
substitutions are applied consistently to reference text, target text,
synthetic ink, and guide.
\paragraph{Training.}
Starting from Randomized-Layout-SFT-8500, adaptation uses real reassembled pages for
5,000 updates, followed by 4,000 updates with a 70:30 real/connected-writing
mixture. Both phases use $2\times10^{-5}$ learning rate and effective batch
size four, with a fresh optimizer and 100 warmup updates at the start of
adaptation. The reference contains two columns at $512\times1024$;
guide and target are $1024^2$. Layout-SFT-9000 thus comprises 9,000 updates after
Randomized-Layout-SFT-8500.

\paragraph{Adapter configuration.}
The Writer's LoRA adapters target the image-stream attention Q/K/V
and output projections in all eight dual-stream blocks, and the
fused QKV/MLP and output projections in all 24 single-stream blocks.

%% file: supplement/sections/writer_dpo_training.tex
\subsection{Writer Accuracy-Oriented DPO}
\label{sec:supp-runtime}
\paragraph{Pair construction.}
Layout-SFT-9000 generates two candidates per training condition with two
preassigned seeds and 28 sampling steps. The candidates share reference,
text, and guide. Qwen3.8-flash~\cite{qwenmodelstudio2026} receives the Heiti layout and the candidates
in randomized order, with thinking disabled and temperature zero. The VLM evaluates glyph correctness and legibility to assign preference labels. A five-member expert team then screens the pairs, retaining only those whose preference labels they judge
  to be correct.
We use 500 preference pairs for DPO training, with
DPO-500 and DPO-1000 corresponding to one and two
passes over the same pool, respectively. Test images
are excluded from preference construction and
checkpoint selection.

\paragraph{Training objective.}
For preferred and rejected latents $z^+$ and $z^-$, use common noise
$\epsilon$, level $\sigma$, and condition $x$:
\begin{equation}
\begin{aligned}
z_\sigma^\pm&=(1-\sigma)z^\pm+\sigma\epsilon,\\
\ell_\theta^\pm&=D^{-1}
\|v_\theta(z_\sigma^\pm,\sigma;x)-(\epsilon-z^\pm)\|_2^2,\\
\Delta_\theta&=\ell_\theta^+-\ell_\theta^-,\\
\mathcal L_{\mathrm{DPO}}&=-\log\operatorname{sigmoid}
\big[-\tfrac{\beta}{2}(\Delta_\theta-\Delta_{\mathrm{ref}})\big].
\end{aligned}
\label{eq:pair-errors}
\end{equation}
The reference adapter stays fixed; both policy branches share latent
noise and conditions. Here $\sigma$ runs from the image toward noise.

\paragraph{Training settings.}
DPO uses AdamW8bit with a constant learning rate of $5\times10^{-6}$,
optimizer betas $(0.9,0.999)$, weight decay $0.01$, and gradient-norm
clipping at $1$. We set $\beta=5000$ and use one preference pair per
update without gradient accumulation. LoRA rank and alpha remain
$256$, and the noise level is sampled uniformly from $(0,1)$.

%% file: supplement/sections/data_construction.tex
\begin{figure*}[t]
\centering
\includegraphics[width=\textwidth]{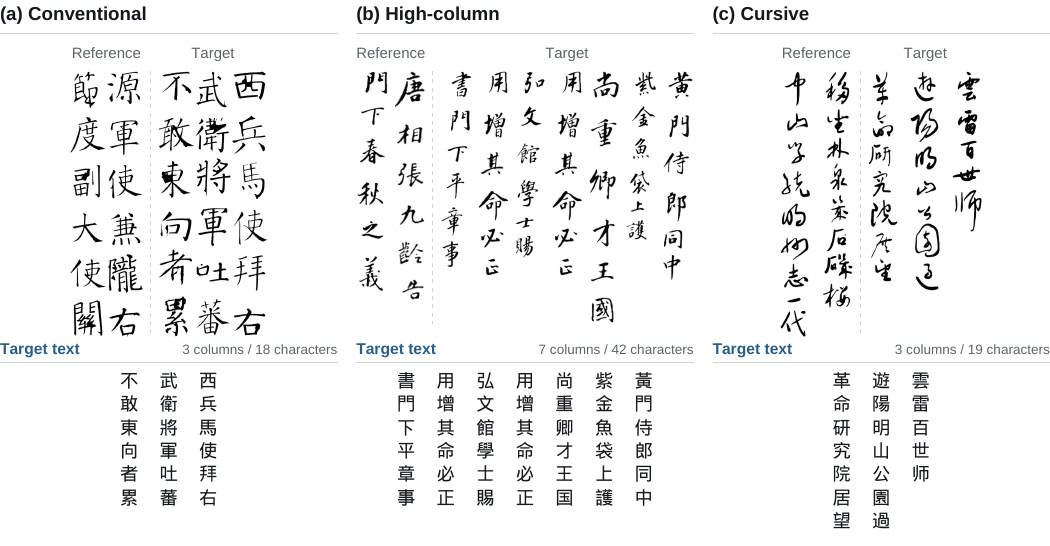}
\caption{CalliCanvasBench examples: conventional, high-column, and cursive
cases. Each panel shows the two-column reference, the assembled target,
and its complete target text in right-to-left column order. Outer blank
margins are cropped for display; reference and target share one scale
within each panel.}
\label{fig:supp-benchmark-examples}
\end{figure*}

\section{CalliCanvasBench}\label{sec:supp-benchmark}
\subsection{Construction and Quality Control}
\label{sec:supp-benchmark-construction}

CalliCanvasBench contains 347 assembled cases from distinct source images:
224 conventional, 75 high-column, and 48 additional cursive or
running-cursive cases. Following page assembly, experts screen the pages
for quality and annotation accuracy, retaining only those that pass both checks.
The additional cursive pages belong to the complex-script group. Column verification follows
Sec.~\ref{sec:supp-column-extraction}, using Qwen3.8-flash~\cite{qwenmodelstudio2026} for both
transcriptions. Reference and target columns each contain at least four
characters.

\paragraph{Page assembly.}
Each case uses verified columns from one source page, with the two
rightmost selected columns serving as references. Conventional targets
retain source order without repetition, usually as a contiguous run;
six cases use nonadjacent columns. Mean source widths, top offsets, and gaps define the
placement frame and shared scale, as in training. Each conventional case contains at
least two target columns and 12 target characters. To accommodate scarce
clean cursive columns and high-column examples, we also allow nonadjacent
source columns. Cursive targets retain source order without repetition,
with at least two target columns and eight characters.

For high-column cases, the two rightmost verified source columns are
reserved as references. Widths and top offsets come from verified slots,
and gaps average adjacent detected slots. A shared scale follows source-page
height, the tallest column, and reference-strip capacity; only vertically
fitting targets are eligible, and these dimensions remain fixed. We use
the largest feasible target count, sampling without replacement when
possible; otherwise, each eligible column is used once before distinct
second copies are sampled. Targets are randomly ordered without adjacent
identical source columns. Each case has at least four target columns and
fills at least 80\% of its source-derived horizontal capacity.
Each source column appears at most twice, with
repeated sources accounting for at most 50\% of target positions, counting
both copies. Reference and target source columns never overlap; target
text follows the selected right-to-left column order and top-to-bottom
order within each column. Figure~\ref{fig:supp-benchmark-examples} shows
three examples with their reference images, target texts, and target pages.

%% file: supplement/sections/benchmark_coverage.tex
\subsection{Coverage and Source Separation}
\paragraph{Benchmark composition.}
Tables~\ref{tab:dataset-statistics} and~\ref{tab:dataset-sources} summarize target composition and source collections. Construction groups have overlapping column-count ranges. Catalog records identify 87 writers on 249 pages; 98 pages are unattributed or have ambiguous attribution. Collection compilers and text authors are distinguished from writers.

\begin{figure}[!htb]
\centering
\includegraphics[width=\linewidth]{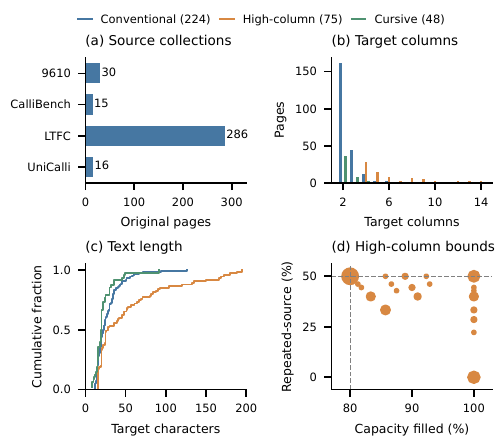}
\caption{Benchmark distributions. (a) Source collections.
(b) Target-column counts. (c) Cumulative target-text lengths.
(d) High-column occupancy versus repeated-source fraction; marker area
indicates page count. Dashed lines mark the 80\% occupancy minimum and
50\% repetition maximum.}
\label{fig:dataset-distributions}
\end{figure}
\FloatBarrier
\input{results/dataset_statistics}
\paragraph{Source separation.}
For each page we enumerate its catalog entries and normalize author aliases,
work titles, and work-family keys. Source selection prioritizes work-level
separation; when reliable work metadata is unavailable, it falls back to exact
source-page matching. All 347 pages have zero exact source-image overlap with
the indexed Writer, DPO, and Planner sources.

 Table~\ref{tab:overlap-audit} reports character and writer overlap,
  together with results on the 75 pages whose named writers have no
  match in the indexed training sources. CalliCanvas retains the highest
  Box and Ink IoU and the lowest LPIPS among the compared methods
  on this subset. Dense CalliCanvas is also preferred over every baseline in both
  style and layout on this subset.
\input{results/overlap75}

%% file: supplement/results/dataset_statistics.tex
\begin{supplementtable}
\centering\small
\caption{Benchmark statistics. Each case uses a distinct original image and two reference columns disjoint from its target source columns. Cursive pages belong to the complex-script group.}
\label{tab:dataset-statistics}
\setlength{\tabcolsep}{2pt}
\begin{appendixtablefit}
\begin{tabular}{@{}lrrrr@{}}
\toprule
 & Conventional & High-column & Cursive & Total \\
\midrule
Original pages & 224 & 75 & 48 & 347 \\
Target columns & 542 & 473 & 114 & 1,129 \\
Target characters & 6,085 & 3,969 & 1,080 & 11,134 \\
Distinct characters & 1,751 & 1,272 & 663 & 2,341 \\
\shortstack[l]{Mean\\columns/page} & 2.42 & 6.31 & 2.38 & 3.25 \\
\shortstack[l]{Mean\\characters/page} & 27.17 & 52.92 & 22.50 & 32.09 \\
\shortstack[l]{Median\\characters/page} & 23 & 28 & 19.5 & 22 \\
\shortstack[l]{Characters/column\\(range)} & 4--26 & 4--20 & 4--18 & 4--26 \\
\bottomrule
\end{tabular}
\end{appendixtablefit}
\end{supplementtable}

\begin{supplementtable}
\centering\small
\caption{Benchmark source distribution. Counts denote original images.}
\label{tab:dataset-sources}
\setlength{\tabcolsep}{2pt}
\begin{appendixtablefit}
\begin{tabular}{@{}lrrrr@{}}
\toprule
Collection & Conventional & High-column & Cursive & Total \\
\midrule
\shortstack[l]{Shufa Kongjian\\(9610)} & 20 & 10 & 0 & 30 \\
CalliBench & 9 & 6 & 0 & 15 \\
LTFC & 179 & 59 & 48 & 286 \\
UniCalli & 16 & 0 & 0 & 16 \\
\midrule
Total & 224 & 75 & 48 & 347 \\
\bottomrule
\end{tabular}
\end{appendixtablefit}
\end{supplementtable}

\begin{supplementtable}
\centering\small
\caption{Writer attribution in the 347-page benchmark.}
\label{tab:writer-attribution}
\setlength{\tabcolsep}{2pt}
\begin{appendixtablefit}
\begin{tabular}{@{}lrr@{}}
\toprule
Attribution category & Writers & Pages \\
\midrule
Named writers & 87 & 249 \\
\quad 17 pages/writer & 1 & 17 \\
\quad 12 pages/writer & 1 & 12 \\
\quad 11 pages/writer & 2 & 22 \\
\quad 8 pages/writer & 4 & 32 \\
\quad 7 pages/writer & 1 & 7 \\
\quad 6 pages/writer & 4 & 24 \\
\quad 5 pages/writer & 3 & 15 \\
\quad 4 pages/writer & 7 & 28 \\
\quad 3 pages/writer & 7 & 21 \\
\quad 2 pages/writer & 14 & 28 \\
\quad 1 page/writer & 43 & 43 \\
Unattributed / ambiguous & --- & 98 \\
\midrule
Total & --- & 347 \\
\bottomrule
\end{tabular}
\end{appendixtablefit}
\end{supplementtable}

\paragraph{Distributions.}
  \Cref{fig:dataset-distributions} summarizes the benchmark's source
  composition, target-column counts, and text-length distributions.
  High-column cases average 6.31 target columns and 52.92 characters,
  compared with 2.42 columns and 27.17 characters for conventional cases,
  extending evaluation to layouts with more columns and longer passages.
  Across the benchmark, individual columns contain 4--26 characters,
  and target texts cover 2,341 distinct characters.

%% file: supplement/results/overlap75.tex
\begin{supplementtable}
\centering\small
\caption{Character and writer overlap in CalliCanvasBench. Preference percentages favor Dense CalliCanvas.}
\label{tab:overlap-audit}
\setlength{\tabcolsep}{3pt}
\textbf{(a) Overlap statistics: all 347 pages}
\par\smallskip
\begin{appendixtablefit}
\begin{tabular}{@{}lrr@{}}
\toprule
Reference--target characters & Occurrences & Share (\%) \\
\midrule
Present in the same case's reference & 1,373 & 12.33 \\
Absent from the same case's reference & 9,761 & 87.67 \\
\midrule
Writer overlap with training sources & Pages & Share (\%) \\
\midrule
Matched writer & 174 & 50.14 \\
Named writer without a match & 75 & 21.61 \\
Unattributed / ambiguous & 98 & 28.24 \\
\bottomrule
\end{tabular}
\end{appendixtablefit}
\par\medskip
\textbf{(b) Results on the 75 pages without a writer match}
\par\smallskip
\setlength{\tabcolsep}{1.2pt}
\begin{appendixtablefit}
\begin{tabular}{@{}lrrrrrr@{}}
\toprule
Method & \shortstack{ACC\\(\%) $\uparrow$} & \shortstack{Box\\IoU $\uparrow$} & \shortstack{Ink\\IoU $\uparrow$} & \shortstack{LPIPS\\$\downarrow$} & \shortstack{Style\\Pref. (\%)} & \shortstack{Layout\\Pref. (\%)} \\
\midrule
GPT-Image-2.6 & 92.19 & 0.0241 & 0.0167 & 0.2875 & 90.67 & 93.67 \\
GPT-Image-2 & 93.06 & 0.0145 & 0.0105 & 0.2953 & 80.00 & 97.33 \\
Seedream-5 & 89.81 & 0.0939 & 0.0344 & 0.2453 & 82.67 & 90.67 \\
\shortstack[l]{SenseNova-\\U1.5-8B-MoT} & 65.66 & 0.0198 & 0.0094 & 0.3000 & 95.33 & 98.67 \\
\shortstack[l]{NanoBanana\\2.1} & 65.84 & 0.0471 & 0.0278 & 0.3379 & 90.67 & 97.33 \\
\shortstack[l]{Qwen-Image-\\Edit-2511} & -15.53 & 0.0379 & 0.0229 & 0.7162 & 95.33 & 98.67 \\
FLUX.2-dev & -24.26 & 0.0429 & 0.0247 & 0.5320 & 85.33 & 99.00 \\
OmniGen2 & -24.20 & 0.0223 & 0.0225 & 0.4635 & 100.00 & 100.00 \\
\shortstack[l]{BAGEL-\\7B-MoT} & -48.91 & 0.0185 & 0.0193 & 0.7601 & 99.33 & 100.00 \\
\midrule
\shortstack[l]{CalliCanvas\\(dense)} & 88.79 & 0.4464 & 0.1141 & 0.0951 & -- & -- \\
\shortstack[l]{CalliCanvas\\(sparse)} & 91.80 & 0.4435 & 0.1056 & 0.0951 & -- & -- \\
\bottomrule
\end{tabular}
\end{appendixtablefit}
\par\smallskip
\raggedright
The 75-page subset contains 26 named writers and 3,355 target characters.
\end{supplementtable}

%% file: supplement/sections/benchmark_reliability.tex
\subsection{Evaluation Reliability}
\input{sections/ocr_robustness}

\input{sections/independent_ocr}
\input{sections/preference_robustness}

\subsubsection{Human Evaluation}
\label{sec:supp-human}
\input{sections/human_evaluation}

%% file: supplement/sections/ocr_robustness.tex
\subsubsection{OCR Robustness}
\label{sec:supp-ocr-robustness}
We compare five recognizer configurations on a fixed 100-page subset
of CalliCanvasBench containing 2,971 target characters, keeping detections,
glyph crops, reading order, and ACC computation unchanged. Alongside
Qwen3.8-flash~\cite{qwenmodelstudio2026} and
DeepSeek-flash~\cite{deepseekflash2026}, we evaluate PP-OCRv5\footnote{PaddleOCR:
\url{https://github.com/PaddlePaddle/PaddleOCR}.} and EasyOCR\footnote{EasyOCR:
\url{https://github.com/JaidedAI/EasyOCR}.} with separate traditional- and
simplified-Chinese configurations. Each recognizer reads the same glyph
crops without target-text hints or simplified/traditional normalization.

Table~\ref{tab:supp-ocr-robustness} shows that Qwen3.8-flash and
DeepSeek-flash yield closely aligned rankings across the 11 generation
configurations (Spearman $\rho=0.9818$). The low ACC of PP-OCRv5 and
EasyOCR even on authentic targets indicates limited recognition capability
for calligraphic glyphs under this protocol. We further validate
Qwen3.8-flash transcriptions with an independent calligraphy expert on
20 Dense-generated pages (574 target characters): ACC is 87.11\% before
and 91.29\% after expert correction.
\input{results/ocr_robustness}

%% file: supplement/results/ocr_robustness.tex
\begin{table*}[t]
\centering\small
\caption{OCR-based ACC (\%) on the same 100 CalliCanvasBench pages
(2,971 target characters). Only the recognizer is changed; detections,
glyph crops, and reading order are fixed. EasyOCR uses separate traditional
(Trad.) and simplified (Simp.) Chinese configurations. Bold marks the best
generation result in each column; the real target is a recognition control.}
\label{tab:supp-ocr-robustness}
\setlength{\tabcolsep}{8pt}
\begin{tabular}{@{}lrrrrr@{}}
\toprule
Method & Qwen3.8-flash & DeepSeek-flash & PP-OCRv5 & EasyOCR (Trad.) & EasyOCR (Simp.) \\
\midrule
CalliCanvas (Dense) & 86.87 & 77.35 & 40.96 & 24.37 & 21.91 \\
CalliCanvas (Sparse) & 90.44 & 81.08 & 43.76 & 25.18 & 23.56 \\
\midrule
GPT-Image-2.6 & 92.29 & \textbf{89.46} & \textbf{62.87} & 40.12 & \textbf{34.63} \\
GPT-Image-2 & \textbf{92.80} & 88.22 & 47.26 & 29.32 & 26.29 \\
Seedream-5 & 90.21 & 85.80 & 56.65 & 39.92 & 33.93 \\
SenseNova-U1.5 & 77.55 & 73.68 & 50.19 & 24.64 & 19.45 \\
NanoBanana 2.1 & 70.51 & 69.67 & 57.15 & \textbf{43.32} & 34.03 \\
Qwen-Image-Edit-2511 & -10.20 & -10.50 & -24.84 & -35.07 & -37.43 \\
FLUX.2-dev & -24.13 & -25.21 & -40.36 & -42.28 & -42.65 \\
OmniGen2 & -33.05 & -33.22 & -32.99 & -33.39 & -33.39 \\
BAGEL & -58.23 & -59.21 & -58.67 & -59.85 & -59.51 \\
\midrule
Real target (control) & 81.15 & 69.27 & 32.04 & 17.17 & 14.37 \\
\bottomrule
\end{tabular}
\end{table*}

%% file: supplement/sections/independent_ocr.tex
\subsubsection{Independent DPO Evaluation}
  \label{sec:supp-independent-ocr}

  We reevaluate Authentic-Layout SFT and DPO-500 on the
  100-page stage-ablation set (Table~\ref{tab:ablation_data}), containing 3,428 target characters, using
  DeepSeek-flash~\cite{deepseekflash2026}, a different model
  family from Qwen used to select DPO preference pairs.
  We retain the original detections, glyph crops, transcription
  prompt, reading order, and ACC computation. Each crop is
  transcribed without target text or checkpoint identity.

  Table~\ref{tab:supp-independent-ocr} shows that the DPO
  gain persists under the independent evaluator:
  ACC increases by $15.58$ percentage points, with a
  95\% confidence interval of $[13.30,17.89]$ obtained
  from 10,000 paired bootstrap resamples over source pages.
  This supports an improvement that generalizes beyond
  the evaluator used for preference selection.

  \begin{supplementtable}
  \centering
  \small
  \caption{ACC (\%) before and after DPO across OCR evaluators.}
  \label{tab:supp-independent-ocr}
  \setlength{\tabcolsep}{5pt}
  \begin{appendixtablefit}
  \begin{tabular}{@{}lrr@{}}
  \toprule
  OCR evaluator & \shortstack{Authentic-Layout\\SFT} & DPO-500 \\
  \midrule
  Qwen3.8-flash & 73.75 & 86.17 \\
  DeepSeek-flash & 60.56 & 76.14 \\
  \bottomrule
  \end{tabular}
  \end{appendixtablefit}
  \end{supplementtable}

%% file: supplement/sections/preference_robustness.tex
\subsubsection{Preference Robustness}
\label{sec:supp-preference-robustness}
On the 100-page OCR-robustness subset, we compare GPT-6-astra~\cite{GPT6Astra},
Qwen3.8-Max~\cite{qwenmodelstudio2026}, and HY4\footnote{Tencent HY4:
\url{https://cloud.tencent.com/document/product/1823/132252}.}
using identical images, style prompts,
and both presentation orders. We score wins/ties/losses as 1/0.5/0,
average both orders per page, and weight pages equally. Qwen3.8-Max and HY4
95\% CIs use 10,000 page-bootstrap resamples.
HY4 evaluates all 1,800 comparisons at temperature zero.

All three evaluators favor CalliCanvas over all nine baselines
(Table~\ref{tab:supp-preference-robustness}), with every Qwen3.8-Max and HY4 CI
above 50\%. HY4 assigns ties to all 10 identical-image controls.
Preference magnitudes differ, while the GPT-Image-2.6 and
Seedream-5 comparisons agree in direction with human judgments
(Fig.~\ref{fig:human-fidelity}).
Across the nine opponents, Spearman correlations between evaluators'
preference scores are $0.7167$ (GPT-6-astra--Qwen3.8-Max), $0.7833$
(GPT-6-astra--HY4), and $0.9500$ (Qwen3.8-Max--HY4).
The corresponding Pearson correlations are $0.8038$, $0.7433$, and
$0.9769$, respectively.
\input{results/preference_robustness}

%% file: supplement/results/preference_robustness.tex
\begin{table*}[t]
\centering\small
\captionsetup{skip=2pt}
\caption{Style preference for CalliCanvas (\%) on the same 100 pages under three
evaluators. Intervals are 95\% page-bootstrap CIs.}
\label{tab:supp-preference-robustness}
\setlength{\tabcolsep}{8pt}
\begin{tabular}{@{}lrrrrr@{}}
\toprule
Opponent & GPT-6-astra & Qwen3.8-Max & Qwen 95\% CI & HY4 & HY4 95\% CI \\
\midrule
GPT-Image-2.6 & 88.25 & 64.50 & [57.50, 71.50] & 66.50 & [58.50, 74.00] \\
GPT-Image-2 & 76.50 & 70.00 & [63.00, 76.50] & 76.50 & [69.50, 83.00] \\
Seedream-5 & 76.00 & 65.50 & [59.00, 72.00] & 63.50 & [56.00, 71.00] \\
SenseNova-U1.5 & 84.50 & 79.00 & [72.50, 85.00] & 85.50 & [79.50, 90.50] \\
NanoBanana 2.1 & 88.00 & 83.50 & [77.50, 89.00] & 87.00 & [81.50, 92.00] \\
Qwen-Image-Edit-2511 & 91.50 & 91.00 & [86.00, 95.50] & 93.00 & [88.50, 97.00] \\
FLUX.2-dev & 81.50 & 82.50 & [75.50, 89.00] & 89.50 & [83.50, 95.00] \\
OmniGen2 & 100.00 & 95.50 & [92.50, 98.00] & 100.00 & [100.00, 100.00] \\
BAGEL & 98.00 & 97.00 & [93.50, 99.50] & 99.50 & [98.50, 100.00] \\
\bottomrule
\end{tabular}
\end{table*}

%% file: supplement/sections/human_evaluation.tex
The comparisons against GPT-Image-2.6 and Seedream-5 involve 40 and 18
participants, respectively, with ten page comparisons per participant.
Reference and candidates are shown side by side after Sauvola binarization~\cite{sauvola2000}
and ink-extent cropping, with a shared display scale.
 Each comparison asks:
``Overall, which generated result is more faithful to the reference
calligraphy?'' The options are A, B, comparable, and unable to judge.
Instructions ask evaluators to consider script style, brushwork, glyph
forms, stroke thickness, connections, spacing, and naturalness, rather than
substituting readability or attractiveness for fidelity. 

For each page, unsure responses are excluded.
Figure~\ref{fig:human-fidelity} reports the win, tie, and loss
percentages, each averaged equally over the ten pages.
Each submitted questionnaire corresponds to a distinct participant.

Against GPT-Image-2.6, the responses contain 316 CalliCanvas wins, 49 losses,
30 ties, and five unsure answers; against Seedream-5, they contain 143 wins,
20 losses, 16 ties, and one unsure answer.

\paragraph{Human--human direction agreement.}
Across the 20 page--opponent items, $81.6\%$ of pairs of decisive human
ratings agreed on preference direction, excluding
``comparable'' and ``unable to judge'' responses.

\newpage
\paragraph{Human--Astra direction agreement.}
Of the 20 page--opponent comparisons, three have neutral GPT-6-astra
scores of $0.5$ (two against GPT-Image-2.6 and one against Seedream-5).
Excluding these, human and GPT-6-astra preference directions agree in
$94.1\%$ ($16/17$) of comparisons, using human win--loss vote counts and
AB/BA-averaged automated scores above or below $0.5$.

\paragraph{Human Subjects and Ethics.}
This study involved only a short, voluntary questionnaire asking participants
to compare calligraphy images. It included no physical or psychological
intervention. An optional contact field was offered for a small participation
payment; contact information was not used in the preference analysis.
All participants provided informed consent before completing the questionnaire.
Given the nature of the study, no formal ethics review was sought.

%% file: supplement/sections/benchmark_results.tex
\newpage
\subsection{Full-Benchmark Results}

\paragraph{Overall comparison.}
Table~\ref{tab:overall100} complements the main table's script-group
breakdown by aggregating all 347 CalliCanvasBench pages for nine baselines
and the Dense and Sparse variants. It jointly reports OCR-based ACC,
perceptual similarity, layout alignment, and automated style and layout
preferences, using the protocols in Sec.~\ref{sec:supp-evaluation}.
Dense achieves Box IoU of 0.4277 and LPIPS of 0.1572, compared with
0.1558 and 0.2757 for Seedream-5, the strongest baseline on these two
metrics. The GPT-Image models and Seedream-5 score higher on OCR-based
ACC, whereas style and layout preferences favor Dense against all nine
baselines. This contrast shows why recognizable text and faithful
calligraphic reproduction are evaluated separately: higher OCR-based ACC
does not necessarily accompany better reference-style or layout fidelity.
\input{results/overall_benchmark_metrics}

\paragraph{Character count and page similarity.}
To assess the amount of rendered text and the similarity of the complete
page, Table~\ref{tab:additional_main_metrics} reports character-count MAE,
RGB PSNR, and RGB SSIM on the same 347 pages. Count MAE measures the
absolute difference between detected and target character counts;
PSNR and SSIM compare the
generated and target canvases at $1024\times1024$ without spatial alignment.
Sparse achieves the lowest Count MAE (0.49), highest PSNR (15.70\,dB),
and highest SSIM (0.8708); Dense follows with 0.58, 15.19\,dB, and 0.8676.
Both variants outperform all nine baselines on these measures. The count
results indicate closer preservation of the requested text quantity,
while the image scores support better reconstruction of the target page's
spatial appearance, complementing the perceptual comparison in
Table~\ref{tab:overall100}.
\input{results/additional_main_metrics}

\paragraph{Character placement and spacing.}
To dissect layout agreement, Table~\ref{tab:additional_layout_metrics}
evaluates normalized center and column-spacing errors (with unmatched
elements penalized), box F1 at IoU $\geq0.5$, and foreground Ink IoU on
the same outputs. Dense reduces Seedream-5's spacing error from 4.25\%
to 0.48\% and raises F1 from 10.10\% to 44.97\%. Sparse has slightly lower
positional errors but slightly lower F1 and Ink IoU. Both variants lead
all baselines across these diagnostics: the Box IoU advantage accompanies
more accurate placement and spacing, better box correspondence, and
closer foreground alignment.
\input{results/additional_layout_metrics}

%% file: supplement/results/overall_benchmark_metrics.tex
\begin{supplementtable}
\centering\small
\caption{Overall results on the same 347 pages for all eleven configurations. Preference percentages favor Dense CalliCanvas.}
\label{tab:overall100}
\setlength{\tabcolsep}{2pt}
\begin{appendixtablefit}
\begin{tabular}{@{}lrrrrr@{}}
\toprule
Method & \shortstack{ACC\\(\%) $\uparrow$} & \shortstack{LPIPS\\$\downarrow$} & \shortstack{Box IoU\\$\uparrow$} & \shortstack{Style\\Pref. for\\ours (\%)} & \shortstack{Layout\\Pref. for\\ours (\%)} \\
\midrule
GPT-Image-2.6 & \textbf{92.02} & 0.3131 & 0.0591 & 86.24 & 93.37 \\
GPT-Image-2 & \underline{92.00} & 0.3298 & 0.0410 & 78.60 & 96.25 \\
Seedream-5 & 89.79 & 0.2757 & 0.1558 & 74.35 & 86.96 \\
\shortstack[l]{SenseNova-\\U1.5-8B-MoT} & 75.54 & 0.3523 & 0.0475 & 86.74 & 95.10 \\
NanoBanana 2.1 & 70.02 & 0.3364 & 0.1118 & 89.91 & 96.83 \\
\shortstack[l]{Qwen-Image-\\Edit-2511} & -7.60 & 0.6652 & 0.0938 & 90.63 & 98.41 \\
FLUX.2-dev & -19.81 & 0.5162 & 0.0910 & 82.20 & 97.98 \\
OmniGen2 & -35.81 & 0.4855 & 0.0492 & 98.56 & 100.00 \\
BAGEL-7B-MoT & -50.48 & 0.7419 & 0.0463 & 98.27 & 99.86 \\
\midrule
\shortstack[l]{CalliCanvas\\(dense)} & 86.66 & \underline{0.1572} & \textbf{0.4277} & --- & --- \\
\shortstack[l]{CalliCanvas\\(sparse)} & 89.61 & \textbf{0.1565} & \underline{0.4259} & --- & --- \\
\bottomrule
\end{tabular}
\end{appendixtablefit}
\end{supplementtable}

%% file: supplement/results/additional_main_metrics.tex
\begin{supplementtable}
\centering\small
\caption{Additional character-count and image-fidelity metrics on the 347-page benchmark. PSNR is in dB.}
\label{tab:additional_main_metrics}
\setlength{\tabcolsep}{2pt}
\begin{appendixtablefit}
\begin{tabular}{@{}lrrr@{}}
\toprule
Method & \shortstack{Count\\MAE $\downarrow$} & PSNR $\uparrow$ & SSIM $\uparrow$ \\
\midrule
GPT-Image-2.6 & 0.66 & 13.54 & 0.8259 \\
GPT-Image-2 & 0.83 & 14.17 & 0.8410 \\
Seedream-5 & 1.48 & 13.65 & 0.8250 \\
\shortstack[l]{SenseNova-\\U1.5-8B-MoT} & 2.65 & 12.91 & 0.8248 \\
NanoBanana 2.1 & 5.15 & 11.56 & 0.7926 \\
\shortstack[l]{Qwen-Image-\\Edit-2511} & 16.76 & 5.50 & 0.4337 \\
FLUX.2-dev & 18.09 & 10.86 & 0.7539 \\
OmniGen2 & 17.59 & 10.50 & 0.7595 \\
BAGEL-7B-MoT & 18.85 & 9.20 & 0.5538 \\
\midrule
\shortstack[l]{CalliCanvas\\(dense)} & \underline{0.58} & \underline{15.19} & \underline{0.8676} \\
\shortstack[l]{CalliCanvas\\(sparse)} & \textbf{0.49} & \textbf{15.70} & \textbf{0.8708} \\
\bottomrule
\end{tabular}
\end{appendixtablefit}
\end{supplementtable}

%% file: supplement/results/additional_layout_metrics.tex
\begin{supplementtable}
\centering\small
\caption{Additional layout-fidelity metrics on the same 347 pages. Center and Spacing errors are normalized by page diagonal and width, respectively. F1@0.5 measures box matching at IoU $\geq0.5$.}
\label{tab:additional_layout_metrics}
\setlength{\tabcolsep}{2pt}
\begin{appendixtablefit}
\begin{tabular}{@{}lrrrr@{}}
\toprule
Method & \shortstack{Center\\Error\\(\%) $\downarrow$} & \shortstack{Spacing\\Error\\(\%) $\downarrow$} & \shortstack{F1@0.5\\(\%) $\uparrow$} & \shortstack{Ink IoU\\$\uparrow$} \\
\midrule
GPT-Image-2.6 & 13.89 & 4.01 & 6.38 & 0.0324 \\
GPT-Image-2 & 19.02 & 4.40 & 3.11 & 0.0192 \\
Seedream-5 & 13.79 & 4.25 & 10.10 & 0.0470 \\
\shortstack[l]{SenseNova-\\U1.5-8B-MoT} & 31.06 & 11.68 & 3.68 & 0.0207 \\
NanoBanana 2.1 & 21.50 & 19.02 & 6.49 & 0.0441 \\
\shortstack[l]{Qwen-Image-\\Edit-2511} & 43.44 & 50.65 & 6.23 & 0.0396 \\
FLUX.2-dev & 43.72 & 48.93 & 5.42 & 0.0389 \\
OmniGen2 & 45.04 & 48.70 & 2.44 & 0.0325 \\
BAGEL-7B-MoT & 47.95 & 55.56 & 2.91 & 0.0317 \\
\midrule
\shortstack[l]{CalliCanvas\\(dense)} & \underline{9.60} & \underline{0.48} & \textbf{44.97} & \textbf{0.1145} \\
\shortstack[l]{CalliCanvas\\(sparse)} & \textbf{9.53} & \textbf{0.46} & \underline{44.76} & \underline{0.1104} \\
\bottomrule
\end{tabular}
\end{appendixtablefit}
\end{supplementtable}

%% file: supplement/sections/script_generalization.tex
\subsection{Results by Script}
\label{sec:supp-script-breakdown}
To examine performance across writing styles, Table~\ref{tab:script-breakdown}
groups the 347-page Dense results by reference script. Script labels come
from catalog records, supplemented by image-only
Qwen3.8-flash~\cite{qwenmodelstudio2026} classifications; writer-attribution
coverage is reported in Table~\ref{tab:writer-attribution}.
\input{results/script_breakdown}

Regular-script pages achieve the highest OCR-based ACC (89.37\%), with
Box IoU of 0.4457; running/cursive pages reach 82.00\% and 0.3990,
respectively. This difference is consistent with the more variable glyph
forms and spacing of running/cursive writing, which make automated
transcription and precise placement more demanding.

%% file: supplement/results/script_breakdown.tex
\begin{supplementtable}
\centering\small
\caption{Performance of CalliCanvas (Dense) on the 347-page benchmark, grouped by the calligraphic script of the reference images.}
\label{tab:script-breakdown}
\setlength{\tabcolsep}{2pt}
\begin{appendixtablefit}
\begin{tabular}{@{}lrrrr@{}}
\toprule
Script & Pages & ACC (\%) $\uparrow$ & Box IoU $\uparrow$ & LPIPS $\downarrow$ \\
\midrule
Seal & 1 & 72.73 & 0.4635 & 0.0561 \\
Clerical & 27 & 84.55 & 0.4469 & 0.2919 \\
Regular & 184 & 89.37 & 0.4457 & 0.1382 \\
Running / cursive & 135 & 82.00 & 0.3990 & 0.1570 \\
\midrule
All pages & 347 & 86.66 & 0.4277 & 0.1572 \\
\bottomrule
\end{tabular}
\end{appendixtablefit}
\end{supplementtable}

%% file: supplement/sections/length_breakdown_supplement.tex
\subsection{Results by Text Length}
\label{sec:supp-length-breakdown}

To assess whether the layout and image-fidelity advantages hold for both
short and long passages, we split the 347 benchmark pages at the median requested
length of 22 characters. The short group contains 174 pages with 8--22
characters (2,919 characters in total), and the long group contains 173 pages
with 23--195 characters (8,215 characters). These two groups partition the
existing benchmark without resampling. ACC pools
character edit counts, while Box IoU and LPIPS average pages equally.
\input{results/length_breakdown}

CalliCanvas achieves the highest Box IoU and lowest LPIPS among the
compared methods in both groups. Its Box IoU decreases from 0.4453
to 0.4099 and LPIPS increases from 0.1399 to 0.1747 in the long group,
while OCR-based ACC increases from 81.64\% to 88.45\%.
Thus, the relative advantage in page reconstruction persists across
both length groups, with recognition and spatial fidelity showing
different trends. The matched-source stress test in
Sec.~\ref{sec:supp-length-acc} further examines length variation while
holding the source page fixed.

%% file: supplement/results/length_breakdown.tex
\begin{supplementtable}
\centering\small
\caption{Results by target-text length on all 347 pages. The median length (22 characters) defines Short (8--22 characters; 174 pages) and Long (23--195 characters; 173 pages). ACC pools character edit counts; Box IoU and LPIPS average pages.}
\label{tab:supp-length-breakdown}
\setlength{\tabcolsep}{2pt}
\begin{appendixtablefit}
\begin{tabular}{@{}lrrr@{}}
\toprule
Method & ACC (\%) $\uparrow$ & Box IoU $\uparrow$ & LPIPS $\downarrow$ \\
\midrule
\multicolumn{4}{@{}l}{\textit{Short (174 pages)}} \\
GPT-Image-2.6 & \underline{89.79} & 0.0560 & 0.2923 \\
GPT-Image-2 & \textbf{90.00} & 0.0361 & 0.3025 \\
Seedream-5 & 89.45 & \underline{0.1874} & \underline{0.2460} \\
Qwen-Image-Edit-2511 & -10.07 & 0.1073 & 0.6166 \\
\midrule
CalliCanvas (dense) & 81.64 & \textbf{0.4453} & \textbf{0.1399} \\
\midrule
\multicolumn{4}{@{}l}{\textit{Long (173 pages)}} \\
GPT-Image-2.6 & \textbf{92.81} & 0.0623 & 0.3339 \\
GPT-Image-2 & \underline{92.71} & 0.0459 & 0.3574 \\
Seedream-5 & 89.91 & \underline{0.1240} & \underline{0.3055} \\
Qwen-Image-Edit-2511 & -6.72 & 0.0802 & 0.7140 \\
\midrule
CalliCanvas (dense) & 88.45 & \textbf{0.4099} & \textbf{0.1747} \\
\bottomrule
\end{tabular}
\end{appendixtablefit}
\end{supplementtable}

%% file: supplement/sections/supplement.tex
\section{Planner Architecture and Layout Compilation}
\label{sec:supp-geometry}
\subsection{Representation and supervision}
\input{sections/planner_details}

\subsection{Architecture}
\label{sec:supp-architecture}
The reference branch combines a grayscale ViT (patch size 16, width 768,
four layers, $256\times512$ input) with features and character boxes from
a frozen detector at $512\times1024$. The glyph encoder uses $48^2$
canonical images, patch size eight, width 192, six heads, and four layers,
then projects to width 768. A two-layer column encoder summarizes target
glyph sequences. Detector feature aggregation uses 128 learned queries and
two decoder layers. Boxes are encoded separately from their normalized
coordinates, centers, sizes, confidence, and Fourier features of corner
coordinates. Column and glyph tokens carry type and column embeddings;
glyph tokens also carry within-column position embeddings.
The joint encoder has 12 layers, the layout decoder six, and the
anchor decoder two, all with width 768 and 12 heads. Dropout is 0.05;
the embeddings support 50 columns and 48 positions per column. The
detector processes reference pixels only and remains frozen.
\subsection{Center-preserving cell construction}
\label{sec:supp-growth}

\begin{figure}[!htbp]
\centering
\resizebox{.82\linewidth}{!}{\input{figures/growth}}
\caption{Center-preserving cell growth. Cells expand
around fixed centers until contact or a boundary stops
them. Dots mark centers; dotted lines mark midpoints.
Generated ink is not clipped to these guide cells.}
\label{fig:growth}
\end{figure}
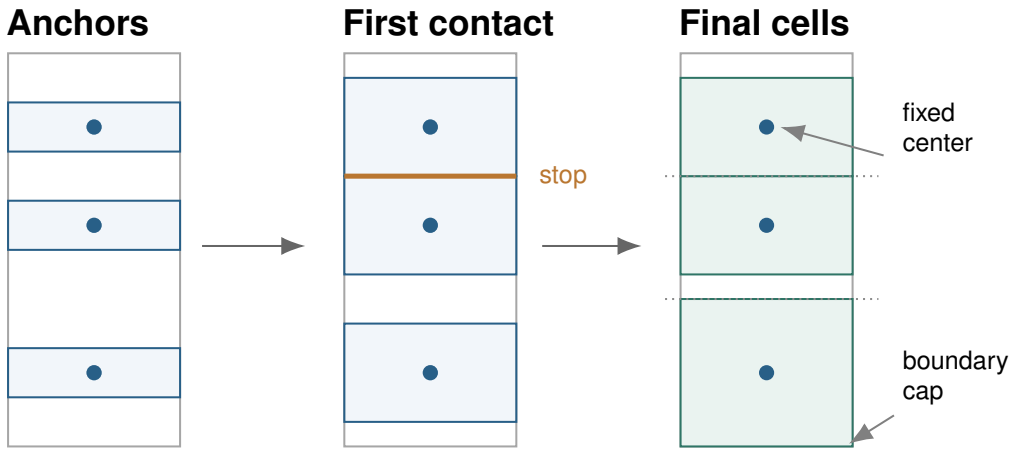

Given ordered character centers $a_1<\cdots<a_n$,
we initialize all cells with zero radius and grow them
simultaneously around their fixed centers. Each cell
has a maximum radius
\[
    c_i=\min(a_i,H-a_i,W/2),
\]
determined by the page height $H$ and column width $W$.
Growth stops when a cell reaches a boundary or touches
an adjacent cell.

Let $\rho_i$ denote the current radius and $b_i\in\{0,1\}$
indicate whether cell $i$ is still growing. At each
iteration, we calculate the time until the next boundary
or contact event:
\begin{equation}
\begin{aligned}
\delta_{\mathrm{cap}}&=\min_{i:b_i=1}(c_i-\rho_i),\\
\delta_{\mathrm{contact}}&=
\min_{i:b_i+b_{i+1}>0}
\frac{a_{i+1}-a_i-\rho_i-\rho_{i+1}}
{b_i+b_{i+1}},\\
\delta&=\min(\delta_{\mathrm{cap}},
\delta_{\mathrm{contact}}).
\end{aligned}
\label{eq:event}
\end{equation}
The radii are updated by
$\rho_i\leftarrow\rho_i+b_i\delta$.
Cells reaching a boundary or contacting an adjacent
cell are then frozen and do not resume growth.
Each event freezes at least one cell, so the process
terminates in at most $n$ events. Finally, canonical
glyph tiles are resized into the resulting cells.

\paragraph{Local horizontal variation.}
From the 100 authentic pages in Sec.~\ref{sec:authentic-pages},
we retain columns with at least four characters, requiring both
generated and target pages to have the expected column count and
each retained column to have the expected character count.
This yields 215 columns containing 2,403 characters from 86 pages.
After removing column translation and linear tilt, we measure
the standard deviation of visible glyph-box centers, normalized
by the median glyph width within each column.
Averaging first over columns within each page and then equally
over pages gives 0.88\% for the Heiti guides, 4.92\% for CalliCanvas
outputs, and 4.77\% for authentic targets.
These results show that regularized layout guides still allow
the Writer to produce substantial local horizontal variation.

%% file: supplement/sections/planner_details.tex
\paragraph{Absolute horizontal dimensions.}
For raw horizontal outputs $a_j,b_j$, the Planner predicts
\begin{equation}
\begin{aligned}
w_j&=80\big(\softplus(a_j)+10^{-5}\big),\\
g_j&=\begin{cases}0,&j=1,\\16\big(\softplus(b_j)+10^{-5}\big),&j>1,\end{cases}\\
l_j&=x_0-\sum_{k=1}^{j}(w_k+g_k),\qquad r_j=l_j+w_j.
\end{aligned}
\label{eq:horizontal}
\end{equation}
Widths and gaps are in pixels at a fixed height $H=1024$; 80 and 16 are
output scales. The first column begins at the fixed
right origin $x_0=H$. Horizontal intervals are expressed in units of the page
height $H$.

\paragraph{Inter-anchor distances.}
Positive top and bottom budgets $\widetilde t_j,\widetilde b_j$ and
inter-anchor distances $\widetilde d_{j,i}$ determine
\begin{equation}
Z_j=\widetilde t_j+\widetilde b_j+\sum_{i=2}^{n_j}\widetilde d_{j,i},
\quad
y_{j,i}=\frac{\widetilde t_j+\sum_{k=2}^{i}\widetilde d_{j,k}}{Z_j}.
\label{eq:vertical}
\end{equation}

\paragraph{Layout supervision.}
The absolute-width adaptation minimizes
\begin{equation}
\begin{aligned}
\mathcal L_{\mathrm{Planner}}={}&0.02\mathcal L_w+0.04\mathcal L_g
+0.25\mathcal L_{\mathrm{IoU}}\\
&+\mathcal L_{\mathrm{ctr}}+0.5\mathcal L_{\mathrm{dist}}.
\end{aligned}
\label{eq:geo-loss}
\end{equation}
Width and gap terms use pixel-space Smooth L1 with thresholds 4 and 2.
Normalized centers and vertical inter-anchor distances use thresholds 0.025 and
0.015. The interval term is $1-\mathrm{IoU}$ between corresponding
one-dimensional intervals.

%% file: supplement/figures/growth.tex
\includegraphics[width=\linewidth]{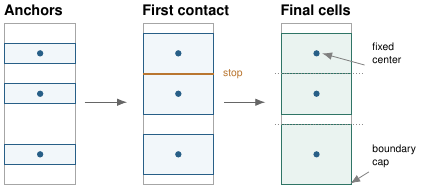}

%% file: supplement/sections/evaluation_supplement.tex
\section{Evaluation Protocols}
\label{sec:supp-evaluation}
\subsection{Baselines and generation conditions}

\paragraph{Generation settings.}
Seedream-5~\cite{seedream2026} uses the
\texttt{doubao-seedream-5-0-pro-260628} endpoint.
NanoBanana 2.1~\cite{NanoBanana21} uses \texttt{imageSize=1K} and
\texttt{aspectRatio=1:1}.
Qwen-Image-Edit-2511~\cite{qwenimageedit2511} uses 40 inference steps, true CFG
4.0, and guidance scale 1.0, with a blank negative prompt.
SenseNova-U1.5-8B-MoT~\cite{sensenovaU15} uses 50 steps, CFG 4.0,
image CFG 1.0, and timestep shift 3.0, with thinking
disabled. OmniGen2~\cite{wu2025omnigen2} uses 50 steps, text guidance 5.0,
and image guidance 2.0. BAGEL-7B-MoT~\cite{deng2025bagel} uses 50 steps,
text CFG 4.0, image CFG 2.0, and timestep shift 3.0,
with guidance applied throughout the trajectory.
FLUX.2-dev~\cite{flux2dev} uses 4-bit NF4 quantization~\cite{dettmers2023qlora} for the
transformer and Mistral text encoder, with BF16
computation and an unquantized VAE. It uses 50
sampling steps and guidance 4.0, without LoRA
or automatic prompt expansion.

All methods use the shared reference-and-text prompt
provided below. Generated outputs are resized as complete
canvases to $1024\times1024$ when necessary.

\paragraph{Planner-conditioned controls.}
GPT-Image-2~\cite{GPTImage2} + Planner and Seedream-5~\cite{seedream2026} + Planner receive the exact predicted
black-font guide supplied to Dense as a second image.
Their supplementary instruction reads: ``Image 1 provides the calligraphic style;
image 2 already places the requested characters at their intended positions.
Write these characters in the style of image 1 at the specified positions.
Local adjustments to shape, size, and position are allowed, while preserving
the overall arrangement and text order.'' It then supplies the ordered
column strings and forbids additions, omissions, labels, seals, or decorations.

\input{sections/flux_dev_protocol}

\subsection{Objective metrics}
\paragraph{Blind content recognition.}
The frozen YOLOv10 detector~\cite{wang2024yolov10} uses $1024\times1024$
inputs, FP32 inference, a confidence threshold of 0.25,
and a maximum of 256 detections, without additional NMS. Spatial grouping puts boxes into
right-to-left columns, then orders them top to bottom. Each crop has 8\%
padding and is fitted to a white $256^2$ square with aspect ratio retained.
Qwen3.8-flash~\cite{qwenmodelstudio2026} recognizes crops independently without a target string or
allowed-character list. Unknown or non-single-character responses become
question marks.

ACC pools edit errors over all evaluated target characters; image and layout
metrics average pages. The real-target OCR control uses the same pipeline
on all 347 benchmark pages (11,134 target characters), scoring 82.43\%.
\paragraph{Complete-page similarity.}
LPIPS~\cite{zhang2018perceptual} uses AlexNet features~\cite{krizhevsky2012alexnet}
with learned linear weights (version 0.1) on FP32 RGB
inputs in $[-1,1]$. PSNR is computed from RGB MSE
with unit data range, while SSIM~\cite{wang2004ssim}
uses RGB inputs in $[0,1]$ with an 11-pixel Gaussian
window ($\sigma=1.5$). Ink IoU thresholds luminance
$0.299R+0.587G+0.114B$ at 128 on the 0--255 scale.
Benchmark images are evaluated without alignment,
cropping, paper-texture modification, or stroke editing.

\paragraph{Detected layout fidelity.}
Predictions and real targets use the same frozen detections, normalized by
the page width and height. Reading-order sequences are matched by monotone
dynamic programming. A pair has cost
$(d/\sqrt{2}+1-\mathrm{IoU})/2$, where $d$ is center distance in normalized
coordinates; skipping a predicted or target box costs 0.5. For the reported
center error, each unmatched box contributes one and matched distances are
divided by the page diagonal. Box IoU assigns zero to unmatched boxes. Both
divide by matches plus unmatched target and prediction boxes, preventing
omissions from improving a score by reducing its denominator. Box F1 uses
a separate maximum-cardinality bipartite matching at IoU $\geq0.5$.
Spacing error compares adjacent column-center gaps, normalized by page width,
with unmatched adjacency slots assigned error one. Each image and layout metric
averages equally over all original pages. Target detections are used only
after generation.

\subsection{Automated preference}
GPT-6-astra~\cite{GPT6Astra} receives unresized images with default detail and reasoning.
Style prompts assess brushwork against the reference; layout prompts
assess placement against the real target. Both presentation orders are
judged separately, with responses restricted to A, B, or tie. 
Wins, ties, and losses score 1, 0.5, and 0.

\input{sections/updated_controls}

%% file: supplement/sections/flux_dev_protocol.tex
\paragraph{Reference-and-text prompt.}
The following is an English translation of the Chinese instruction used
for the reference-and-text baselines; the ordered
column strings and column count are substituted for each page.
\begin{quote}\small
The input image contains two columns of Chinese calligraphy.

Generate a new Chinese calligraphy page using the reference columns'
brushwork, connected strokes, stroke thickness, character scale, column
width, column spacing, top offsets, and within-column density. Use the
original $512\times1024$ reference resolution as the scale: preserve the
pixel height and width of individual characters, column widths, and gaps.
Do not enlarge, shrink, or stretch the writing to fill the $1024^2$ canvas.

Start at the right edge. Arrange successive columns from right to left in
the supplied order, writing each column from top to bottom. Character
dimensions, column dimensions, gaps, top offsets, and the overall
arrangement should remain naturally consistent with the reference.

Target text: [ordered column strings, each preceded by its column number].

Strictly preserve the supplied column order and character counts. Do not
add, omit, or change characters, or write the column numbers in the image.
Retain the reference paper color and background texture. Do not add titles,
colophons, seals, borders, or other decorations.

Output one $1024\times1024$ page. There is no requirement to fill its width.
Strictly preserve character size, column width, gaps, and top offsets from
the reference. After writing [number of target columns] columns, leave any
remaining area on the left naturally blank.
\end{quote}

%% file: supplement/sections/updated_controls.tex
\subsection{Control configurations}
\label{sec:supp-updated-controls}
Tables~\ref{tab:validity_matrix} and~\ref{tab:ablation_dpo} of the main paper report these
controls on 347 and 100 benchmark pages, respectively, under matched objective and preference protocols.

\paragraph{Writer checkpoints.}
Randomized-Layout SFT, Authentic-Layout SFT, and DPO-500 differ only in Writer weights,
sharing the absolute-width Planner, reference, seed, and 28-step Dense
sampler.

\paragraph{FontDiffuser with predicted placement.}
We use the official FontDiffuser~\cite{yang2024fontdiffuser} weights to generate
independent $96\times96$ glyphs, conditioned on the
same Heiti content glyphs and style crops extracted
from the reference image using frozen YOLO boxes.
Each glyph is sampled with 20 DPM-Solver++~\cite{lu2022dpmsolverpp} steps
and guidance 7.5, then resized and placed into
the corresponding cell predicted by our Planner.

\paragraph{Fixed uniform placement.}
This layout rule uses only the ordered target-column strings and fixed
canvas dimensions. On normalized $1024^2$ pages, each margin is 0.05.
For $C$ columns with lengths $n_j$, column $j$ has horizontal center
$0.95-(j+0.5)0.9/C$. Character $k$ in column $j$ has vertical center
$0.05+(k+0.5)0.9/n_j$. The common column width is
$0.8\min(0.9/C,0.9/\max_j n_j)$.  The Heiti compiler and Dense DPO-500 Writer are unchanged.

%% file: supplement/sections/layout_ablation_supplement.tex
The spatial-conditioning comparison
(Sec.~\ref{sec:supp-30page-controls}) and training-stage removal ablations
use 100 benchmark pages; the Planner-conditioned generator comparisons
use all 347 benchmark pages, and the Planner design ablations use 300 held-out
pages. Unless otherwise noted, DPO checkpoint and caching ablations
use the same 30-page subset, comprising 775 target characters
across 73 columns.

\input{sections/planner_ablation}
\input{sections/writer_conditioning}

%% file: supplement/sections/planner_ablation.tex
\subsection{Planner Design}
\paragraph{Planner parameterization.}
We compare the proposed positive parameterization with direct box
prediction, which has no cross-box non-overlap or reading-order
constraints. The baseline retains the reference/content encoders and
decoder stack but independently predicts column intervals and character
boxes; individual box extents remain positive and vertical endpoints
remain within the page. It replaces the character-output head and disables
the unused margin head. In addition to the shared geometry losses, it uses
column-endpoint and character-box Smooth L1 losses (weight 1 each) and
a character-box IoU loss (weight 0.25). The comparison therefore matches
the backbone and training budget, with supervision adapted to each output
representation.

\paragraph{Planner reference features.}
We remove either the reference ViT appearance stream or the entire
YOLO spatial branch, including both feature maps and detected boxes.
The target Glyph ViT and geometric prediction heads are retained.
Removed streams are replaced with learned, input-independent tokens
where needed. Both comparisons share the same Full configuration.

\paragraph{Shared protocol and metrics.}
All four variants train from scratch for 6,000 updates using the same
training layouts, random seed, data order, and optimizer settings; the
pretrained YOLO detector remains frozen. Checkpoints are selected every
250 updates by minimum validation loss on the same 360 layouts and
evaluated on 300 held-out pages containing 10,079 target characters.
The direct-box validation loss includes its output-specific terms.
Column MAE averages column-interval endpoint errors; inter-anchor distance
MAE averages errors over adjacent-anchor pairs. Both are in pixels at
a page height of 1024. Structural invalidity includes nonfinite or
degenerate geometry, column or anchor ordering errors, column/cell
overlap, or vertical boundary violations. Horizontal overflow beyond
a square canvas is not counted as invalid because the Planner supports
wider pages. All 300 pages are retained.
\input{results/ablation_table}

Table~\ref{tab:layout_representation_ablation} reproduces the four
configurations in Table~\ref{tab:planner_design} of the main paper.
Compared with direct box prediction, positive parameterization eliminates
invalid layouts and reduces both errors. Removing either reference branch
increases both errors, with YOLO removal causing the larger degradation
in column localization.

%% file: supplement/results/ablation_table.tex
\begin{supplementtable}
\centering
\caption[]{\protect\input{results/ablation_table_caption}\unskip}
\label{tab:ablation}

\label{tab:layout_representation_ablation}
\setlength{\tabcolsep}{2pt}
\begin{appendixtablefit}
\begin{tabular}{@{}lrrr@{}}
\toprule
Configuration & \shortstack{Invalid\\(\%) $\downarrow$} &
\shortstack{Column\\MAE $\downarrow$} &
\shortstack{Inter-anchor\\distance MAE $\downarrow$} \\
\midrule
Full & \textbf{0.00} & \textbf{23.766} & \textbf{10.101} \\
Direct box prediction & 100.00 & 35.597 & 13.891 \\
w/o reference ViT & \textbf{0.00} & 26.478 & 10.743 \\
w/o entire YOLO branch & \textbf{0.00} & 41.525 & 11.161 \\
\bottomrule
\end{tabular}
\end{appendixtablefit}
\end{supplementtable}

%% file: supplement/results/ablation_table_caption.tex
Planner design ablations on 300 test pages.

%% file: supplement/sections/writer_conditioning.tex
\subsection{Writer Conditioning}
\subsubsection{Planner-Conditioned Writer Comparisons}
To examine how predicted placement transfers across generators, we compare
GPT-Image-2 and Seedream-5 with and without Planner guidance, and include
FontDiffuser with Planner-predicted placement on all 347 pages. The controls
follow the protocols in Secs.~\ref{sec:supp-evaluation}
and~\ref{sec:supp-updated-controls}.
\input{results/planner_controls}

Planner guidance raises Seedream-5's Box IoU from 0.1558 to 0.3848 and
reduces LPIPS from 0.2757 to 0.2115. With the same predicted guide,
CalliCanvas reaches 0.4277 Box IoU and 0.1572 LPIPS, with an automated
style preference score of 84.65\% against Seedream-5+Planner.
The comparison supports both the transferable value of explicit placement
and the reference-style fidelity of the trained Writer.

\subsubsection{Spatial Conditioning}
\label{sec:supp-30page-controls}
\paragraph{Matched fine-tuning steps.}
We test how the spatial condition supplied to the Writer affects generation.
The direct end-to-end variant constructs a canonical layout board solely
from the target text, without an explicit planner, whereas the
Planner--Writer variant uses a layout-guidance image derived from the
learned planner's predictions to condition the Writer. Both variants
are initialized from Randomized-Layout SFT and receive 2,000 fine-tuning
updates. Reference images, target text, random seeds, and the 28 sampling
steps are matched across both variants.
\input{results/writer_ablation}

The two-stage Planner--Writer improves all four metrics over the direct
end-to-end variant (Table~\ref{tab:spatial_prompting_ablation}), supporting
explicit layout planning before synthesis for better character accuracy,
placement, and image fidelity.

%% file: supplement/results/planner_controls.tex
\begin{supplementtable}
\centering\small
\caption{Planner-conditioned controls on all 347 benchmark pages, including the 48-page cursive subset. Preference percentages favor Dense CalliCanvas.}
\label{tab:planner-controls347}
\setlength{\tabcolsep}{2pt}
\begin{appendixtablefit}
\begin{tabular}{@{}lrrrrrr@{}}
\toprule
Method & \shortstack{ACC\\(\%) $\uparrow$} & \shortstack{Box\\IoU $\uparrow$} & \shortstack{Ink\\IoU $\uparrow$} & \shortstack{LPIPS\\$\downarrow$} & \shortstack{Style\\Pref. for\\ours (\%)} & \shortstack{Layout\\Pref. for\\ours (\%)} \\
\midrule
GPT-Image-2 & 92.00 & 0.0410 & 0.0192 & 0.3298 & 78.60 & 96.25 \\
\shortstack[l]{GPT-Image-2\\+ Planner} & \underline{93.02} & 0.0667 & 0.0308 & 0.3182 & 85.45 & 92.80 \\
Seedream-5 & 89.79 & 0.1558 & 0.0470 & 0.2757 & 74.35 & 86.96 \\
\shortstack[l]{Seedream-5\\+ Planner} & \textbf{95.12} & \underline{0.3848} & \underline{0.1096} & 0.2115 & 84.65 & 61.24 \\
\shortstack[l]{FontDiffuser\\+ Planner} & 91.75 & 0.3592 & 0.0957 & \underline{0.1671} & 75.07 & 84.80 \\
\midrule
\shortstack[l]{CalliCanvas\\(Uniform)} & 85.49 & 0.0338 & 0.0145 & 0.3883 & 61.46 & 95.82 \\
\shortstack[l]{CalliCanvas\\(dense)} & 86.66 & \textbf{0.4277} & \textbf{0.1145} & \textbf{0.1572} & --- & --- \\
\bottomrule
\end{tabular}
\end{appendixtablefit}
\end{supplementtable}

%% file: supplement/results/writer_ablation.tex
\begin{supplementtable}
\centering
\caption{\textbf{Spatial conditioning with matched Writer
fine-tuning steps.} Both variants
start from Randomized-Layout SFT and receive
2,000 fine-tuning updates. Evaluation uses the same
100-page subset of the 347-page benchmark.}
\label{tab:writer-ablation}

\label{tab:spatial_prompting_ablation}

\small
\setlength{\tabcolsep}{3pt}
\begin{appendixtablefit}
\begin{tabular}{@{}lrrrr@{}}
\toprule
Variant & ACC (\%) $\uparrow$ & LPIPS $\downarrow$ & SSIM $\uparrow$ & Box IoU $\uparrow$ \\
\midrule
Direct end-to-end & -2.95 & 0.3078 & 0.7785 & 0.2735 \\
Planner--Writer & 65.29 & 0.2419 & 0.8078 & 0.4455 \\
\bottomrule
\end{tabular}
\end{appendixtablefit}
\end{supplementtable}

%% file: supplement/sections/dpo_supplement.tex
\subsection{Writer Training Stages}
\label{sec:supp-dpo-trajectory}

\paragraph{Training-stage removal ablation.}
Table~\ref{tab:ablation_data} compares the full pipeline with removal of
Authentic-Layout SFT or DPO. The w/o Authentic-Layout SFT configuration applies DPO
directly to Randomized-Layout SFT. Skipping Authentic-Layout SFT lowers Box IoU from $0.4225$ to $0.3579$;
automated style/layout preferences favor the full pipeline at
$81.75\%$/$83.50\%$. The w/o DPO row is the evaluated Authentic-Layout SFT checkpoint. Together, these results support the
contributions of both Authentic-Layout SFT and DPO
to the full training pipeline.

\begin{supplementtable}
\centering
\small
\caption{Training-stage ablations on a 100-page subset of the 347-page benchmark with a shared Planner.}
\label{tab:ablation_data}
\setlength{\tabcolsep}{3pt}
\begin{appendixtablefit}
\begin{tabular}{@{}lrrrr@{}}
\toprule
Configuration & \shortstack{ACC\\(\%) $\uparrow$} & LPIPS $\downarrow$ & Box IoU $\uparrow$ & Ink IoU $\uparrow$ \\
\midrule
Full Pipeline & \textbf{86.17} & \textbf{0.2513} & \textbf{0.4225} & \textbf{0.1230} \\
\shortstack[l]{w/o Authentic-Layout\\SFT} & 85.50 & 0.2619 & 0.3579 & 0.0988 \\
w/o DPO & 73.75 & 0.2528 & 0.4218 & 0.1192 \\
\bottomrule
\end{tabular}
\end{appendixtablefit}
\end{supplementtable}

\paragraph{DPO checkpoint comparison.}
We compare Layout-SFT-9000, DPO-500, and DPO-1000
under identical Dense inference settings on 30 benchmark
pages. DPO-500 and DPO-1000 correspond to one and two
passes over the same 500 preference pairs, respectively.
As shown in Table~\ref{tab:supp-dpo-trajectory},
DPO raises OCR-based ACC from $76.77\%$ to $86.19\%$
after one pass and $87.35\%$ after two passes,
while LPIPS and SSIM remain largely unchanged.

A separate reference-style diagnostic on 20 pages
compares Layout-SFT-9000 and DPO-500 using GPT-6-astra~\cite{GPT6Astra}
in both presentation orders. DPO-500 receives a
$55.0\%$ preference, with a page-bootstrap 95\% interval
of $[47.5,63.75]\%$, indicating no clear shift in
reference-style preference.
\begin{supplementtable}
\centering
\small
\setlength{\tabcolsep}{3pt}
\caption{DPO checkpoint comparison on a 30-page
subset of the 347-page benchmark.}
\label{tab:supp-dpo-trajectory}
\begin{appendixtablefit}
\begin{tabular}{@{}lrrrrr@{}}
\toprule
Policy & ACC (\%) & Edits & Count & LPIPS $\downarrow$ & SSIM $\uparrow$ \\
\midrule
Layout-SFT-9000 & 76.77 & 180 & 0.53 & 0.0981 & 0.9092 \\
DPO-500 & 86.19 & 107 & 0.33 & 0.0979 & 0.9083 \\
DPO-1000 & 87.35 & 98 & 0.53 & 0.0979 & 0.9074 \\
\bottomrule
\end{tabular}
\end{appendixtablefit}
\end{supplementtable}

%% file: supplement/results/cache_supplement.tex
\subsection{Cache Evaluation}
\label{sec:supp-cache}
\label{sec:cache-region}

We examine cache location, spatial policy, parameter sensitivity,
and cross-hardware performance. The cache ablation was run on an AutoDL vGPU instance
backed by an NVIDIA RTX 4090, with a 48-GB memory
allocation.
All U4 variants use 28 Euler steps and refresh image states at
steps $\{0,9,18,27\}$, reusing them at intervening steps. Fidelity is
measured against same-device Dense28 outputs using the DPO-500 checkpoint.

\paragraph{Timing and computation.}
Writer timing starts with the reference images and compiled guide ready,
and includes VAE encoding and decoding, token selection, cache operations,
Transformer inference, and sampler updates. It excludes Planner inference,
detection, guide compilation, cached text encoding, model loading, file I/O,
and metric computation. Transformer FLOPs
count matrix operations and exclude VAE work, elementwise operations, and
memory traffic.

\paragraph{Condition versus generation background.}
Table~\ref{tab:cache-region} compares the two cache
locations on 30 paired pages under the shared U4 schedule
and 8-pixel ink guard. With condition-background caching, all generation tokens
and ink-bearing condition tokens are recomputed at each
refresh, while condition-background tokens are cached
and reused. Conversely, with generation-background
caching, all reference/layout tokens and generation
tokens overlapping the predicted guide are recomputed,
while the remaining generation-background tokens are
cached and reused. Both share
weights, seeds, and Planner layouts.

\begin{supplementtable}
\centering\small\setlength{\tabcolsep}{5pt}
\caption{Condition- versus generation-background caching on 30 pages.
Fidelity is measured against Dense28, the unaccelerated 28-step
inference using the same DPO-500 checkpoint.}
\label{tab:cache-region}
\begin{appendixtablefit}
\begin{tabular}{@{}lrr@{}}
\toprule
Metric & Condition (ours) & Generation\\
\midrule
Time (s) $\downarrow$ & \textbf{8.162} & 9.022\\
TFLOPs $\downarrow$ & \textbf{827.19} & 921.56\\
LPIPS $\downarrow$ & \textbf{0.02016} & 0.11862\\
SSIM $\uparrow$ & \textbf{0.97104} & 0.93411\\
PSNR $\uparrow$ & \textbf{23.75} & 19.02\\
Ink IoU $\uparrow$ & \textbf{0.64768} & 0.01787\\
\bottomrule
\end{tabular}
\end{appendixtablefit}
\end{supplementtable}

Condition-background caching has lower LPIPS on all 30 pages and requires
less computation. This supports reusing reference/layout background states
while updating the entire generation region at each image-update opportunity.

\paragraph{Standalone caching.}
To evaluate caching without the outer U4 schedule, we apply each policy
across all 28 sampler steps at comparable measured runtimes.
\input{results/cache_standalone}

The standalone policies take 8.49--8.60 seconds per page, with
Dense-relative LPIPS ranging from 0.03623 to 0.11291. The combined
U4+condition-Ink8 configuration takes 8.16 seconds with LPIPS 0.02016,
providing better approximation fidelity at a comparable runtime.
The fixed-U4 comparison below isolates the additional contribution of
the spatial cache policy.

\paragraph{Additional cache metrics.}
Table~\ref{tab:cache-additional} supplements Table~\ref{tab:cache_ablation} of the main paper and Table~\ref{tab:cache-standalone}
with computation and PSNR. All policies use paired inputs, seeds,
DPO-500 weights, and 28 Euler sigmas, with fidelity measured against
same-device Dense28 outputs. Three pages select the operating points;
the remaining 27 use frozen configurations.

\begin{supplementtable}
\centering\small\setlength{\tabcolsep}{5pt}
\caption{Additional metrics for the cache policies in Table~\ref{tab:cache_ablation} of the main paper and Table~\ref{tab:cache-standalone}.
PSNR is relative to Dense28; bold marks the best non-Dense value.}
\label{tab:cache-additional}
\begin{appendixtablefit}
\begin{tabular}{@{}lrr@{}}
\toprule
Method & TFLOPs $\downarrow$ & PSNR $\uparrow$\\
\midrule
Dense28 & 6167.26 & $\infty$\\
\midrule
U4 + condition-Ink8 & 827.19 & \textbf{23.75}\\
U4 + Random & 827.19 & 21.55\\
U4 + Attention+age & 827.55 & 22.17\\
U4 + ToCa & 826.29 & 21.27\\
U4 + DuCa & 1031.75 & 21.06\\
\midrule
\multicolumn{3}{l}{\textit{Standalone (without U4)}}\\
Random & 848.63 & 19.85\\
Attention+age & 847.22 & 19.56\\
ToCa & \textbf{666.60} & 21.15\\
DuCa & 822.48 & 17.98\\
\bottomrule
\end{tabular}
\end{appendixtablefit}
\end{supplementtable}

At the same compute cost (827.19 TFLOPs), protecting ink regions
produces higher PSNR against Dense28 than random token selection
(23.75 versus 21.55\,dB), showing why the spatial selection rule is
preferred over a token-count-matched alternative.

\paragraph{Cache baselines and operating points.}
  The condition mask uses grayscale values below 245 to identify ink;
  Section~\ref{sec:method:caching} of the main paper defines the protection rule.
  Random and Attention+age are token-count
  matched controls for condition-Ink8.

  ToCa~\cite{zou2025toca} reuses attention outputs and recomputes selected token
  MLP features using received attention and token age. DuCa~\cite{zou2024duca}
  alternates full, partial-MLP, and final-feature reuse using value norms, token
  age, and a $2\times2$ spatial bonus. Both are source-guided FLUX.2 adaptations
  that retain the published cache mechanisms, with interfaces and operating
  points adapted to this backbone. Within the shared U4 schedule, both use an
  inner refresh threshold of 2 and fresh-token ratio of 0.25; ToCa additionally
  uses one warmup update. These inner settings govern the cache policy at the
  four U4 refresh calls and do not change the outer U4 steps. The threshold sets
  the policy's refresh cadence in units of U4 calls, the warmup makes ToCa's
  first policy call a full update, and the fresh-token ratio sets the fraction
  of tokens updated during partial calls.

  The standalone comparison removes the outer U4 wrapper and applies each policy
  over all 28 sampler steps. Random and Attention+age fully refresh at steps 0
  and 27, with fresh-token ratios 0.02478 and 0.02444. ToCa uses threshold 14,
  ratio 0.02298, and one warmup step; DuCa uses threshold 28 and ratio 0.08073.

\paragraph{Cache policies under a fixed U4 schedule.}
  To isolate the effect of the U4 temporal schedule from that
  of the cache policy, we first evaluate U4-only, then compare
  partial-cache policies under the shared schedule. U4-only recomputes
  all image tokens at each scheduled update; each cache policy
  selectively reuses states within this shared schedule.

  \begin{supplementtable}
  \centering
  \small
  \setlength{\tabcolsep}{3pt}
  \caption{Partial-cache policies under the common U4 schedule
  on 30 pages. Speedup is relative to U4-only; LPIPS is relative
  to Dense28. Bold LPIPS indicates the best result among partial-cache policies.}
  \label{tab:supp-u4-spatial-ablation}
  \begin{appendixtablefit}
  \begin{tabular}{@{}lrrr@{}}
  \toprule
  Method & Time (s) $\downarrow$ & Speedup vs.\ U4 $\uparrow$
  & LPIPS $\downarrow$ \\
  \midrule
  U4-only & 10.903 & $1.00\times$ & 0.01668 \\
  U4 + condition-Ink8 & \textbf{8.161} & \textbf{$1.34\times$}
  & \textbf{0.02016} \\
  U4 + Random & 8.181 & $1.33\times$ & 0.02886 \\
  U4 + Attention+age & 8.210 & $1.33\times$ & 0.02650 \\
  U4 + ToCa & 8.362 & $1.30\times$ & 0.03180 \\
  U4 + DuCa & 10.115 & $1.08\times$ & 0.03585 \\
  \bottomrule
  \end{tabular}
  \end{appendixtablefit}
  \end{supplementtable}

  Periodic refresh alone (U4-only) provides a $5.17\times$ speedup
  over Dense28. Adding condition-Ink8 provides a further
  $1.34\times$ speedup over U4-only, yielding the reported
  $6.90\times$ overall acceleration.
  Under the shared U4 schedule, condition-Ink8 achieves the
  lowest LPIPS among the compared partial-cache policies
  at a runtime similar to Random and Attention+age.

  \paragraph{OCR accuracy under caching.}
  The DPO checkpoint comparison and cache ablation use the same 30 pages
  (775 target characters) but generate their Dense28 outputs separately.
  Each cache policy is paired with Dense28 from the cache run. OCR-based
  ACC is $82.84\%$ for Dense28, $88.77\%$ for U4-only, and $88.65\%$
  for U4+condition-Ink8.
  The gain is already present with U4-only ($+5.94$ points;
  95\% paired page-bootstrap CI: $[3.55,8.73]$), while adding
  condition-Ink8 changes ACC by $-0.13$ points ($[-2.05,1.56]$).
  With identical guide-based crops and reading order, recognition accuracy
  on the same 775 target characters rises from $85.68\%$ (Dense28) to
  $91.74\%$ (U4-only), indicating that the gain is not solely due to
  detection or reading-order changes.

  \input{results/cache_sensitivity}

  \input{results/cache_matched}

  \paragraph{Cross-hardware validation.}
  To assess hardware robustness, we rerun the complete cache
  comparison on the same 30 pages using identical DPO-500 weights,
  inputs, seeds, and 28-step sampling schedules. Table~\ref{tab:cache-hardware-a100}
  reports the results on an NVIDIA A100, while
  Table~\ref{tab:cache-hardware-rtxpro} reports the results on an
  NVIDIA RTX PRO 6000 Blackwell GPU. LPIPS is measured against the
  same-device Dense28 output, and speedup is relative to same-device
  Dense28.

  \begin{supplementtable}
  \centering
  \small
  \setlength{\tabcolsep}{2.5pt}
  \caption{Complete cache comparison on an NVIDIA A100-PCIE-40GB.
  Time is seconds per page; LPIPS is relative to same-device Dense28.
  Bold LPIPS indicates the best result among partial-cache policies.}
  \label{tab:cache-hardware-a100}
  \begin{appendixtablefit}
  \begin{tabular}{@{}lrrr@{}}
  \toprule
  Method & Time (s) $\downarrow$ & Speedup $\uparrow$ & LPIPS $\downarrow$ \\
  \midrule
  Dense28 & 44.993 & $1.00\times$ & 0.00000 \\
  U4-only & 9.407 & $4.78\times$ & 0.01710 \\
  U4 + condition-Ink8 & 7.314 & $6.15\times$ & \textbf{0.02068} \\
  U4 + Random & 7.300 & $6.16\times$ & 0.02942 \\
  U4 + Attention+age & 7.311 & $6.15\times$ & 0.02729 \\
  U4 + ToCa & 7.425 & $6.06\times$ & 0.03190 \\
  U4 + DuCa & 8.694 & $5.17\times$ & 0.03652 \\
  \midrule
  \multicolumn{4}{l}{\textit{Standalone policies without U4}} \\
  Random & 7.252 & $6.20\times$ & 0.05399 \\
  Attention+age & 7.348 & $6.12\times$ & 0.05115 \\
  ToCa & 7.283 & $6.18\times$ & 0.03700 \\
  DuCa & 7.026 & $6.40\times$ & 0.11352 \\
   \bottomrule
  \end{tabular}
  \end{appendixtablefit}
  \end{supplementtable}

  \begin{supplementtable}
  \centering
  \small
  \setlength{\tabcolsep}{2.5pt}
  \caption{Complete cache comparison on an NVIDIA RTX PRO 6000
  Blackwell Workstation Edition (96 GB). Time is seconds per page;
  LPIPS is relative to same-device Dense28.
  Bold LPIPS indicates the best result among partial-cache policies.}
  \label{tab:cache-hardware-rtxpro}
  \begin{appendixtablefit}
  \begin{tabular}{@{}lrrr@{}}
  \toprule
  Method & Time (s) $\downarrow$ & Speedup $\uparrow$ & LPIPS $\downarrow$ \\
  \midrule
  Dense28 & 28.921 & $1.00\times$ & 0.00000 \\
  U4-only & 5.825 & $4.97\times$ & 0.01680 \\
  U4 + condition-Ink8 & 4.363 & $6.63\times$ & \textbf{0.02020} \\
  U4 + Random & 4.360 & $6.63\times$ & 0.02890 \\
  U4 + Attention+age & 4.380 & $6.60\times$ & 0.02678 \\
  U4 + ToCa & 4.574 & $6.32\times$ & 0.03162 \\
  U4 + DuCa & 5.437 & $5.32\times$ & 0.03583 \\
  \midrule
  \multicolumn{4}{l}{\textit{Standalone policies without U4}} \\
  Random & 4.545 & $6.36\times$ & 0.05322 \\
  Attention+age & 4.573 & $6.32\times$ & 0.05028 \\
  ToCa & 4.813 & $6.01\times$ & 0.03644 \\
  DuCa & 4.604 & $6.28\times$ & 0.11318 \\
  \bottomrule
  \end{tabular}
  \end{appendixtablefit}
  \end{supplementtable}

  The relative behavior is consistent across the two devices.
  Condition-Ink8 preserves the best LPIPS among the partial-cache
  policies under the common U4 schedule, while achieving
  $6.15\times$ and $6.63\times$ speedups on the A100 and RTX PRO
  6000, respectively. This consistency demonstrates the
  cross-hardware effectiveness of the proposed layout-guided
  caching mechanism.

%% file: supplement/results/cache_standalone.tex
\begin{supplementtable}
\centering\small\setlength{\tabcolsep}{2.5pt}
\caption{Standalone caching without U4 on the same 30 pages. Speedup and fidelity are relative to Dense28.}
\label{tab:cache-standalone}
\begin{appendixtablefit}
\begin{tabular}{@{}lrrrrr@{}}
\toprule
Method & \shortstack{Time (s)\\$\downarrow$} & \shortstack{Speedup\\$\uparrow$} & \shortstack{LPIPS\\$\downarrow$} & \shortstack{SSIM\\$\uparrow$} & \shortstack{Ink IoU\\$\uparrow$} \\
\midrule
Random & 8.487 & $6.64\times$ & 0.05324 & 0.94185 & 0.39210 \\
Attention+age & 8.550 & $6.59\times$ & 0.05051 & 0.94116 & 0.37912 \\
ToCa~\cite{zou2025toca} & 8.585 & $6.56\times$ & 0.03623 & 0.95434 & 0.52262 \\
DuCa~\cite{zou2024duca} & 8.602 & $6.55\times$ & 0.11291 & 0.91383 & 0.37633 \\
\bottomrule
\end{tabular}
\end{appendixtablefit}
\end{supplementtable}

%% file: supplement/results/cache_sensitivity.tex
\paragraph{Cache parameter sensitivity.}
We vary the ink-protection margin and the number of image-token refreshes on the same 30 paired pages, keeping the DPO-500 weights, inputs, seeds, and 28-step Euler trajectory fixed. The margin sweep uses refresh steps $\{0,9,18,27\}$; the refresh-count sweep uses an 8-pixel margin. Fidelity is measured against same-device Dense28 outputs.
\begin{supplementtable}
\centering\small\setlength{\tabcolsep}{3pt}
\caption{Cache parameter sensitivity on an RTX 4090-based 48 GB vGPU. Refresh counts include step 0; all schedules include the final step. A 0-pixel margin still protects ink-overlapping tokens. Time is seconds per page; fidelity is relative to Dense28.}
\label{tab:cache-sensitivity}
\begin{appendixtablefit}
\begin{tabular}{@{}lrrrr@{}}
\toprule
Setting & Time $\downarrow$ & Speedup $\uparrow$ & LPIPS $\downarrow$ & SSIM $\uparrow$\\
\midrule
Dense28 & 56.628 & $1.00\times$ & 0.00000 & 1.00000 \\
U4-only & 10.955 & $5.17\times$ & 0.01668 & 0.97456 \\
\midrule
\multicolumn{5}{l}{\textit{Protection margin (four refreshes)}}\\
0 px & 7.968 & $7.11\times$ & 0.02316 & 0.96848 \\
4 px & 8.089 & $7.00\times$ & 0.02146 & 0.97007 \\
8 px & 8.190 & $6.91\times$ & 0.02016 & 0.97104 \\
16 px & 8.324 & $6.80\times$ & 0.01851 & 0.97239 \\
32 px & 8.468 & $6.69\times$ & 0.01776 & 0.97295 \\
\midrule
\multicolumn{5}{l}{\textit{Refresh steps (8-pixel margin)}}\\
$0,27$ & 6.173 & $9.17\times$ & 0.05482 & 0.94223 \\
$0,14,27$ & 7.181 & $7.89\times$ & 0.02735 & 0.96221 \\
$0,9,18,27$ & 8.190 & $6.91\times$ & 0.02016 & 0.97104 \\
$0,4,9,14,18,22,27$ & 11.211 & $5.05\times$ & 0.01375 & 0.98143 \\
\bottomrule
\end{tabular}
\end{appendixtablefit}
\end{supplementtable}

Increasing the protection margin or the number of refresh steps increases runtime while improving fidelity to Dense28 (lower LPIPS and higher SSIM), exposing a consistent speed--fidelity trade-off across the tested settings.

%% file: supplement/results/cache_matched.tex
\paragraph{Caching at comparable runtime.}
To test whether spatial reuse supports more refreshes at similar runtime,
we compare U3-only with U5+Ink8/16 and U4-only with U7+Ink8/16. All share
28 Euler updates, 30 pages, DPO-500 weights, inputs, and saved initial noise.
U5 refreshes at $\{0,7,14,20,27\}$; other schedules follow
Table~\ref{tab:cache-sensitivity}.

\begingroup
\addtocounter{table}{-1}
\renewcommand{\thetable}{S\arabic{table}a}
\renewcommand{\theHtable}{supp.cache.matched.\arabic{table}}
\begin{supplementtable}
\centering\small\setlength{\tabcolsep}{3pt}
\caption{Dense28 fidelity at comparable runtime (RTX 4090-based 48 GB
vGPU). Reductions are relative to U-only; bold marks each group's lowest
LPIPS. Times average per-page medians: one run per page, plus two repeats
on the first ten.}
\label{tab:cache-matched-runtime}
\begin{appendixtablefit}
\begin{tabular}{@{}lrrr@{}}
\toprule
Setting & Time (s) $\downarrow$ & LPIPS $\downarrow$ & Reduction $\uparrow$\\
\midrule
U3-only & 9.028 & 0.02524 & -- \\
U5+Ink8 & 9.200 & 0.01670 & 33.8\% \\
U5+Ink16 & 9.372 & \textbf{0.01473} & 41.6\% \\
\midrule
U4-only & 10.952 & 0.01668 & -- \\
U7+Ink8 & 11.217 & 0.01375 & 17.6\% \\
U7+Ink16 & 11.471 & \textbf{0.01152} & 31.0\% \\
\bottomrule
\end{tabular}
\end{appendixtablefit}
\end{supplementtable}
\endgroup

Spatial reuse with more refreshes reduces LPIPS to Dense28 by
$17.6$--$41.6\%$ for $1.9$--$4.7\%$ more runtime. All four gains have paired
95\% page-bootstrap intervals excluding zero on both the 30-page set and
the 27-page evaluation split (10,000 resamples).

%% file: supplement/sections/connectivity_supplement.tex
\subsection{Inter-character connectivity}
\label{sec:supp-connectivity}
\paragraph{Synthetic-page connectivity evaluation.}
To measure the change in raster connectivity across training stages,
we evaluate 50 held-out synthetic pages containing
1,278 characters in 127 columns, yielding 1,151 vertically
adjacent character pairs. The pages use distinct
original-page templates and three fonts (17, 17, and
16 pages). We compare CalliCanvas at two training stages:
Layout-SFT-5000, before connected-writing augmentation, and
Layout-SFT-9000, after adaptation. Both use the same
reference columns, Heiti layout-guidance images, random
seeds, and 28 denoising steps. FontDiffuser~\cite{yang2024fontdiffuser} generates
each character independently using its released one-shot
model and the first reference glyph, then places the
generated glyphs into the same character boxes.

We count an adjacent pair as connected if the same
8-connected ink component (including diagonal pixel
connections) reaches the facing halves of both character
boxes: the lower half of the upper character and the
upper half of the lower character. This connection must
be present under both grayscale thresholds ($g<128$
and $g<80$). To exclude small accidental contacts, the
connected component must cover at least five pixels and
$\lfloor0.025F\rfloor$ pixels in each character band,
where $F$ is its foreground-pixel count.  Connection rate is the fraction of connected
pairs among all 1,151 adjacent pairs.

\input{results/connectivity_table}
\par\addvspace{6pt}\noindent
\begin{minipage}{\linewidth}
\captionsetup{type=figure}
\centering
\includegraphics[width=\linewidth]{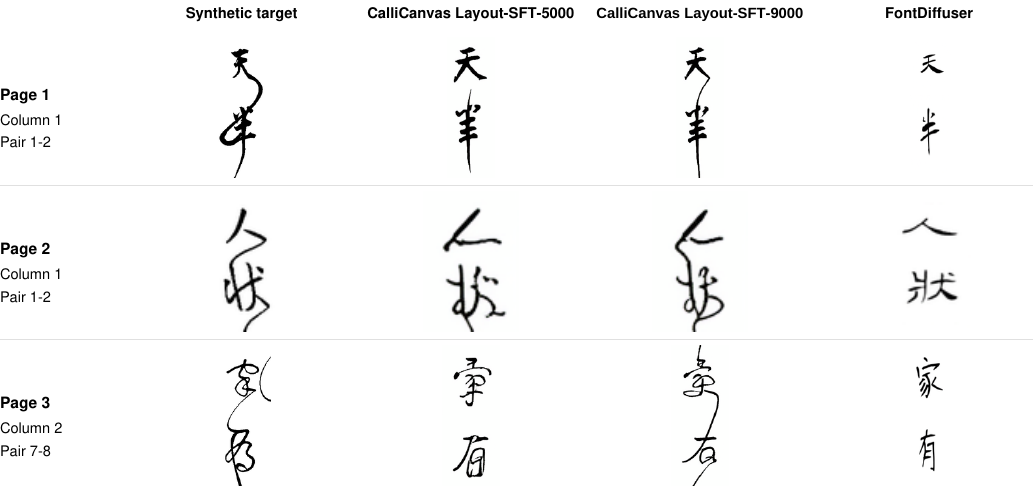}
\caption{\textbf{Inter-character joins under the same supplied layout.}
One illustrative pair from each of three validation pages: each is connected in the
synthetic target and Layout-SFT-9000 but disconnected in Layout-SFT-5000. }
\label{fig:supp-connectivity}
\end{minipage}\par\addvspace{6pt}

Following connected-writing augmentation, CalliCanvas
achieves a connection rate of $50.6\%$, compared with
$18.2\%$ before adaptation, approaching the synthetic
target's $52.8\%$. FontDiffuser produces no connected
pairs because it generates characters independently.
These results support the effectiveness of connected-writing augmentation in improving inter-character
raster connectivity.

 \subsection{Connectivity on Real Handwriting}
  \label{sec:supp:real_connectivity}

  We evaluate 50 held-out pages reassembled from clean authentic columns
  without synthetic joins, selected solely for a real connection on each
  page (1,693 adjacent pairs).

  Using the synthetic-page connectivity criterion, we divide connected pairs
  by all adjacent pairs, without requiring connections to match real-target
  positions.

  Layout-SFT-5000 (before augmentation) and Layout-SFT-9000 (after augmentation)
  share references, text, guides, seeds, and 28-step Dense sampling.
  FontDiffuser generates single characters in 20 steps and places them
  into the same target boxes.

  \begin{supplementtable}
  \centering
  \small
  \begin{tabular}{@{}lrr@{}}
  \toprule
  Model / target & Connected pairs & Rate (\%) \\
  \midrule
  \shortstack[l]{Layout-SFT-5000\\(before augmentation)}
  & 20 & 1.18 \\
  \addlinespace
  \shortstack[l]{Layout-SFT-9000\\(after augmentation)}
  & 55 & 3.25 \\
  \addlinespace
  FontDiffuser & 0 & 0.00 \\
  Real target  & 64 & 3.78 \\
  \bottomrule
  \end{tabular}
  \caption{Connection rates on 50 pages with real connected writing.}
  \label{tab:real_connectivity}
  \end{supplementtable}

  Table~\ref{tab:real_connectivity} shows that the connection rate after
  augmentation is closer to that of real targets, whereas independently
  composed FontDiffuser glyphs remain disconnected.
  An independent calligraphy expert judged $78.4\%$ of the determinate
  Layout-SFT-9000 joins compatible with conventional stroke-order transitions,
  excluding indeterminate cases.

%% file: supplement/results/connectivity_table.tex
\begin{supplementtable}
\centering
\caption{Inter-character connectivity on 50 held-out synthetic pages (1,151 adjacent pairs). Both ink thresholds must pass.}
\label{tab:supp-connectivity}
\small
\setlength{\tabcolsep}{2pt}
\begin{appendixtablefit}
\begin{tabular}{@{}lrrr@{}}
\toprule
Method / training stage & Pages & \shortstack{Connected /\\adjacent} & Rate (\%) \\
\midrule
Synthetic target (control) & 50 & 608/1151 & 52.8 \\
\shortstack[l]{CalliCanvas Layout-SFT-5000,\\pre-mixture} & 50 & 209/1151 & 18.2 \\[2pt]
\shortstack[l]{CalliCanvas Layout-SFT-9000,\\connected-writing mixture} & 50 & \textbf{582/1151} & \textbf{50.6} \\[2pt]
FontDiffuser & 50 & 0/1151 & 0.0 \\
\bottomrule
\end{tabular}
\end{appendixtablefit}
\end{supplementtable}

%% file: supplement/appendix_additions.tex
\input{sections/authentic_pages}
\input{sections/unicalli_evaluation}
\input{sections/zhuojg_evaluation}

%% file: supplement/sections/authentic_pages.tex
\subsection{Authentic Page Evaluation}
  \label{sec:authentic-pages}

\begin{table*}[!t]
  \centering
  \small
  \begin{minipage}[t]{.70\textwidth}
  \centering
  \setlength{\tabcolsep}{2.5pt}
  \caption{Evaluation on 100 authentic pages.}
  \label{tab:authentic-pages}
  \begin{tabular}{@{}lrrrrrr@{}}
  \toprule
  Method &
  \shortstack{OCR ACC\\(\%) $\uparrow$} &
  \shortstack{Box IoU\\$\uparrow$} &
  \shortstack{Ink IoU\\$\uparrow$} &
  \shortstack{LPIPS\\$\downarrow$} &
  \shortstack{Ours style\\pref. (\%)} &
  \shortstack{Ours layout\\pref. (\%)} \\
  \midrule
  GPT-Image-2.6~\cite{GPTImage26}
  & 81.55 & 0.0157 & 0.0208 & 0.4984 & 86.50 & 93.75 \\
  GPT-Image-2~\cite{GPTImage2}
  & \textbf{83.61} & 0.0095 & 0.0157 & 0.4874 & 93.00 & 97.00 \\
  Seedream-5~\cite{seedream2026}
  & 81.91 & 0.0537 & 0.0228 & 0.4981 & 80.00 & 93.25 \\
  FLUX.2-dev~\cite{flux2dev}
  & 2.36 & 0.0364 & 0.0198 & 0.4430 & 90.00 & 97.00 \\
  SenseNova-U1.5-8B-MoT~\cite{sensenovaU15}
  & 67.51 & 0.0165 & 0.0160 & 0.5044 & 99.00 & 95.50 \\
  OmniGen2~\cite{wu2025omnigen2}
  & -17.14 & 0.0255 & 0.0218 & 0.4595 & 76.50 & 99.00 \\
  Qwen-Image-Edit-2511~\cite{qwenimageedit2511}
  & -14.66 & 0.0779 & 0.0429 & 0.5706 & 96.00 & 99.50 \\
  BAGEL-7B-MoT~\cite{deng2025bagel}
  & -42.46 & 0.0405 & 0.0304 & 0.5706 & 97.00 & 100.00 \\
  \midrule
  CalliCanvas (Dense)
  & 82.32
  & \textbf{0.4225}
  & \textbf{0.1169}
  & \textbf{0.1985}
  & -- & -- \\
  \bottomrule
  \end{tabular}
  \end{minipage}\hfill
  \begin{minipage}[t]{.275\textwidth}
  \centering
  \begingroup
  \addtocounter{table}{-1}
  \renewcommand{\thetable}{S\arabic{table}a}
  \renewcommand{\theHtable}{supp.authentic.center.\arabic{table}}
  \caption{Within-column placement.}
  \label{tab:authentic-center-control}
  \endgroup
  \setlength{\tabcolsep}{3pt}
  \begin{tabular}{@{}lr@{}}
  \toprule
  Method & MAE (px) $\downarrow$ \\
  \midrule
  Uniform & 31.01 \\
  Reference pitch & 30.88 \\
  Reference extent & 30.89 \\
  Planner & \textbf{23.64} \\
  \bottomrule
  \end{tabular}

  \smallskip
  \raggedright
  Vertical center MAE at height 1024, averaged within each page and then
  across pages.
  \end{minipage}

  \par\smallskip
  \parbox{\textwidth}{\footnotesize
  Preference columns report preference scores for CalliCanvas against
  each baseline, evaluated by GPT-6-astra and averaged over
  both presentation orders; ties count as $0.5$.}

  \end{table*}

  We test transfer on 100 held-out historical pages (326 target columns;
  3,349 characters). Conventional border cropping, binarization, and
  isolated-noise removal retain the original arrangements; the rightmost two
  columns are unscored references. All methods follow the main protocol, and
  CalliCanvas achieves stronger layout and ink alignment (Table~\ref{tab:authentic-pages}).

  \noindent\textbf{Within-column placement.}
  We compare vertical placement using shared reference detections and
  Planner-predicted horizontal intervals. Reference pitch uses the median
  first center and spacing, reference extent interpolates endpoints, and Uniform
  uses 5\% margins. Mean center MAE is 23.64\,px for the Planner and
  30.88--31.01\,px for these rules (Table~\ref{tab:authentic-center-control}).

  \paragraph{Reference-based column breaks.}
  To assess the feasibility of automatic column breaking, we use the rounded
  mean character count of the two reference columns, with the remainder in the final
  column. A calligraphy expert judged outputs with rule-derived and supplied
  breaks similarly natural on 42 of 68 pages with different breaks. With half
  credit for ties, the rule scored 42.6\% versus 57.4\%. This supports the simple
  rule as a practical automatic option, with comparable layout naturalness in
  most evaluated cases.

%% file: supplement/sections/unicalli_evaluation.tex
\subsection{UniCalli Comparison}
\label{sec:supp-unicalli}

We evaluate the released UniCalli-base model~\cite{xu2026unicalli} under its five-character setting using 100 authentic column crops from 54 source pages and 17 writers supported by UniCalli, containing 500 target characters. Each target is a contiguous five-character crop that preserves the original within-column arrangement.
     
Each method receives the same five-character target text and the
same source-page target for evaluation. UniCalli-base uses its native
author/script labels and content guide, while CalliCanvas uses visual
reference columns together with its frozen Planner guide. Neither
method receives target pixels or target character boxes during
generation. 

For objective evaluation, the generated column, the real target,
and the reference are processed with the same whole-ink preprocessing.
A shared border-polarity rule is followed by a whole-ink crop, 4\%
padding, and aspect-ratio-preserving Lanczos resizing to a
$128\times640$ white canvas. No method-specific crop or quality
selection is applied. Transcription accuracy uses the same frozen
detection and recognition pipeline as the main benchmark, with
\[
\mathrm{ACC}=100\left(1-\frac{E}{N}\right),
\]
where $E$ is the total character-level edit distance and
$N=500$ is the number of target characters. The score is unclipped;
negative values indicate that the total edit distance exceeds the
target character count. The real-target OCR control scores $86.00\%$.

We report LPIPS~\cite{zhang2018perceptual} with the AlexNet network~\cite{krizhevsky2012alexnet}, RGB SSIM~\cite{wang2004ssim}, and foreground
Ink IoU. Ink IoU thresholds grayscale luminance at 128 and performs
no spatial registration. Each metric is averaged over the 100
paired cases.

For style preference, GPT-6-astra~\cite{GPT6Astra} compares the two normalized outputs
under the same visual reference. Every pair is evaluated in both
presentation orders, giving 200 judgments in total. Wins, ties, and
losses receive scores of $1$, $0.5$, and $0$, respectively. This
evaluation measures reference-style preference only; no layout
preference is collected. Confidence intervals are obtained from
10,000 bootstrap resamples clustered by source page.

\paragraph{OCR error analysis.}
Visual inspection of the 100 UniCalli outputs reveals recurring
weathered, rubbing-like textures, fragmented strokes, and border or
neighboring-column fragments. Saved detection overlays show that
peripheral marks and fragments can trigger extra character detections,
contributing to insertion errors in automated transcription.
For the 500 target characters, UniCalli yields 833 tokens in the
detector--recognizer output. Minimum-edit alignment gives 370 insertions,
123 substitutions, and 37 deletions, totaling 530 edits and $-6.00\%$
ACC. This insertion-heavy error profile explains the negative score;
CalliCanvas and the real-target control each incur 70 total edits.

%% file: supplement/sections/zhuojg_evaluation.tex
\subsection{ZHUOJG Character Evaluation}
\label{sec:additional-zhuojg}
\paragraph{Eight-reference evaluation.}
We conduct an additional evaluation on the public
ZHUOJG Chinese Calligraphy Dataset~\cite{zhuojg_dataset}\footnote{\href{https://github.com/zhuojg/chinese-calligraphy-dataset}{ZHUOJG public dataset repository}.}
to assess multi-reference generation. The test set
contains 19 source groups, each covering the same 64
target character identities, yielding 1,216 source--character
pairs (576 regular, 384 running, and 256 clerical).
Each source provides four reference banks, each containing
eight distinct reference glyphs.

\input{zhuojg_results}
\begin{figure}[!htbp]
\centering
\includegraphics[width=\linewidth]{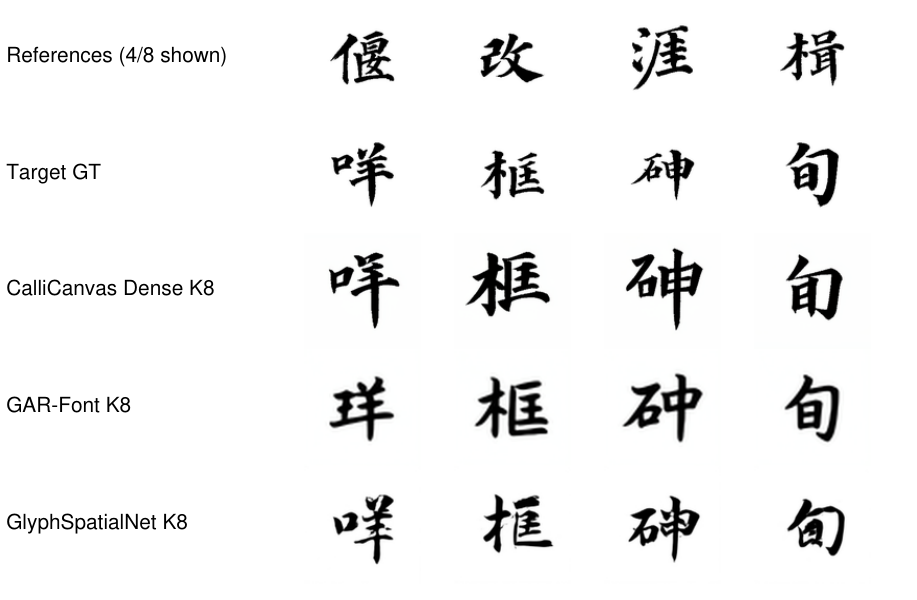}
\caption{Fixed-cell examples from one ZHUOJG source group with eight
unique references ($K=8$). Quantitative results cover all 1,216 pairs.}
\label{fig:additional-zhuojg}
\end{figure}

\paragraph{Generation setup and baselines.}
We arrange the eight reference glyphs in two columns,
with reference and content glyphs fitted within 192 pixels
of each $256^2$ cell. CalliCanvas uses Dense DPO-500
with the Planner bypassed, jointly generating eight target
characters in fixed cells on a $1024^2$ canvas using
28 denoising steps. No target pixels or character boxes
are provided.

We compare against GAR-Font~\cite{cai2026garfont} using its released
vision-only model with eight references ($64^2$;
Kaiti content, multinomial sampling, soft decoding,
temperature 1, top-$k$ 0, and top-$p$ 1)
\footnote{\href{https://github.com/xTryer-s/GAR-Font}{GAR-Font released implementation}.}
and GlyphSpatialNet~\cite{su2026glyphspatialnet},
which averages eight style embeddings ($128^2$;
five-step DDIM~\cite{song2021ddim})
\footnote{\href{https://github.com/sp777g/GlyphSpatialNet}{GlyphSpatialNet released implementation}.}.

\paragraph{Metrics and results.}
We report fixed-cell SSIM and AlexNet LPIPS on
$128^2$ cells.
We additionally evaluate normalized-glyph fidelity by
independently cropping output and target ink at
gray$<128$, resizing each crop to fit within $112^2$
while preserving aspect ratio, and centering it in
a $128^2$ canvas without enlarging smaller crops.
Results are averaged equally across source groups.
This second evaluation reduces the effect of translation and scale,
so it measures local glyph fidelity in addition to fixed-cell page
alignment.

With eight references, CalliCanvas achieves higher SSIM
and lower LPIPS than GAR-Font and GlyphSpatialNet
under both fixed-cell and normalized-glyph evaluation
(Table~\ref{tab:additional-zhuojg}).

%% file: supplement/zhuojg_results.tex
\begin{supplementtable}
\centering\small\setlength{\tabcolsep}{3pt}
\caption{External multi-reference comparison on all 1,216 ZHUOJG pairs.
All methods use eight unique reference glyphs ($K=8$). CalliCanvas generates eight different
targets jointly and evaluates every cell. 
Best values in each column are bold.}
\label{tab:additional-zhuojg}
\begin{appendixtablefit}
\begin{tabular}{@{}lrr@{}}
\toprule
Method & Cell SSIM $\uparrow$ & Cell LPIPS $\downarrow$\\
\midrule
CalliCanvas Dense K8 & \textbf{.7236} & \textbf{.2393}\\
GAR-Font K8~\cite{cai2026garfont} & .7202 & .2968\\
GlyphSpatialNet K8~\cite{su2026glyphspatialnet} & .7205 & .2561\\
\bottomrule
\end{tabular}
\end{appendixtablefit}

\medskip
\begin{appendixtablefit}
\begin{tabular}{@{}lrrr@{}}
\toprule
Method & \shortstack{Glyph\\SSIM $\uparrow$} & \shortstack{Glyph\\LPIPS $\downarrow$} & Ink IoU $\uparrow$\\
\midrule
CalliCanvas Dense K8 & \textbf{.4781} & \textbf{.2956} & .3355\\
GAR-Font K8 & .4381 & .4376 & \textbf{.3565}\\
GlyphSpatialNet K8 & .4524 & .3412 & .3114\\
\bottomrule
\end{tabular}
\end{appendixtablefit}
\end{supplementtable}

%% file: supplement/sections/length_acc_supplement.tex
\subsection{Fixed-source length stress test}
\label{sec:supp-length-acc}
\begin{figure}[!htb]
\centering
\includegraphics[width=\linewidth]{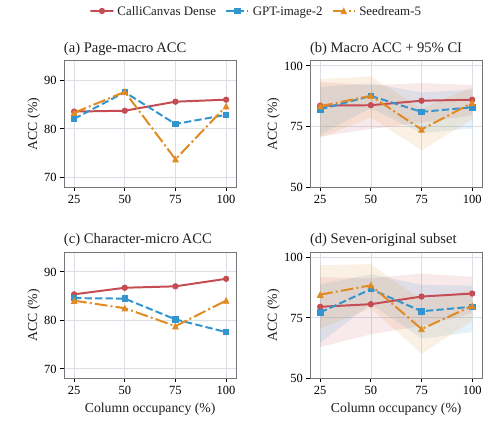}
\caption{ACC versus requested column occupancy. Bands show 95\%
original-page bootstrap intervals. The lower-right panel excludes the three
originals with only one distinct target source column. The charts report page-macro ACC
(equal page weights) and character-micro ACC (pooled edit counts).
}
\label{fig:supp-length-acc}
\end{figure}

\paragraph{Inputs.}
Ten image-isolated originals are selected with a fixed seed. Each provides
two reference columns and a target-column pool sampled uniformly with
replacement. Width, gap, and scale remain fixed. For a page with capacity
$C$, nested prefixes contain $\lceil qC\rceil$ complete columns for
$q\in\{0.25,0.50,0.75,1.00\}$. Targets span 4--313 characters and up to
21 columns. Reference columns are excluded from targets; unlike the main
benchmark, this stress test does not cap target repetition.

\paragraph{Full-system comparison.}
CalliCanvas uses the frozen absolute-width Planner and Dense DPO-500
Writer with 28 steps and a shared seed across each original's four conditions.
Predicted layouts are not resized to fit the canvas.
GPT-Image-2~\cite{GPTImage2} and Seedream-5~\cite{seedream2026} receive the same reference, strings, and
main-benchmark prompt, without a Planner guide. GPT uses high quality at
$1024^2$; Seedream's complete 2K output is resized to $1024^2$.
For this stress test, the detection cap is increased to 1,252 for all methods.

\paragraph{Results and interpretation.}
CalliCanvas shows the smallest variation in macro-ACC
across the four lengths.

%% file: supplement/appendix_reference_count.tex
\subsection{Reference-character availability}
\label{sec:additional-reference-count}
To test sensitivity to reference count, a fixed seed selects 12 image-isolated
originals (six conventional, six high-column). Each uses 1, 2, 4, 8, or all
16--38 reference characters, yielding 60 outputs.

\paragraph{Controlled inputs.}
Both stages use the same $512\times1024$ reference: nested prefixes interleaved
across two columns retain their scale and coordinates; the rest is whitened.
Full uses the original image. We fix the absolute-width Planner (update 5,250),
Dense DPO-500 Writer, text and breaks, per-page seed, $1024^2$ output, and 28 steps.
\input{reference_count_results}

\paragraph{Results.}
Full yields 88.16\% ACC and 0.324 Box IoU; real-target OCR ACC is 85.96\%.
More reference characters improve Box IoU and bring style preference closer
to Full. Glyph-correctness preference is nonmonotonic; all four CIs include 50\%.

%% file: supplement/reference_count_results.tex
\begin{supplementtable}
\centering
\caption{Reference-character ablation. Preference scores (\%) are for reduced
references against Full. Preference cells include sample counts and
95\% CIs.}
\label{tab:additional-reference-count}
\small
\setlength{\tabcolsep}{2pt}
\begin{appendixtablefit}
\begin{tabular}{@{}lrrrr@{}}
\toprule
\shortstack[l]{Ref.\\chars} & Style pref. & Glyph pref. & ACC (\%) & Box IoU \\
\midrule
1 & \shortstack[r]{0.00 ($n=12$)\\$[0.00,0.00]$}
  & \shortstack[r]{47.73 ($n=11$)\\$[29.55,68.18]$} & 79.85 & 0.084 \\
2 & \shortstack[r]{4.17 ($n=12$)\\$[0.00,12.50]$}
  & \shortstack[r]{41.67 ($n=12$)\\$[25.00,60.42]$} & 87.42 & 0.189 \\
4 & \shortstack[r]{9.09 ($n=11$)\\$[0.00,22.73]$}
  & \shortstack[r]{36.36 ($n=11$)\\$[20.45,54.55]$} & 86.45 & 0.261 \\
8 & \shortstack[r]{20.83 ($n=12$)\\$[4.17,41.67]$}
  & \shortstack[r]{45.83 ($n=12$)\\$[33.33,58.33]$} & 85.71 & 0.302 \\
\bottomrule
\end{tabular}
\end{appendixtablefit}
\end{supplementtable}

%% file: supplement/sections/additional_qualitative_comparisons.tex
\makeatletter
\setlength{\@dblfpsep}{2pt}
\makeatother
\newcommand{\suppvisualpanel}[2]{%
  \begin{figure*}[p]
    \centering
    \includegraphics[width=#1\textwidth]{figures/visual_panels/#2.pdf}
  \end{figure*}%
}
\begin{figure*}[p]
  \begin{minipage}{\textwidth}
\section{Qualitative Results and Applications}
\subsection{Additional Qualitative Comparisons}
\label{sec:supp-additional-qualitative}
Figures~\ref{fig:supp-comparison-proprietary} and~\ref{fig:supp-comparison-open}
show six examples from CalliCanvasBench and the authentic-page evaluation set.

  \par\medskip
  \centering
  \includegraphics[width=.90\textwidth]{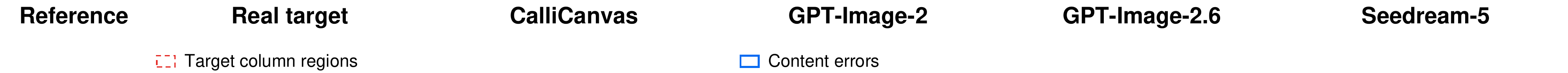}\par\nointerlineskip
  \includegraphics[width=.90\textwidth]{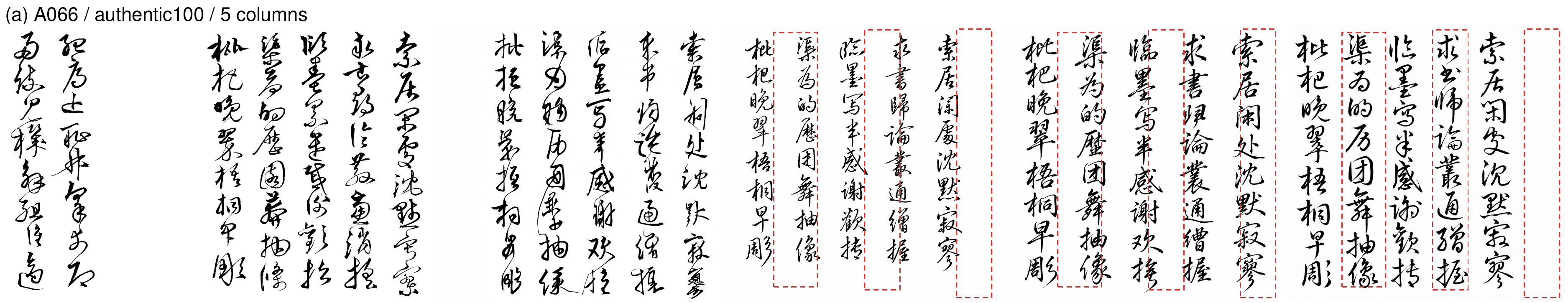}
  \end{minipage}
\end{figure*}
\suppvisualpanel{.90}{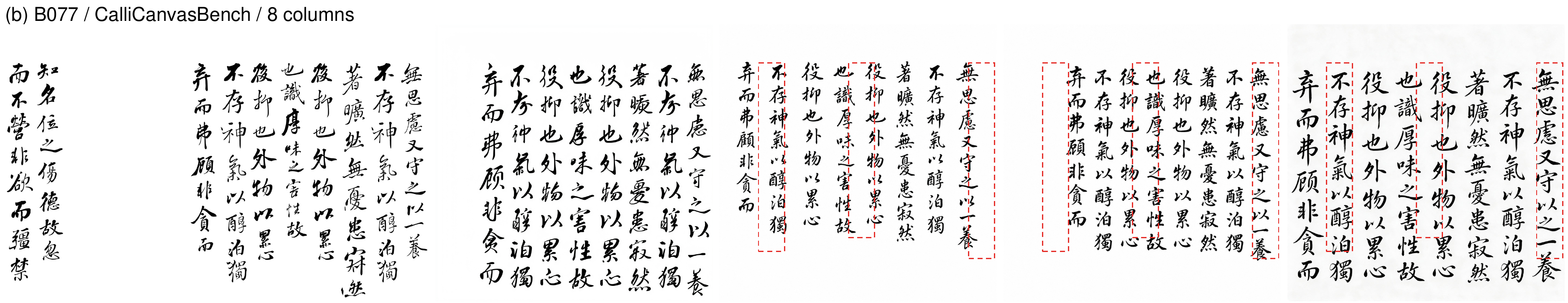}
\suppvisualpanel{.90}{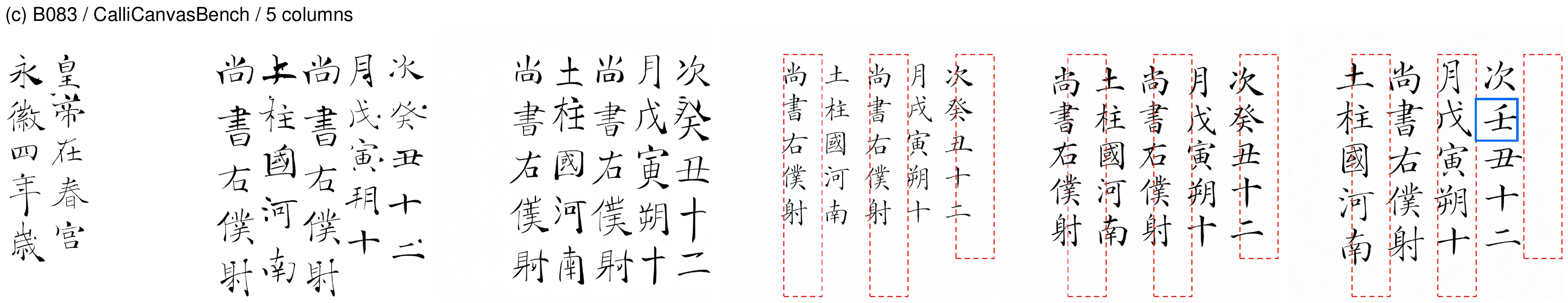}
\suppvisualpanel{.90}{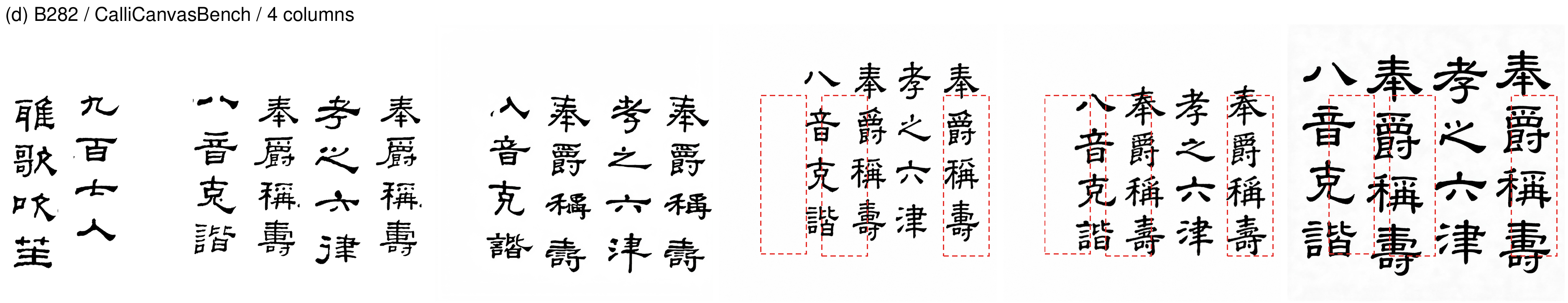}
\suppvisualpanel{.90}{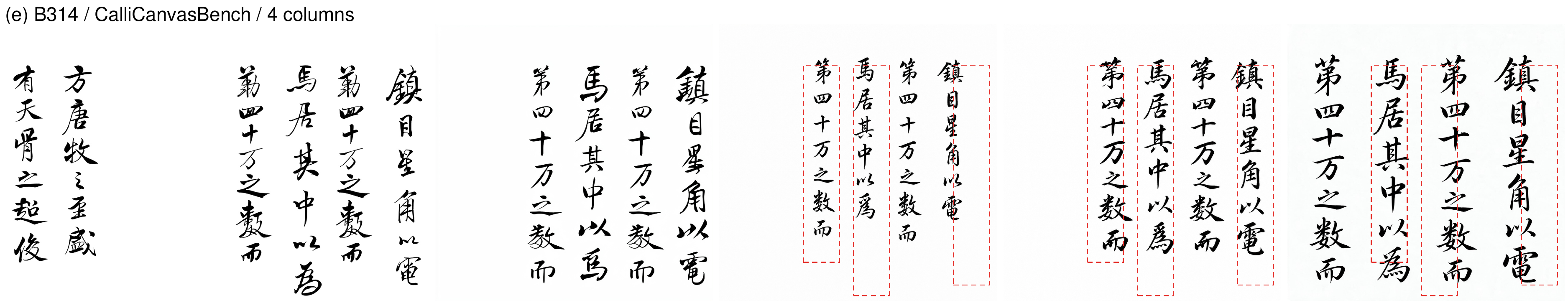}
\begin{figure*}[p]
  \centering
  \includegraphics[width=.90\textwidth]{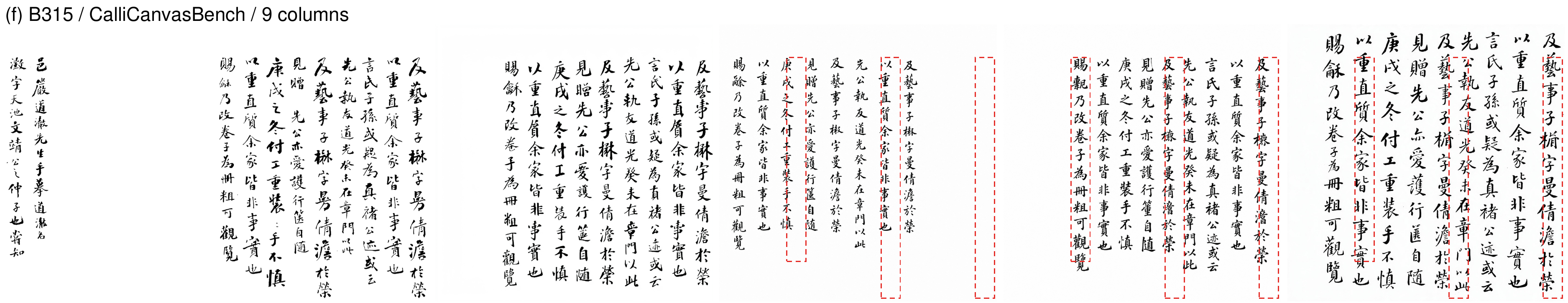}
  \caption{Qualitative comparisons with proprietary models. Red dashed boxes indicate target column regions; blue boxes highlight selected content errors.}
  \label{fig:supp-comparison-proprietary}
\end{figure*}

\begin{figure*}[p]
  \centering
  \includegraphics[width=.97\textwidth]{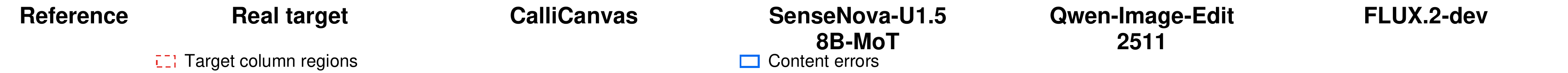}\par\nointerlineskip
  \includegraphics[width=.97\textwidth]{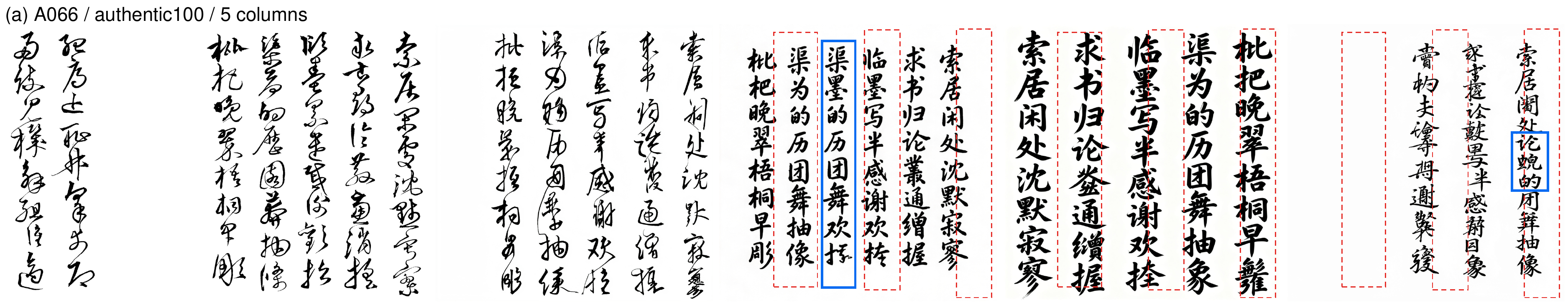}
\end{figure*}
\suppvisualpanel{.97}{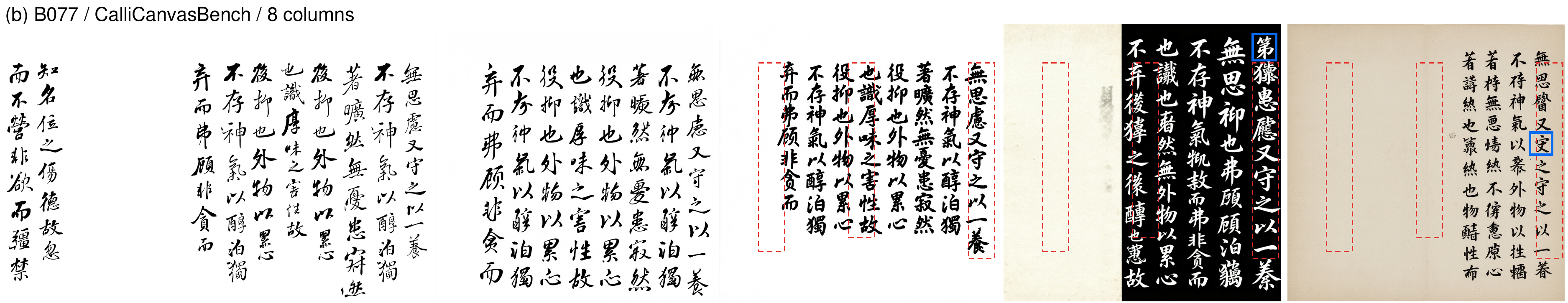}
\suppvisualpanel{.97}{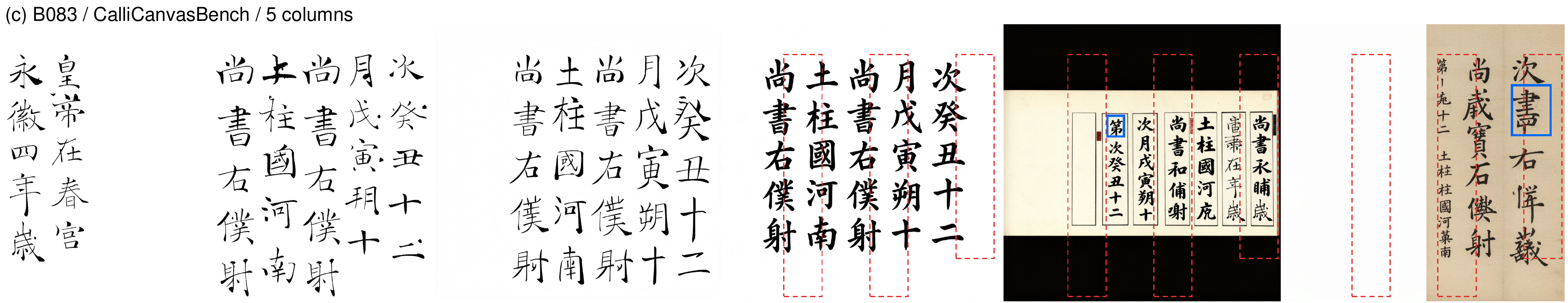}
\suppvisualpanel{.97}{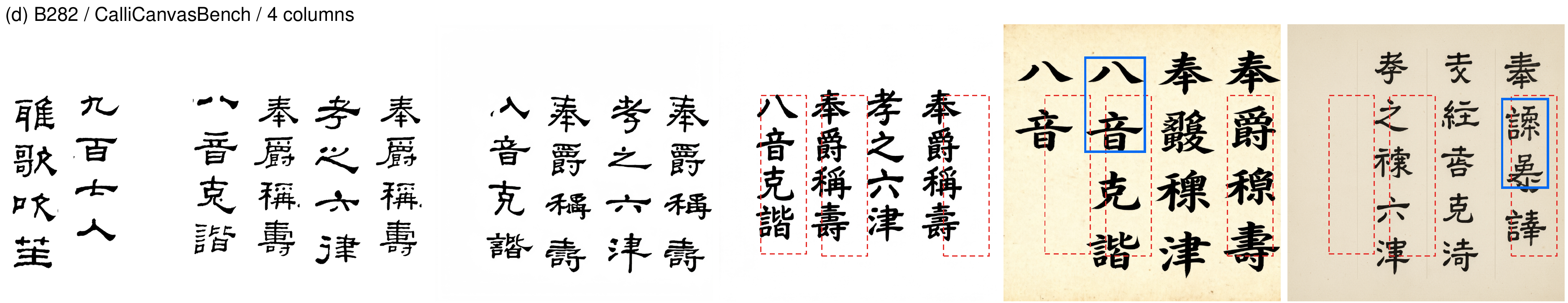}
\suppvisualpanel{.97}{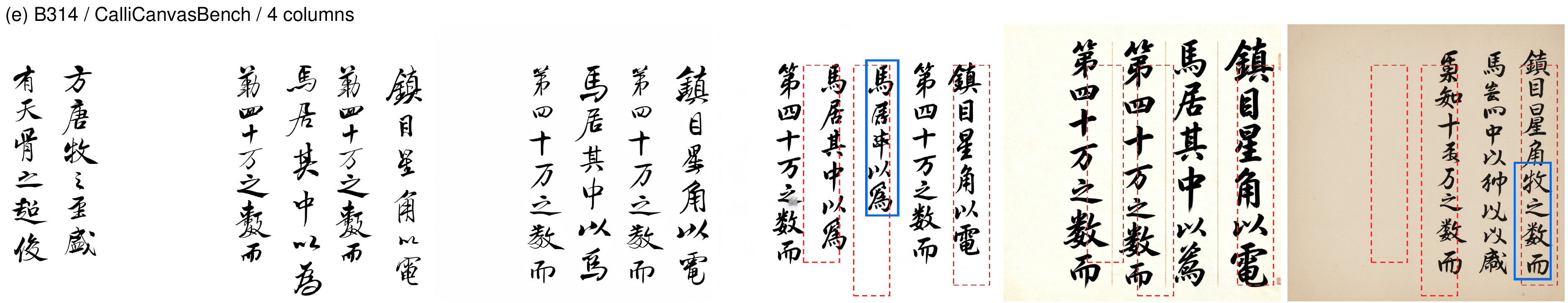}
\begin{figure*}[p]
  \centering
  \includegraphics[width=.97\textwidth]{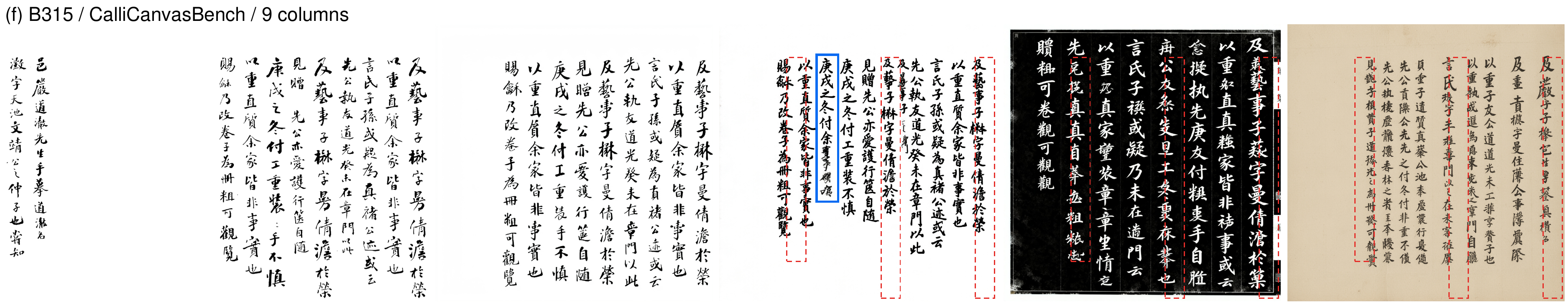}
  \caption{Qualitative comparisons with open models. The same six examples are shown. Red dashed boxes indicate target column regions; blue boxes highlight selected content errors.}
  \label{fig:supp-comparison-open}
\end{figure*}

%% file: supplement/sections/handscroll_applications.tex
\begin{figure*}[p]
  \begin{minipage}{\textwidth}
  \subsection{Handscroll Applications}
  \label{sec:supp-handscroll}

  A VLM assigns a reference image to each handscroll region, and
  CalliCanvas generates the corresponding calligraphy. We combine
  the generated regions with backgrounds and seals to create the
  handscrolls shown in Fig.~\ref{fig:supp-handscroll-six}.

      \par\medskip
      \centering
      \includegraphics[width=.95\textwidth]{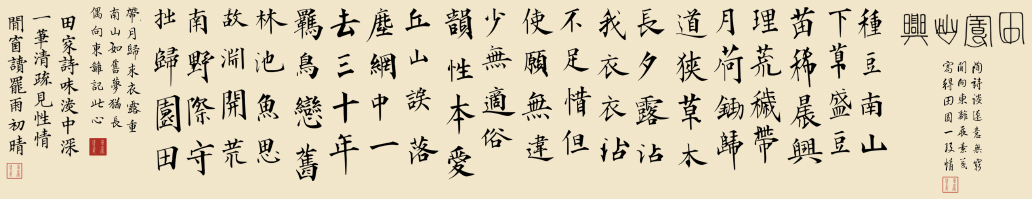}
  \end{minipage}
\end{figure*}
\suppvisualpanel{.95}{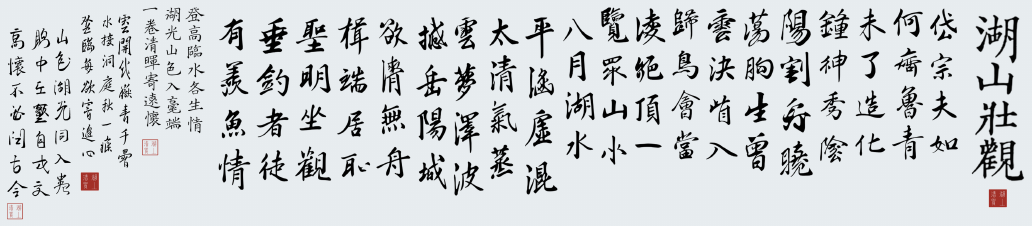}
\suppvisualpanel{.95}{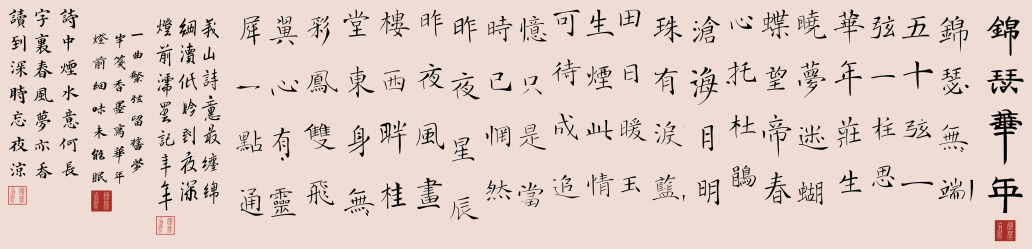}
\suppvisualpanel{.95}{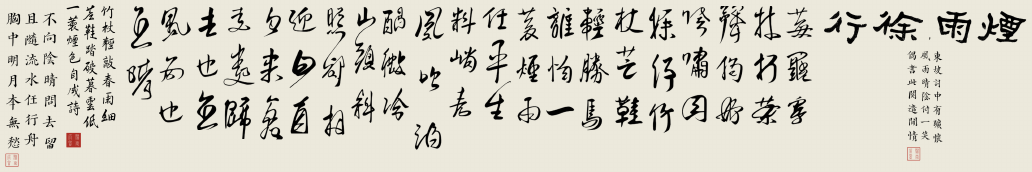}
\suppvisualpanel{.95}{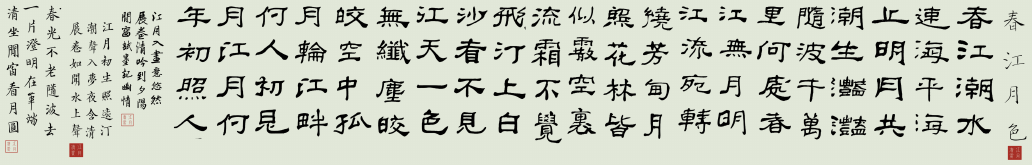}
\begin{figure*}[p]
      \centering
      \includegraphics[width=.95\textwidth]{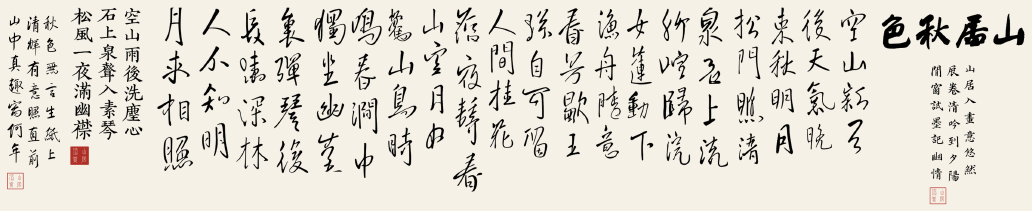}
      \caption{Handscroll applications with VLM-guided reference
      assignment and CalliCanvas generation.}
      \label{fig:supp-handscroll-six}
\end{figure*}

%% file: main.bbl
\begin{thebibliography}{91}
\providecommand{\natexlab}[1]{#1}
\providecommand{\url}[1]{\texttt{#1}}
\expandafter\ifx\csname urlstyle\endcsname\relax
  \providecommand{\doi}[1]{doi: #1}\else
  \providecommand{\doi}{doi: \begingroup \urlstyle{rm}\Url}\fi

\bibitem[{Alibaba Cloud}(2026{\natexlab{a}})]{qwen3vlplus_docs}
{Alibaba Cloud}.
\newblock Image and video understanding, 2026{\natexlab{a}}.
\newblock {Qwen3-VL-Plus} API documentation. Accessed: 2026-11-16.

\bibitem[{Alibaba Cloud}(2026{\natexlab{b}})]{qwenmodelstudio2026}
{Alibaba Cloud}.
\newblock Text generation and visual understanding, 2026{\natexlab{b}}.
\newblock Accessed: 2026-11-16.

\bibitem[Azadi et~al.(2018)Azadi, Fisher, Kim, Wang, Shechtman, and
  Darrell]{azadi2018emd}
Samaneh Azadi, Matthew Fisher, Vladimir Kim, Zhaowen Wang, Eli Shechtman, and
  Trevor Darrell.
\newblock {Multi-content GAN for Few-Shot Font Style Transfer}.
\newblock In \emph{Proceedings of the IEEE/CVF Conference on Computer Vision
  and Pattern Recognition}, pages 7564--7573, 2018.

\bibitem[Bhunia et~al.(2021)Bhunia, Khan, Cholakkal, Anwer, Khan, and
  Shah]{bhunia2021hwt}
Ankan~Kumar Bhunia, Salman Khan, Hisham Cholakkal, Rao~Muhammad Anwer,
  Fahad~Shahbaz Khan, and Mubarak Shah.
\newblock {Handwriting Transformers}.
\newblock In \emph{Proceedings of the IEEE/CVF International Conference on
  Computer Vision}, pages 1066--1074, 2021.

\bibitem[{Black Forest Labs}(2025)]{flux2dev}
{Black Forest Labs}.
\newblock Flux.2 official inference repository, 2025.
\newblock Accessed: 2026-11-16.

\bibitem[{Black Forest Labs}(2026)]{bfl2026klein}
{Black Forest Labs}.
\newblock {FLUX.2 [klein]}: Towards interactive visual intelligence, 2026.

\bibitem[Cai et~al.(2026)Cai, Luo, and Lian]{cai2026garfont}
Haonan Cai, Yuxuan Luo, and Zhouhui Lian.
\newblock Beyond patches: Global-aware autoregressive model for multimodal
  few-shot font generation.
\newblock In \emph{Proceedings of the IEEE/CVF Conference on Computer Vision
  and Pattern Recognition}, pages 517--528, 2026.

\bibitem[Cha et~al.(2020)Cha, Chun, Lee, Lee, Kim, and Lee]{cha2020dmfont}
Junbum Cha, Sanghyuk Chun, Gayoung Lee, Bado Lee, Seonghyeon Kim, and Hwalsuk
  Lee.
\newblock {Few-Shot Compositional Font Generation with Dual Memory}.
\newblock In \emph{European Conference on Computer Vision}, pages 735--751,
  2020.

\bibitem[Chen et~al.(2023)Chen, Huang, Lv, Cui, Chen, and
  Wei]{chen2023textdiffuser}
Jingye Chen, Yupan Huang, Tengchao Lv, Lei Cui, Qifeng Chen, and Furu Wei.
\newblock {TextDiffuser}: Diffusion models as text painters.
\newblock In \emph{Advances in Neural Information Processing Systems}, pages
  9353--9387, 2023.

\bibitem[Chen et~al.(2024)Chen, Huang, Lv, Cui, Chen, and
  Wei]{chen2024textdiffuser2}
Jingye Chen, Yupan Huang, Tengchao Lv, Lei Cui, Qifeng Chen, and Furu Wei.
\newblock {TextDiffuser-2: Unleashing the Power of Language Models for Text
  Rendering}.
\newblock In \emph{European Conference on Computer Vision}, pages 386--402,
  2024.

\bibitem[Chen et~al.(2026)Chen, Shen, Ye, Cao, Tu, Bouganis, Zhao, and
  Chen]{chen2024deltadit}
Pengtao Chen, Mingzhu Shen, Peng Ye, Jianjian Cao, Chongjun Tu, Christos-Savvas
  Bouganis, Yiren Zhao, and Tao Chen.
\newblock {$\Delta$-DiT: Accelerating Diffusion Transformers without Training
  via Denoising Property Alignment}.
\newblock \emph{International Journal of Computer Vision}, 134\penalty0 (6),
  2026.
\newblock Article 276.

\bibitem[Cheng et~al.(2025)Cheng, Chen, and Jia]{cheng2025cat}
Xinle Cheng, Zhuoming Chen, and Zhihao Jia.
\newblock {CAT} pruning: Cluster-aware token pruning for text-to-image
  diffusion models.
\newblock \emph{arXiv preprint arXiv:2502.00433}, 2025.

\bibitem[Chung et~al.(2026)Chung, Hyun, Lee, Han, Cha, Wee, Hong, and
  Heo]{chung2026seacache}
Jiwoo Chung, Sangeek Hyun, MinKyu Lee, Byeongju Han, Geonho Cha, Dongyoon Wee,
  Youngjun Hong, and Jae-Pil Heo.
\newblock Seacache: Spectral-evolution-aware cache for accelerating diffusion
  models.
\newblock In \emph{Proceedings of the IEEE/CVF Conference on Computer Vision
  and Pattern Recognition}, pages 14283--14294, 2026.

\bibitem[Cui et~al.(2026)Cui, Yang, Ji, Jiang, Shi, Wang, Song, Xie, Koto, and
  Chen]{cui2026textalign}
Mingxuan Cui, Jingpu Yang, Fengxian Ji, Qian Jiang, Zhecheng Shi, Jiaming Wang,
  Zirui Song, Zhuohan Xie, Fajri Koto, and Xiuying Chen.
\newblock {TextAlign}: Preference alignment for text rendering with
  hierarchical rewards.
\newblock \emph{arXiv preprint arXiv:2605.19320}, 2026.

\bibitem[{DeepSeek}(2026)]{deepseekflash2026}
{DeepSeek}.
\newblock {DeepSeek API Documentation}, 2026.
\newblock Accessed: 2026-11-16.

\bibitem[Deng et~al.(2025)Deng, Zhu, Li, Gou, Li, Wang, Zhong, Yu, Nie, Song,
  Shi, and Fan]{deng2025bagel}
Chaorui Deng, Deyao Zhu, Kunchang Li, Chenhui Gou, Feng Li, Zeyu Wang, Shu
  Zhong, Weihao Yu, Xiaonan Nie, Ziang Song, Guang Shi, and Haoqi Fan.
\newblock Emerging properties in unified multimodal pretraining.
\newblock \emph{arXiv preprint arXiv:2505.14683}, 2025.

\bibitem[Dettmers et~al.(2021)Dettmers, Lewis, Shleifer, and
  Zettlemoyer]{dettmers2021optimizers}
Tim Dettmers, Mike Lewis, Sam Shleifer, and Luke Zettlemoyer.
\newblock 8-bit optimizers via block-wise quantization.
\newblock \emph{arXiv preprint arXiv:2110.02861}, 2021.

\bibitem[Dettmers et~al.(2023)Dettmers, Pagnoni, Holtzman, and
  Zettlemoyer]{dettmers2023qlora}
Tim Dettmers, Artidoro Pagnoni, Ari Holtzman, and Luke Zettlemoyer.
\newblock {QLoRA}: Efficient finetuning of quantized {LLMs}.
\newblock \emph{arXiv preprint arXiv:2305.14314}, 2023.

\bibitem[Dosovitskiy et~al.(2021)Dosovitskiy, Beyer, Kolesnikov, Weissenborn,
  Zhai, Unterthiner, Dehghani, Minderer, Heigold, Gelly, Uszkoreit, and
  Houlsby]{dosovitskiy2021vit}
Alexey Dosovitskiy, Lucas Beyer, Alexander Kolesnikov, Dirk Weissenborn,
  Xiaohua Zhai, Thomas Unterthiner, Mostafa Dehghani, Matthias Minderer, Georg
  Heigold, Sylvain Gelly, Jakob Uszkoreit, and Neil Houlsby.
\newblock An image is worth 16x16 words: Transformers for image recognition at
  scale.
\newblock In \emph{International Conference on Learning Representations}, 2021.

\bibitem[Esser et~al.(2024)Esser, Kulal, Blattmann, Entezari, M{\"u}ller,
  Saini, Levi, Lorenz, Sauer, Boesel, Podell, Dockhorn, English, and
  Rombach]{esser2024sd3}
Patrick Esser, Sumith Kulal, Andreas Blattmann, Rahim Entezari, Jonas
  M{\"u}ller, Harry Saini, Yam Levi, Dominik Lorenz, Axel Sauer, Frederic
  Boesel, Dustin Podell, Tim Dockhorn, Zion English, and Robin Rombach.
\newblock {Scaling Rectified Flow Transformers for High-Resolution Image
  Synthesis}.
\newblock In \emph{International Conference on Machine Learning}, pages
  12606--12633, 2024.

\bibitem[Feng et~al.(2023)Feng, Zhu, Fu, Jampani, Akula, He, Basu, Wang, and
  Wang]{feng2023layoutgpt}
Weixi Feng, Wanrong Zhu, Tsu-Jui Fu, Varun Jampani, Arjun Akula, Xuehai He, S
  Basu, Xin~Eric Wang, and William~Yang Wang.
\newblock {LayoutGPT: Compositional Visual Planning and Generation with Large
  Language Models}.
\newblock In \emph{Advances in Neural Information Processing Systems}, pages
  18225--18250, 2023.

\bibitem[Fogel et~al.(2020)Fogel, Averbuch-Elor, Cohen, Mazor, and
  Litman]{fogel2020scrabblegan}
Sharon Fogel, Hadar Averbuch-Elor, Sarel Cohen, Shai Mazor, and Roee Litman.
\newblock {ScrabbleGAN: Semi-Supervised Varying Length Handwritten Text
  Generation}.
\newblock In \emph{Proceedings of the IEEE/CVF Conference on Computer Vision
  and Pattern Recognition}, pages 4324--4333, 2020.

\bibitem[Gao et~al.(2019)Gao, Guo, Lian, Tang, and Xiao]{gao2019agis}
Yue Gao, Yuan Guo, Zhouhui Lian, Yingmin Tang, and Jianguo Xiao.
\newblock {Artistic glyph image synthesis via one-stage few-shot learning}.
\newblock \emph{ACM Transactions on Graphics}, 38\penalty0 (6):\penalty0 1--12,
  2019.

\bibitem[{Google}(2026)]{NanoBanana21}
{Google}.
\newblock {Gemini Nano Banana 2.1}, 2026.
\newblock Accessed: 2026-11-16.

\bibitem[{Google DeepMind}(2025)]{NanoBananaPro}
{Google DeepMind}.
\newblock Introducing nano banana pro, 2025.
\newblock Accessed: 2026-11-05.

\bibitem[He et~al.(2024)He, Chen, Wang, Liu, Du, Tao, and Yu]{he2024difffont}
Haibin He, Xinyuan Chen, Chaoyue Wang, Juhua Liu, Bo Du, Dacheng Tao, and Qiao
  Yu.
\newblock {Diff-Font: Diffusion Model for Robust One-Shot Font Generation}.
\newblock \emph{International Journal of Computer Vision}, 132\penalty0
  (11):\penalty0 5372--5386, 2024.

\bibitem[Ho et~al.(2020)Ho, Jain, and Abbeel]{ho2020ddpm}
Jonathan Ho, Ajay Jain, and Pieter Abbeel.
\newblock {Denoising Diffusion Probabilistic Models}.
\newblock In \emph{Advances in Neural Information Processing Systems}, pages
  6840--6851, 2020.

\bibitem[Hu et~al.(2022)Hu, Shen, Wallis, Allen-Zhu, Li, Wang, Wang, and
  Chen]{hu2022lora}
Edward~J. Hu, Yelong Shen, Phillip Wallis, Zeyuan Allen-Zhu, Yuanzhi Li, Shean
  Wang, Lu Wang, and Weizhu Chen.
\newblock {LoRA}: Low-rank adaptation of large language models.
\newblock In \emph{International Conference on Learning Representations}, 2022.

\bibitem[Kang et~al.(2020)Kang, Riba, Wang, Rusiñol, Fornés, and
  Villegas]{kang2020ganwriting}
Lei Kang, Pau Riba, Yaxing Wang, Marçal Rusiñol, Alicia Fornés, and Mauricio
  Villegas.
\newblock {GANwriting: Content-Conditioned Generation of Styled Handwritten
  Word Images}.
\newblock In \emph{European Conference on Computer Vision}, pages 273--289,
  2020.

\bibitem[Krizhevsky et~al.(2012)Krizhevsky, Sutskever, and
  Hinton]{krizhevsky2012alexnet}
Alex Krizhevsky, Ilya Sutskever, and Geoffrey~E. Hinton.
\newblock {ImageNet} classification with deep convolutional neural networks.
\newblock In \emph{Advances in Neural Information Processing Systems}, 2012.

\bibitem[Li and Lian(2024)]{li2024hfhfont}
Hua Li and Zhouhui Lian.
\newblock {HFH-Font}: Few-shot {Chinese} font synthesis with higher quality,
  faster speed, and higher resolution.
\newblock \emph{ACM Transactions on Graphics}, 43\penalty0 (6):\penalty0 1--16,
  2024.

\bibitem[Li et~al.(2023)Li, Liu, Wu, Mu, Yang, Gao, Li, and Lee]{li2023gligen}
Yuheng Li, Haotian Liu, Qingyang Wu, Fangzhou Mu, Jianwei Yang, Jianfeng Gao,
  Chunyuan Li, and Yong~Jae Lee.
\newblock {GLIGEN: Open-Set Grounded Text-to-Image Generation}.
\newblock In \emph{Proceedings of the IEEE/CVF Conference on Computer Vision
  and Pattern Recognition}, pages 22511--22521, 2023.

\bibitem[Lian et~al.(2024)Lian, Li, Yala, and Darrell]{lian2024llmgrounded}
Long Lian, Boyi Li, Adam Yala, and Trevor Darrell.
\newblock {LLM-grounded Diffusion: Enhancing Prompt Understanding of
  Text-to-Image Diffusion Models with Large Language Models}.
\newblock \emph{Transactions on Machine Learning Research}, 2024.

\bibitem[Lian et~al.(2019)Lian, Zhao, Chen, and Xiao]{lian2019easyfont}
Zhouhui Lian, Bo Zhao, Xudong Chen, and Jianguo Xiao.
\newblock {EasyFont}: A style learning based system to easily build your
  large-scale handwriting fonts.
\newblock \emph{ACM Transactions on Graphics}, 38\penalty0 (1):\penalty0 1--18,
  2019.

\bibitem[Liao et~al.(2024)Liao, Li, Fei, and Xia]{liao2024calliffusionv2}
Qisheng Liao, Liang Li, Yulang Fei, and Gus Xia.
\newblock {CalliffusionV2}: Personalized natural calligraphy generation with
  flexible multi-modal control.
\newblock \emph{arXiv preprint arXiv:2410.03787}, 2024.

\bibitem[Lipman et~al.(2023)Lipman, Chen, Ben-Hamu, Nickel, and
  Le]{lipman2023flow}
Yaron Lipman, Ricky T.~Q. Chen, Heli Ben-Hamu, Maximilian Nickel, and Matthew
  Le.
\newblock Flow matching for generative modeling.
\newblock In \emph{International Conference on Learning Representations}, 2023.

\bibitem[Liu et~al.(2026)Liu, Cai, Zhou, Lin, Kong, Huang, Pan, Xu, Zou, Tang,
  Zheng, and Zhang]{liu2025freqca}
Jiacheng Liu, Peiliang Cai, Qinming Zhou, Yuqi Lin, Deyang Kong, Benhao Huang,
  Yupei Pan, Haowen Xu, Chang Zou, Junshu Tang, Shikang Zheng, and Linfeng
  Zhang.
\newblock {FreqCa}: Accelerating image generation and editing via
  frequency-aware caching.
\newblock In \emph{Advances in Neural Information Processing Systems}, 2026.
\newblock To appear.

\bibitem[Liu et~al.(2022)Liu, Liu, Ding, He, and Yi]{liu2022xmpfont}
Wei Liu, Fangyue Liu, Fei Ding, Qian He, and Zili Yi.
\newblock {XMP-Font: Self-Supervised Cross-Modality Pre-training for Few-Shot
  Font Generation}.
\newblock In \emph{Proceedings of the IEEE/CVF Conference on Computer Vision
  and Pattern Recognition}, pages 7905--7914, 2022.

\bibitem[Liu et~al.(2023)Liu, Gong, and Liu]{liu2023rectified}
Xingchao Liu, Chengyue Gong, and Qiang Liu.
\newblock {Flow Straight and Fast: Learning to Generate and Transfer Data with
  Rectified Flow}.
\newblock In \emph{International Conference on Learning Representations}, 2023.

\bibitem[Liu and Lian(2024)]{liu2024deepcallifont}
Yitian Liu and Zhouhui Lian.
\newblock {DeepCalliFont}: Few-shot {Chinese} calligraphy font synthesis by
  integrating dual-modality generative models.
\newblock In \emph{Proceedings of the AAAI Conference on Artificial
  Intelligence}, pages 3774--3782, 2024.

\bibitem[Liu et~al.(2024)Liu, Liang, Liang, Luo, Li, Huang, and
  Yuan]{liu2024glyphbyt5}
Zeyu Liu, Weicong Liang, Zhanhao Liang, Chong Luo, Ji Li, Gao Huang, and Yuhui
  Yuan.
\newblock {Glyph-ByT5: A Customized Text Encoder for Accurate Visual Text
  Rendering}.
\newblock In \emph{European Conference on Computer Vision}, pages 361--377,
  2024.

\bibitem[Loshchilov and Hutter(2017)]{loshchilov2017adamw}
Ilya Loshchilov and Frank Hutter.
\newblock Decoupled weight decay regularization.
\newblock \emph{arXiv preprint arXiv:1711.05101}, 2017.

\bibitem[Lu et~al.(2022)Lu, Zhou, Bao, Chen, Li, and Zhu]{lu2022dpmsolverpp}
Cheng Lu, Yuhao Zhou, Fan Bao, Jianfei Chen, Chongxuan Li, and Jun Zhu.
\newblock {DPM-Solver++}: Fast solver for guided sampling of diffusion
  probabilistic models.
\newblock \emph{arXiv preprint arXiv:2211.01095}, 2022.

\bibitem[Luo et~al.(2024)Luo, Wu, and Lian]{luo2024callirewrite}
Yuxuan Luo, Zekun Wu, and Zhouhui Lian.
\newblock {CalliRewrite}: Recovering handwriting behaviors from calligraphy
  images without supervision.
\newblock In \emph{2024 IEEE International Conference on Robotics and
  Automation (ICRA)}, pages 8671--8678. IEEE, 2024.

\bibitem[Luo et~al.(2025)Luo, Tang, Huang, Hao, and Lian]{luo2025callireader}
Yuxuan Luo, Jiaqi Tang, Chenyi Huang, Feiyang Hao, and Zhouhui Lian.
\newblock {CalliReader}: Contextualizing {Chinese} calligraphy via an
  embedding-aligned vision-language model.
\newblock In \emph{2025 IEEE/CVF International Conference on Computer Vision
  (ICCV)}, pages 23030--23040, 2025.

\bibitem[Luo et~al.(2026)Luo, Zhang, Zhang, Guo, Lian, and Lu]{luo2026sciforma}
Yuxuan Luo, Peng Zhang, Xinjie Zhang, Xun Guo, Zhouhui Lian, and Yan Lu.
\newblock {SciForma}: Structure-faithful generation of scientific diagrams.
\newblock In \emph{Proceedings of the SIGGRAPH Asia 2026 Conference Papers},
  pages 1--12, 2026.

\bibitem[Ma et~al.(2024)Ma, Fang, and Wang]{ma2024deepcache}
Xinyin Ma, Gongfan Fang, and Xinchao Wang.
\newblock {DeepCache: Accelerating Diffusion Models for Free}.
\newblock In \emph{Proceedings of the IEEE/CVF Conference on Computer Vision
  and Pattern Recognition}, pages 15762--15772, 2024.

\bibitem[Mou et~al.(2024)Mou, Wang, Xie, Wu, Zhang, Qi, and
  Shan]{mou2024adapter}
Chong Mou, Xintao Wang, Liangbin Xie, Yanze Wu, Jian Zhang, Zhongang Qi, and
  Ying Shan.
\newblock {T2I-Adapter: Learning Adapters to Dig out More Controllable Ability
  for Text-to-Image Diffusion Models}.
\newblock In \emph{Proceedings of the AAAI Conference on Artificial
  Intelligence}, pages 4296--4304, 2024.

\bibitem[{Noto CJK Project}(2026)]{notocjk}
{Noto CJK Project}.
\newblock Noto sans cjk traditional chinese font, 2026.
\newblock Accessed: 2026-11-16.

\bibitem[{OpenAI}(2026{\natexlab{a}})]{GPT6Astra}
{OpenAI}.
\newblock {GPT-6 Astra} model, 2026{\natexlab{a}}.
\newblock Accessed: 2026-11-16.

\bibitem[{OpenAI}(2026{\natexlab{b}})]{GPTImage2}
{OpenAI}.
\newblock Gpt-image-2 model, 2026{\natexlab{b}}.
\newblock Accessed: 2026-11-05.

\bibitem[{OpenAI}(2026{\natexlab{c}})]{GPTImage26}
{OpenAI}.
\newblock Image generation, 2026{\natexlab{c}}.
\newblock {GPT-Image-2.6} section. Accessed: 2026-11-16.

\bibitem[{OpenSenseNova}(2026)]{sensenovaU15}
{OpenSenseNova}.
\newblock Sensenova-u1 official model repository, 2026.
\newblock Accessed: 2026-11-16.

\bibitem[Park et~al.(2021{\natexlab{a}})Park, Chun, Cha, Lee, and
  Shim]{park2021lf}
Song Park, Sanghyuk Chun, Junbum Cha, Bado Lee, and Hyunjung Shim.
\newblock Few-shot font generation with localized style representations and
  factorization.
\newblock In \emph{Proceedings of the AAAI Conference on Artificial
  Intelligence}, pages 2393--2402, 2021{\natexlab{a}}.

\bibitem[Park et~al.(2021{\natexlab{b}})Park, Chun, Cha, Lee, and
  Shim]{park2021mx}
Song Park, Sanghyuk Chun, Junbum Cha, Bado Lee, and Hyunjung Shim.
\newblock Multiple heads are better than one: Few-shot font generation with
  multiple localized experts.
\newblock In \emph{Proceedings of the IEEE/CVF International Conference on
  Computer Vision}, pages 13880--13889, 2021{\natexlab{b}}.

\bibitem[Peebles and Xie(2023)]{peebles2023dit}
William Peebles and Saining Xie.
\newblock {Scalable Diffusion Models with Transformers}.
\newblock In \emph{Proceedings of the IEEE/CVF International Conference on
  Computer Vision}, pages 4195--4205, 2023.

\bibitem[{Qwen Team}(2025)]{qwenimageedit2511}
{Qwen Team}.
\newblock Qwen-image-edit-2511 official model repository, 2025.
\newblock Accessed: 2026-11-16.

\bibitem[Rafailov et~al.(2023)Rafailov, Sharma, Mitchell, Manning, Ermon, and
  Finn]{rafailov2023dpo}
Rafael Rafailov, Archit Sharma, Eric Mitchell, Christopher~D. Manning, Stefano
  Ermon, and Chelsea Finn.
\newblock Direct preference optimization: Your language model is secretly a
  reward model.
\newblock In \emph{Advances in Neural Information Processing Systems}, pages
  53728--53741, 2023.

\bibitem[Rombach et~al.(2022)Rombach, Blattmann, Lorenz, Esser, and
  Ommer]{rombach2022ldm}
Robin Rombach, Andreas Blattmann, Dominik Lorenz, Patrick Esser, and Bj{\"o}rn
  Ommer.
\newblock {High-Resolution Image Synthesis with Latent Diffusion Models}.
\newblock In \emph{Proceedings of the IEEE/CVF Conference on Computer Vision
  and Pattern Recognition}, pages 10684--10695, 2022.

\bibitem[Sauvola and Pietik{\"a}inen(2000)]{sauvola2000}
J. Sauvola and M. Pietik{\"a}inen.
\newblock Adaptive document image binarization.
\newblock \emph{Pattern Recognition}, 33\penalty0 (2):\penalty0 225--236, 2000.

\bibitem[Shuai et~al.(2026)Shuai, Li, Ding, and Tao]{shuai2026glyphprinter}
Xincheng Shuai, Ziye Li, Henghui Ding, and Dacheng Tao.
\newblock {GlyphPrinter}: Region-grouped direct preference optimization for
  glyph-accurate visual text rendering.
\newblock In \emph{Proceedings of the IEEE/CVF Conference on Computer Vision
  and Pattern Recognition}, pages 7674--7683, 2026.

\bibitem[{Shufa Kongjian}(2026)]{shufakongjian9610}
{Shufa Kongjian}.
\newblock 9610 chinese calligraphy digital archive.
\newblock \url{https://www.9610.com/}, 2026.
\newblock Accessed: 2026-11-05.

\bibitem[Song et~al.(2021)Song, Meng, and Ermon]{song2021ddim}
Jiaming Song, Chenlin Meng, and Stefano Ermon.
\newblock {Denoising Diffusion Implicit Models}.
\newblock In \emph{International Conference on Learning Representations}, 2021.

\bibitem[Su and Yang(2026)]{su2026glyphspatialnet}
Peng Su and Xi Yang.
\newblock Rethinking glyph spatial information in font generation.
\newblock In \emph{Proceedings of the IEEE/CVF Conference on Computer Vision
  and Pattern Recognition}, pages 29190--29199, 2026.

\bibitem[Tang et~al.(2022)Tang, Cai, Liu, Hong, Gong, Fan, Han, Liu, Ding, and
  Wang]{tang2022fsfont}
Licheng Tang, Yiyang Cai, Jiaming Liu, Zhibin Hong, Mingming Gong, Minhu Fan,
  Junyu Han, Jingtuo Liu, Errui Ding, and Jingdong Wang.
\newblock {Few-Shot Font Generation by Learning Fine-Grained Local Styles}.
\newblock In \emph{Proceedings of the IEEE/CVF Conference on Computer Vision
  and Pattern Recognition}, pages 7895--7904, 2022.

\bibitem[Tang and Lian(2021)]{tang2021writelikeyou}
Shusen Tang and Zhouhui Lian.
\newblock Write like you: Synthesizing your cursive online {Chinese}
  handwriting via metric-based meta learning.
\newblock \emph{Computer Graphics Forum}, 40\penalty0 (2):\penalty0 141--151,
  2021.

\bibitem[Tuo et~al.(2024{\natexlab{a}})Tuo, Geng, and Bo]{tuo2025anytext2}
Yuxiang Tuo, Yifeng Geng, and Liefeng Bo.
\newblock {AnyText2: Visual Text Generation and Editing With Customizable
  Attributes}.
\newblock \emph{arXiv preprint arXiv:2411.15245}, 2024{\natexlab{a}}.

\bibitem[Tuo et~al.(2024{\natexlab{b}})Tuo, Xiang, He, Geng, and
  Xie]{tuo2024anytext}
Yuxiang Tuo, Wangmeng Xiang, Jun-Yan He, Yifeng Geng, and Xuansong Xie.
\newblock {AnyText}: Multilingual visual text generation and editing.
\newblock In \emph{International Conference on Learning Representations},
  2024{\natexlab{b}}.

\bibitem[{Volcano Engine}(2026)]{seedream2026}
{Volcano Engine}.
\newblock Doubao seedream 5.0 model release announcement, 2026.
\newblock Accessed: 2026-11-16.

\bibitem[Wallace et~al.(2024)Wallace, Dang, Rafailov, Zhou, Lou, Purushwalkam,
  Ermon, Xiong, Joty, and Naik]{wallace2024diffusiondpo}
Bram Wallace, Meihua Dang, Rafael Rafailov, Linqi Zhou, Aaron Lou, Senthil
  Purushwalkam, Stefano Ermon, Caiming Xiong, Shafiq Joty, and Nikhil Naik.
\newblock Diffusion model alignment using direct preference optimization.
\newblock In \emph{Proceedings of the IEEE/CVF Conference on Computer Vision
  and Pattern Recognition}, pages 8228--8238, 2024.

\bibitem[Wang et~al.(2024)Wang, Chen, Liu, Chen, Lin, Han, and
  Ding]{wang2024yolov10}
Ao Wang, Hui Chen, Lihao Liu, Kai Chen, Zijia Lin, Jungong Han, and Guiguang
  Ding.
\newblock {YOLOv10}: Real-time end-to-end object detection.
\newblock In \emph{Advances in Neural Information Processing Systems}, pages
  107984--108011, 2024.

\bibitem[Wang et~al.(2023)Wang, Zhou, Ge, Jiang, Bao, and Xu]{wang2023cffont}
Chi Wang, Min Zhou, Tiezheng Ge, Yuning Jiang, Hujun Bao, and Weiwei Xu.
\newblock {CF-Font: Content Fusion for Few-Shot Font Generation}.
\newblock In \emph{Proceedings of the IEEE/CVF Conference on Computer Vision
  and Pattern Recognition}, pages 1858--1867, 2023.

\bibitem[Wang et~al.(2004)Wang, Bovik, Sheikh, and Simoncelli]{wang2004ssim}
Zhou Wang, Alan~C. Bovik, Hamid~R. Sheikh, and Eero~P. Simoncelli.
\newblock Image quality assessment: From error visibility to structural
  similarity.
\newblock \emph{IEEE Transactions on Image Processing}, 13\penalty0
  (4):\penalty0 600--612, 2004.

\bibitem[Wu et~al.(2025)Wu, Zheng, Yan, Xiao, Luo, Wang, Li, Jiang, Liu, Zhou,
  Liu, Xia, Li, Deng, Wang, Luo, Zhang, Lian, Wang, Wang, Huang, and
  Liu]{wu2025omnigen2}
Chenyuan Wu, Pengfei Zheng, Ruiran Yan, Shitao Xiao, Xin Luo, Yueze Wang, Wanli
  Li, Xiyan Jiang, Yexin Liu, Junjie Zhou, Ze Liu, Ziyi Xia, Chaofan Li, Haoge
  Deng, Jiahao Wang, Kun Luo, Bo Zhang, Defu Lian, Xinlong Wang, Zhongyuan
  Wang, Tiejun Huang, and Zheng Liu.
\newblock {OmniGen2}: Towards instruction-aligned multimodal generation.
\newblock \emph{arXiv preprint arXiv:2506.18871}, 2025.

\bibitem[Wu et~al.(2020)Wu, Yang, and Hsu]{wu2020calligan}
Shan-Jean Wu, Chih-Yuan Yang, and Jane Yung-jen Hsu.
\newblock {CalliGAN}: Style and structure-aware {Chinese} calligraphy character
  generator.
\newblock In \emph{CVPR Workshop on AI for Content Creation}, 2020.

\bibitem[Xie et~al.(2021)Xie, Chen, Sun, and Lu]{xie2021dgfont}
Yangchen Xie, Xinyuan Chen, Li Sun, and Yue Lu.
\newblock {DG-Font: Deformable Generative Networks for Unsupervised Font
  Generation}.
\newblock In \emph{Proceedings of the IEEE/CVF Conference on Computer Vision
  and Pattern Recognition}, pages 5126--5136, 2021.

\bibitem[Xu et~al.(2026{\natexlab{a}})Xu, Hong, Chen, Chao, and
  Chen]{xu2026callimaster}
Tianshuo Xu, Tiantian Hong, Zhifei Chen, Fei Chao, and Ying-Cong Chen.
\newblock {CalliMaster}: Mastering page-level {Chinese} calligraphy via
  layout-guided spatial planning.
\newblock \emph{arXiv preprint arXiv:2603.12482}, 2026{\natexlab{a}}.

\bibitem[Xu et~al.(2026{\natexlab{b}})Xu, Wang, Chen, Wu, Wen, Chao, and
  Chen]{xu2026unicalli}
Tianshuo Xu, Kai Wang, Zhifei Chen, Leyi Wu, Tianshui Wen, Fei Chao, and
  Ying-Cong Chen.
\newblock {UniCalli}: A unified diffusion framework for column-level generation
  and recognition of {Chinese} calligraphy.
\newblock In \emph{International Conference on Learning Representations},
  2026{\natexlab{b}}.

\bibitem[Yang et~al.(2023)Yang, Gui, Yuan, Liang, Ding, Hu, and
  Chen]{yang2023glyphcontrol}
Yukang Yang, Dongnan Gui, Yuhui Yuan, Weicong Liang, Haisong Ding, Han Hu, and
  Kai Chen.
\newblock {GlyphControl: Glyph Conditional Control for Visual Text Generation}.
\newblock In \emph{Advances in Neural Information Processing Systems}, pages
  44050--44066, 2023.

\bibitem[Yang et~al.(2024)Yang, Peng, Kong, Zhang, Yao, and
  Jin]{yang2024fontdiffuser}
Zhenhua Yang, Dezhi Peng, Yuxin Kong, Yuyi Zhang, Cong Yao, and Lianwen Jin.
\newblock {FontDiffuser}: One-shot font generation via denoising diffusion with
  multi-scale content aggregation and style contrastive learning.
\newblock In \emph{Proceedings of the AAAI Conference on Artificial
  Intelligence}, pages 6603--6611, 2024.

\bibitem[Yao et~al.(2024)Yao, Zhang, Lin, Li, and Zuo]{yao2024vqfont}
Mingshuai Yao, Yabo Zhang, Xianhui Lin, Xiaoming Li, and Wangmeng Zuo.
\newblock {VQ-FONT: Few-Shot Font Generation with Structure-Aware Enhancement
  and Quantization}.
\newblock In \emph{Proceedings of the AAAI Conference on Artificial
  Intelligence}, pages 16407--16415, 2024.

\bibitem[Zhang et~al.(2024)Zhang, Xiao, Tang, Ma, Zou, Ning, Hu, and
  Zhang]{zhang2024token}
Evelyn Zhang, Bang Xiao, Jiayi Tang, Qianli Ma, Chang Zou, Xuefei Ning, Xuming
  Hu, and Linfeng Zhang.
\newblock Token pruning for caching better: 9 times acceleration on stable
  diffusion for free.
\newblock \emph{arXiv preprint arXiv:2501.00375}, 2024.

\bibitem[Zhang et~al.(2023)Zhang, Rao, and Agrawala]{zhang2023controlnet}
Lvmin Zhang, Anyi Rao, and Maneesh Agrawala.
\newblock {Adding Conditional Control to Text-to-Image Diffusion Models}.
\newblock In \emph{Proceedings of the IEEE/CVF International Conference on
  Computer Vision}, pages 3836--3847, 2023.

\bibitem[Zhang et~al.(2018)Zhang, Isola, Efros, Shechtman, and
  Wang]{zhang2018perceptual}
Richard Zhang, Phillip Isola, Alexei~A. Efros, Eli Shechtman, and Oliver Wang.
\newblock The unreasonable effectiveness of deep features as a perceptual
  metric.
\newblock In \emph{Proceedings of the IEEE Conference on Computer Vision and
  Pattern Recognition}, pages 586--595, 2018.

\bibitem[Zhang et~al.(2026)Zhang, Zhang, Zheng, Guo, Jia, Shen, Guo, Luo, Li,
  Xie, Pu, Zhang, et~al.]{zhang2026mageflow}
Xinjie Zhang, Peng Zhang, Shicheng Zheng, Jinghao Guo, Zhaoyang Jia, Yifei
  Shen, Xun Guo, Yuxuan Luo, Jiahao Li, Wenxuan Xie, Fanyi Pu, Xiaoyi Zhang,
  et~al.
\newblock {Mage-Flow}: An efficient native-resolution foundation model for
  image generation and editing.
\newblock \emph{arXiv preprint arXiv:2607.19064}, 2026.

\bibitem[Zhao et~al.(2025{\natexlab{a}})Zhao, Jin, Wang, and You]{zhao2024pab}
Xuanlei Zhao, Xiaolong Jin, Kai Wang, and Yang You.
\newblock {Real-Time Video Generation with Pyramid Attention Broadcast}.
\newblock In \emph{International Conference on Learning Representations},
  2025{\natexlab{a}}.

\bibitem[Zhao et~al.(2025{\natexlab{b}})Zhao, Gao, Luo, Duan, Lin, Xiong, and
  Lian]{zhao2025utdesign}
Yiming Zhao, Yuanpeng Gao, Yuxuan Luo, Jiwei Duan, Shisong Lin, Longfei Xiong,
  and Zhouhui Lian.
\newblock {UTDesign}: A unified framework for stylized text editing and
  generation in graphic design images.
\newblock In \emph{Proceedings of the SIGGRAPH Asia 2025 Conference Papers},
  pages 1--11, 2025{\natexlab{b}}.

\bibitem[{Zhonghua Zhenbaoguan}(2026)]{ltfc_archive}
{Zhonghua Zhenbaoguan}.
\newblock Ltfc digital museum of chinese painting and calligraphy.
\newblock \url{https://g2.ltfc.net/}, 2026.
\newblock Accessed: 2026-11-05.

\bibitem[{zhuojg}(n.d.)]{zhuojg_dataset}
{zhuojg}.
\newblock Chinese calligraphy dataset.
\newblock GitHub repository, n.d.
\newblock Accessed: 2026-11-16.

\bibitem[Zou et~al.(2025)Zou, Liu, Liu, Huang, and Zhang]{zou2025toca}
Chang Zou, Xuyang Liu, Ting Liu, Siteng Huang, and Linfeng Zhang.
\newblock {Accelerating Diffusion Transformers with Token-wise Feature
  Caching}.
\newblock In \emph{International Conference on Learning Representations}, 2025.

\bibitem[Zou et~al.(2026)Zou, Zheng, Zhang, Guo, Xu, Shi, He, Hu, and
  Zhang]{zou2024duca}
Chang Zou, Shikang Zheng, Evelyn Zhang, Runlin Guo, Haohang Xu, Zhengyi Shi,
  Conghui He, Xuming Hu, and Linfeng Zhang.
\newblock {Rethinking Token-Wise Feature Caching: Accelerating Diffusion
  Transformers With Dual Feature Caching}.
\newblock \emph{IEEE Transactions on Image Processing}, 35:\penalty0
  6211--6220, 2026.

\end{thebibliography}
